\documentclass[12pt]{clear2027} 
\makeatletter
\renewcommand\ps@jmlrtps{%
  \let\@mkboth\@gobbletwo
  \def\@oddhead{}\let\@evenhead\@oddhead
  \def\@oddfoot{\hfil\thepage\hfil}\let\@evenfoot\@oddfoot}
\makeatother

\usepackage{booktabs}
\usepackage{enumitem}
\usepackage{mathtools}
\usepackage{array}
\usepackage{algorithm}
\usepackage{algorithmic}

\newcommand{\E}{\mathbb{E}}
\newcommand{\Prob}{\mathbb{P}}
\newcommand{\R}{\mathbb{R}}
\newcommand{\X}{\mathcal{X}}
\newcommand{\Atil}{\tilde A}
\newcommand{\Ytil}{\tilde Y}
\newcommand{\muhat}{\hat\mu}
\newcommand{\pihat}{\hat\pi}
\newcommand{\piw}{\pi_w}
\newcommand{\MMD}{\mathrm{MMD}}

\newcommand{\Fnaw}[1]{F_{n,#1,w}}
\DeclareMathOperator*{\argmin}{arg\,min}

\title[When Do Balancing Weights Help CATE Estimation?]{When Do Balancing Weights Help CATE Estimation?}

\author[Sohn and Chen]{%
 \Name{Kyungjin Sohn} \Email{kyungjin.sohn@wisc.edu}\\
 \addr Department of Statistics \\
  University of Wisconsin--Madison
 \AND
 \Name{Guanhua Chen} \Email{gchen25@wisc.edu}\\
 \addr Department of Biostatistics and Medical Informatics \\
  University of Wisconsin--Madison
}

\begin{document}

\maketitle

\begin{abstract}
Balancing weights are widely used to estimate average treatment effects in observational studies, but their value for conditional average treatment effect (CATE) estimation beyond outcome adjustment remains unclear. We compare weights within the RD-learner, which estimates CATE from signed outcome residuals. Each comparison holds the main-effect predictions and treatment-effect regression procedure fixed. Our population analysis identifies a bias component proportional to local weighted treatment imbalance times main-effect error. This component vanishes under local balance or a correct main effect. Weights also determine which covariate regions receive greater emphasis when fitting the treatment-effect function. We evaluate these mechanisms in simulations that vary treatment overlap and in semi-synthetic benchmarks, including IHDP and selected ACIC 2016 settings. In one setting where treatment follows prognosis under limited overlap, a distributional balancing method reduces root mean squared CATE error by approximately 40\% relative to uniform weights, with SuperLearner in both stages. This benefit becomes much smaller with a TabPFN main effect and disappears with the true main effect. The selected ACIC settings show little aggregate benefit from weighting. These findings indicate that limited overlap alone does not determine the value of balancing; its benefit also depends on how treatment imbalance and main-effect error interact within the learner.
\end{abstract}


\section{Introduction}\label{sec:intro}

Precision medicine rests on knowing who benefits from a treatment and by how much. The conditional average treatment effect (CATE) describes how average treatment benefits vary with individual characteristics and supports individualized treatment rules and subgroup analyses \citep{athey2016recursive,wager2018estimation,kunzel2019metalearners}. In observational studies, treatment decisions often depend on characteristics that also affect outcomes, creating confounding, while limited overlap leaves few comparable individuals in some regions of the covariate space \citep{crump2009dealing,damour2021overlap}. Balancing weights are widely used to reduce measured covariate imbalance between treatment groups, but their value for CATE estimation depends on the learner and the accuracy of its outcome adjustment. Reweighting can improve comparability, yet it also changes which observations drive the fitted effect function and can increase variability. These competing effects raise a central question: when does balancing improve CATE estimation beyond what an outcome model already provides?

Answering this question requires separating the contribution of weighting from the other components of a CATE learner. For average treatment effects, propensity-based, moment-balancing, and distributional weights have been studied extensively \citep{li2018balancing,hainmueller2012entropy,huling2024energy}, including their interaction with outcome adjustment \citep{athey2018approximate,benmichael2021balancing}. In CATE estimation, however, comparisons across learners often change the pseudo-outcome, loss, and weights together. For example, the DR-learner augments an inverse-propensity pseudo-outcome with outcome predictions, whereas the R-learner uses a residualized loss with implicit propensity-dependent weighting \citep{kennedy2023towards,nie2021quasi}. Comparing them therefore does not isolate the effect of weighting. Existing work characterizes weighted orthogonal learners and their approximation targets \citep{morzywolek2023weighted} and isolates weighting within fixed pseudo-outcome regressions \citep{fisher2024inverse}. We examine the complementary question of how distributional balancing affects a common residualized learner as overlap and outcome-model accuracy change. The latter matters because stronger outcome models, including tabular foundation models such as TabPFN, may reduce the error that balancing can correct \citep{hollmann2025accurate}. A fuller review of related work is provided in Appendix~\ref{app:related}.

We use the RD-learner of \citet{meng2022augmented}, which regresses the residual from an estimated main effect, with its sign flipped for untreated units, on the covariates. It builds on modified-covariate approaches \citep{tian2014simple,chen2017general} and has a double-robustness property under inverse-propensity weighting. The propensity score enters this formulation only through the weights, and both treatment groups contribute to a single regression. This structure lets us hold the nuisance predictions and second-stage procedure fixed while changing the weights, then separately examine the role of main-effect accuracy. For fixed weights and a fixed main-effect estimate, Lemma~\ref{lem:resib} distinguishes two roles of weighting: changing a population target displacement proportional to local weighted treatment imbalance times main-effect error, and changing the measure under which a restricted second-stage learner approximates that target. The first role explains how balancing and outcome estimation can address the same source of error; the second explains why weighting can still affect approximation even when that displacement vanishes.

Our empirical study centers on an overlap sweep that varies treatment assignment while holding the outcome functions fixed, supplemented by standard simulations, IHDP, and selected ACIC 2016 settings. The learners include SuperLearner, neural networks, and TabPFN, together with oracle fits using the true main effect. In the overlap sweep, distributional balancing yields its largest gains when treatment follows prognosis under limited overlap, and improving main-effect estimation can substantially reduce the additional benefit of weighting. Between-group MMD tracks the performance gap between estimated and oracle main effects more closely than mean balance in these settings. The selected ACIC settings show little aggregate improvement from weighting, illustrating that limited overlap alone does not determine its value. These findings highlight the importance of how treatment imbalance and main-effect error interact within the learner.

Our contributions are (i) a population characterization of correction and approximation under general design weights in RD-learning (Section~\ref{sec:theory}); (ii) controlled within-learner comparisons across treatment-assignment mechanisms and overlap levels (Sections~\ref{sec:design} and~\ref{sec:results}); and (iii) an empirical investigation of how main-effect accuracy changes the incremental value of balancing. These contributions concern existing weights and learners. Together, they explain when balancing can address a remaining component of CATE error and document settings in which its expected gains do not materialize. Section~\ref{sec:discussion} discusses the practical implications and remaining limitations.

\section{Setup}\label{sec:setup}\label{sec:setup-notation}

We observe $n$ independent copies of $(X,A,Y)$, with covariates $X\in\X\subseteq\R^p$, a binary treatment $A\in\{0,1\}$ and an outcome $Y\in\R$. Given $Y(1)$ and $Y(0)$ for the potential outcomes, the target is the CATE $\tau(x)=\E[Y(1)-Y(0)\mid X=x]$. Let $m_a(x)=\E[Y\mid X=x,A=a]$ be the outcome regression in group $a$ and $\pi(x)=\Prob(A=1\mid X=x)$ the propensity score. We assume:
\begin{enumerate}[label=(A\arabic*), leftmargin=*, itemsep=1pt]
\item\label{ass:consistency} \emph{Consistency:} $Y=Y(A)$.
\item\label{ass:unconf} \emph{Unconfoundedness:} $A\perp\{Y(1),Y(0)\}\mid X$.
\item\label{ass:positivity} \emph{Positivity:} $0<\pi(x)<1$ for all $x\in\X$.
\end{enumerate}
Under \ref{ass:consistency}--\ref{ass:positivity}, the CATE is identified as $\tau=m_1-m_0$ \citep{rubin1974estimating,rosenbaum1983central}. Some of our designs only approach the positivity boundary, and two benchmarks violate it by construction (Section~\ref{sec:data}). Where it fails, the CATE is not identified from the data and every learner extrapolates.

We write $\mu=(m_1+m_0)/2$ for the \emph{main effect}, so that $m_1=\mu+\tau/2$ and $m_0=\mu-\tau/2$, and $\Atil=2A-1\in\{-1,+1\}$ for the \emph{signed treatment}, so that $Y=\mu(X)+\Atil\,\tau(X)/2+\varepsilon$ with $\E[\varepsilon\mid X,A]=0$. \emph{Local overlap} is $r(x)=\min\{\pi(x),1-\pi(x)\}$: overlap is limited where $r$ is small, and absent where $r=0$ or, in a finite sample, where a region holds no units of one group.

\paragraph{Weights and balance.}\label{sec:weights}
A weighting assigns each unit a design weight $w_i=w(X_i,A_i)\ge0$ that depends on the features and treatment only, never on the outcome. We normalize weights to sum to one within each group, so that the two groups carry equal total weight; Section~\ref{sec:lemma} shows why this matters. For group $a$, the weighted empirical distribution of the features is $\Fnaw{a}=\sum_{i:A_i=a}w_i\,\delta_{X_i}$, where $\delta_{X_i}$ is the point mass at $X_i$, and $F_n$ is the empirical distribution of the pooled sample. We say that the weights balance the groups with respect to a function class $\mathcal F$ and a target distribution $F^\star$ if
\begin{equation}\label{eq:balance}
\int f\,\mathrm d\Fnaw{a}=\int f\,\mathrm dF^\star\qquad\text{for all } f\in\mathcal F \text{ and } a\in\{0,1\}.
\end{equation}
Taking $F^\star=\Fnaw{1-a}$ gives the two-sample condition, and $F^\star=F_n$ anchors both groups to the sample. The seven balancing weightings we compare (Table~\ref{tab:weights}) fall into three families. \emph{Propensity-based weights} do not target \eqref{eq:balance}; they balance the groups only as far as $\pihat$ is correct, except that overlap weights from a logistic model balance the means of that model's terms exactly \citep{li2018balancing}. \emph{Moment-based weights} impose \eqref{eq:balance} for a finite class chosen by the analyst, here the means of the features. Uniform weights (UNIF), equal within each group, serve as the baseline.

\begin{table}[!ht]
\centering
\caption{The eight weightings, by unnormalized weight $(w(x,1),\,w(x,0))$ or defining condition, all normalized within each group. CBPS: \citet{imai2014covariate}; ET: \citet{hainmueller2012entropy}; $\bar X$: sample mean of $X$.}
\label{tab:weights}
\footnotesize
\begin{tabular}{@{}ll>{\raggedright\arraybackslash}p{0.6\textwidth}@{}}
\toprule
Family & Weighting & Weights or condition \\
\midrule
Baseline & UNIF & $(1,\,1)$ \\
Propensity & IPWW & $\big(1/\pihat,\ 1/(1-\pihat)\big)$ \\
 & OW & $\big(1-\pihat,\ \pihat\big)$ \\
Moment & CBPS & IPWW, logistic $\hat\pi_\beta$ with $\sum_{A_i=1}w_iX_i=\sum_{A_i=0}w_iX_i$ \\
 & ET & $\propto\exp(\lambda_a^\top x)$ in group $a$, with $\sum_{A_i=a}w_iX_i=\bar X$ \\
Distributional & EG, MMD3 & minimize \eqref{eq:threeway}, $D$ the energy distance or squared MMD \\
 & MMD2 & minimize \eqref{eq:threeway} without $D(\Fnaw{1},\Fnaw{0})$ \\
\bottomrule
\end{tabular}
\end{table}

\paragraph{Distributional balancing.} Distributional weights shrink a discrepancy that bounds the violation of \eqref{eq:balance} over a rich class. The maximum mean discrepancy (MMD) is the largest violation over the unit ball of a reproducing kernel Hilbert space \citep{gretton2012kernel}, and the energy distance is a discrepancy of the same kind, built from Euclidean distances between points \citep{huling2024energy}. Energy balancing (EG) and MMD balancing minimize the three-way objective
\begin{equation}\label{eq:threeway}
D(\Fnaw{1},F_n)+D(\Fnaw{0},F_n)+D(\Fnaw{1},\Fnaw{0})+\lambda\big(\|w^{(1)}\|_2^2+\|w^{(0)}\|_2^2\big),
\end{equation}
with $D$ the energy distance \citep{huling2024energy} or the squared MMD with a Gaussian kernel \citep{chen2024robust}. The first two terms anchor each group to the sample, the third balances the groups against each other, and the penalty keeps the weights from growing large. We write MMD3 for three-way MMD balancing and MMD2 for a variant that drops the between-group term; Section~\ref{sec:predictions} motivates that term. Appendix~\ref{app:related} reviews related work.

\section{What balancing weights do inside a CATE loss}\label{sec:theory}

\subsection{The RD-learner with general weights}\label{sec:resib}

Let $\muhat$ be a cross-fitted estimate of the main effect and $d=\mu-\muhat$ its error. Given design weights $w_i=w(X_i,A_i)$, the RD-learner of \citet{meng2022augmented} regresses the signed residual $\Ytil=\Atil\{Y-\muhat(X)\}$ on the features,
\begin{equation}\label{eq:resib-loss}
\hat g=\argmin_{g\in\mathcal G}\ \sum_{i=1}^n w_i\,\{\Ytil_i-g(X_i)\}^2,\qquad \hat\tau=2\hat g .
\end{equation}
The fit of $\muhat$ is the first stage and \eqref{eq:resib-loss} the second, with $\mathcal G$ the class its learner can fit. \citet{meng2022augmented} use inverse propensity weights; we keep their loss and vary the weights (Appendix~\ref{app:proofs-resib}). Since $Y=\mu+\Atil\tau/2+\varepsilon$,
\begin{equation}\label{eq:resib}
\Ytil=\tau(X)/2+\Atil\,d(X)+\Atil\,\varepsilon ,
\end{equation}
so the main-effect error enters with the sign of the treatment, $+d$ for treated and $-d$ for untreated units, and cancels only where the weighted groups are mixed in equal proportion (Lemma~\ref{lem:resib}). Weights do not act this way in the T- and DR-learners (Appendix~\ref{app:proofs-dr}).

\subsection{Correction and approximation}\label{sec:lemma}
 
\begin{lemma}[RD-learner with general weights]\label{lem:resib}
Let $w(x,a)\ge0$ be fixed, write $w_a=w(x,a)$, and define the weighted propensity and the total weight
\begin{equation}\label{eq:piw-omega}
\piw(x)=\frac{\pi(x)\,w_1}{\pi(x)\,w_1+\{1-\pi(x)\}\,w_0},\qquad
\omega(x)=\pi(x)w_1+\{1-\pi(x)\}w_0 .
\end{equation}
Let $\muhat$ be fixed (as under cross-fitting), $0<\pi<1$ and $\omega>0$ almost everywhere, $\E[w\,\Ytil^{\,2}]<\infty$, $P_X$ the distribution of $X$, and $R(g)=\E[w(X,A)\{\Ytil-g(X)\}^2]$.
\begin{enumerate}[label=(\alph*),leftmargin=*,itemsep=2pt]
\item \emph{Correction.} $R$ is minimized over measurable $g$ by $g^*=\E[w\Ytil\mid X]/\omega$, and
\begin{equation}\label{eq:lemma1}
2g^*(x)=\tau(x)+2\{2\piw(x)-1\}\,d(x).
\end{equation}
\item \emph{Approximation.} $R(g)=R(g^*)+\E[\omega(X)\{g(X)-g^*(X)\}^2]$, so over a closed convex class $\mathcal G$ the minimizer of $R$ is the projection of $g^*$ onto $\mathcal G$ in $L^2(\omega P_X)$.
\end{enumerate}
\end{lemma}

In the pseudo-population in which unit $i$ counts $w_i$ times \citep{robins2000marginal}, $\piw(x)$ is the treated share near $x$ and $\omega(x)$ is how much $x$ counts. The lemma (proof in Appendix~\ref{app:proofs-lemma}) needs no causal assumption beyond positivity.

\emph{Correction (part a).} The target displacement, or bias, $2(2\piw-1)d$ is local imbalance times main-effect error and depends on the weights only through $\piw$. It vanishes where the weighted groups are mixed 1:1 or $\muhat$ is right, and so for every weighting in our oracle ablation, $\muhat=\mu$. Weights that make the two weighted feature distributions identical give $\piw\equiv1/2$ (Appendix~\ref{app:proofs-balance}), as do inverse propensity and overlap weights \citep{li2018balancing} when $\pihat=\pi$; with (a), this is the double robustness of the RD-learner \citep[Thm.~1]{meng2022augmented}. With a wrong $\pihat$, their $\piw$ departs from $1/2$, identically up to a constant odds factor set by the group totals (Appendix~\ref{app:proofs-propensity}), so where $\pihat$ is hard to fit, the groups must be balanced directly.

\emph{Approximation (part b).} The weights set the measure $\omega$ under which a restricted second stage approximates $g^*$, so the fit is most accurate where $\omega$ is large. With $\pihat=\pi$, inverse propensity and overlap weights share $\piw=1/2$ but give $\omega\propto1$ and $\omega\propto\pi(1-\pi)$, the latter down-weighting extreme propensities as the R-learner does \citep{nie2021quasi,morzywolek2023weighted}. Weightings can thus give different fits even with $\muhat=\mu$, infinite data and no noise (Appendix~\ref{app:proofs-retarget}).

\subsection{Hypotheses from the lemma}\label{sec:predictions}

The bias in \eqref{eq:lemma1} is the product of the imbalance $|2\piw-1|$ and the error $d$. PEHE also depends on the projection in (b), regularization and finite-sample variance, so the lemma motivates the following hypotheses rather than guaranteeing them: \ref{pred:bias} and \ref{pred:substitutes} come from its two factors, \ref{pred:balance} from how weights control the first, and \ref{pred:limits} from where they cannot.

\begin{enumerate}[label=\textbf{H\arabic*}, leftmargin=*, itemsep=3pt]
\item\label{pred:bias} \emph{Weights help through bias.} Gains from weighting grow as overlap shrinks and are largest where $\muhat$ is poor and the propensity is hard to model. With the true $\mu$ they disappear, and any differences come from approximation, regularization and variance.
\item\label{pred:balance} \emph{Between-group balance matters.} For a second stage on a fixed basis, the bias from $d$ is a signed discrepancy between the weighted groups, bounded through their MMD together with $G_w^{-1}$ (Proposition~\ref{prop:mmd}, Appendix~\ref{app:proofs-mmd}). Mean balance should therefore track the error poorly, and dropping the between-group term should cost accuracy.
\item\label{pred:substitutes} \emph{Weights and outcome models are substitutes.} The gain from weighting shrinks as $\muhat$ improves where the groups are unbalanced, which a global summary of $d$ need not reflect.
\item\label{pred:limits} \emph{Weights cannot create comparable units.} Where one group is absent, $\piw\in\{0,1\}$ for every weighting and the bias is $\pm2d$. Where it is scarce, a weighting keeps at most two of balance, the region's share of the target and bounded weights (Appendix~\ref{app:proofs-balance}): inverse propensity weights give up the last, overlap weights and trimming the second \citep{crump2009dealing,li2018balancing}, and uniform weights the first. Learners that extrapolate outcome models can do better there.
\end{enumerate}

\section{Study design}\label{sec:design}

The study has two phases: Phase 1 varies the weights of the RD-learner while holding the rest fixed and tests \ref{pred:bias}, \ref{pred:balance} and \ref{pred:limits}, and Phase 2 varies the learners in both stages and tests \ref{pred:substitutes}.

\paragraph{Phase 1: eight weightings.}\label{sec:phase1} We fit the RD-learner with each weighting of Table~\ref{tab:weights}, with SuperLearners \citep{vanderlaan2007super} in both stages (Algorithm~\ref{alg:rd}). Everything but the weights is shared, so differences between weightings come only from $(\piw,\omega)$ and variance. For EG and MMD, $\lambda$ in \eqref{eq:threeway} is chosen on the between-group term alone, and MMD2 is the ablation for \ref{pred:balance}. As references we fit the S-, T- and X-learners, the IPW-learner (an inverse-propensity pseudo-outcome regression, not IPWW), the DR- and R-learners and the causal forest with the same library. They give context, not a like-for-like comparison: their losses and targets differ from ours, and the T- and X-learners fit one regression per group on all training units, while the RD-, DR- and R-learners fit one regression on $(X,A)$, cross-fitted on halves.

\paragraph{Phase 2: a grid of first- and second-stage learners.}\label{sec:grid} Phase 2 crosses three learners for $\muhat$ with three second stages and compares UNIF with MMD3 in each cell (Table~\ref{tab:grid-results}). The first stage is the Phase 1 SuperLearner, TARNet \citep{shalit2017estimating} or TabPFN v2 \citep{hollmann2025accurate}, a tabular foundation model that needs no tuning; the second is the SuperLearner, a neural network (NN) trained on \eqref{eq:resib-loss} (Appendix~\ref{app:implementation}), or TabPFN, which takes no observation weights and so uses unit weights (UNIT). Unlike UNIF, these are not normalized within groups; the two nearly agree where the treated share is near $1/2$, as in the sweep and Designs A--C ($0.46$--$0.52$), but not in Design D, IHDP or ACIC 2016 ($0.18$--$0.36$), where switching to a TabPFN second stage also changes how the groups are weighted (Appendix~\ref{app:implementation}). Variants are named \emph{first stage}\_\emph{second stage}(\emph{weights}), e.g.\ Tab\_SL(MMD3), or Tab\_Tab(UNIT) for TabPFN in both stages. The CATENets networks \citep{curth2021nonparametric} and the S-, T- and X-learners with TabPFN serve as references.

\begin{table}[!ht]
\centering
\caption{Designs (Appendix~\ref{app:designs}) and the share of units with propensity outside $[0.05,0.95]$ ($r<0.05$).}
\label{tab:designs}
\footnotesize
\setlength{\tabcolsep}{5pt}
\begin{tabular}{@{}>{\raggedright\arraybackslash}p{0.3\textwidth}>{\raggedright\arraybackslash}p{0.4\textwidth}>{\raggedright\arraybackslash}p{0.22\textwidth}@{}}
\toprule
Design & What varies & $r<0.05$ \\
\midrule
Designs A--D \citep{nie2021quasi} & baseline, propensity and effect complexity & 0--3.7\% \\
Overlap sweep, $\sigma\in\{0.5,2\}$ & 3 propensity indices $\times$ 6 values of $\kappa$ & 0 to 25--33\% \\
IHDP & 100 response-surface realizations & positivity fails \\
ACIC 2016, settings 4, 7, 8, 54, 62 & one factor from setting 7: overlap, alignment, assignment form & 22\% (7, 8, 54); $\le0.2\%$ (4, 62) \\
\bottomrule
\end{tabular}
\end{table}

\paragraph{Data.}\label{sec:data}\label{sec:sweep} Our main evidence is an overlap sweep of our own design. With $X\sim N(0,I_{25})$ and $\varepsilon\sim N(0,1)$,
\begin{equation}\label{eq:sweep}
\begin{gathered}
Y=\mu(X)+\Atil\,\tau(X)/2+\sigma\varepsilon,\qquad \pi(x)=\mathrm{expit}\{\kappa\,s(x)\},\\
\mu(x)=\log(1+e^{x_1+x_2+x_3})+x_4^2/2+\sin x_5,\qquad \tau(x)=1+x_1/2+\mathbb{I}\{x_2>0\}/2,
\end{gathered}
\end{equation}
where the standardized index $s$ is linear ($x_1+x_2+x_6+x_7$), nonlinear ($x_1x_2+x_1^2/2+\mathrm{sign}(x_6)+x_2x_7/2$) or targeted ($s\propto\mu$, selection on prognosis; \citealp{hahn2020bayesian}). With $\mu$ and $\tau$ fixed, $\kappa\in\{0,0.5,1,1.5,2,3\}$ alone moves the data from a randomized trial to severely limited overlap. As shown in Table~\ref{tab:designs}, we add Designs A--D and two benchmarks with real features. IHDP \citep{hill2011bayesian} has a region without treated units. In ACIC 2016 \citep{dorie2019automated} we changed one factor at a time from setting 7 (Table~\ref{tab:acic-settings}), choosing the settings and recording the expected outcomes before fitting any learner. Its penalized overlap removes treated units from one corner rather than thinning them, so setting 7 against 4 contrasts a positivity violation with none.

\paragraph{Evaluation.}\label{sec:metrics}\label{sec:protocol} Each condition has 100 replications, and all methods see the same data in each, so every contrast is paired. We report test-set PEHE, $\{n_{\mathrm{test}}^{-1}\sum_i(\hat\tau(X_i)-\tau(X_i))^2\}^{1/2}$, with diagnostics from Lemma~\ref{lem:resib}: PEHE by local overlap $r$, the error left by $\muhat$, and the balance of the weights (Appendix~\ref{app:evaluation}).

\providecommand{\resfig}[2]{\IfFileExists{figures/#1}{\includegraphics[width=#2]{figures/#1}}{\fbox{\parbox[c][0.18\textheight][c]{#2}{\centering\small figure placeholder:\\\texttt{figures/\detokenize{#1}}}}}}

\section{Results}\label{sec:results}

Numbers are mean PEHE over 100 replications at $\sigma=0.5$ unless stated otherwise, and ``MMD3 $-$ UNIF'' is the paired change in PEHE when MMD3 weights replace uniform weights in the same RD-learner fit (negative favors MMD3). Monte Carlo errors and paired tests are in Appendix~\ref{app:results}.

\subsection{Phase 1: the weights}\label{sec:res-p1}

\begin{figure}[!ht]
\centering
\resfig{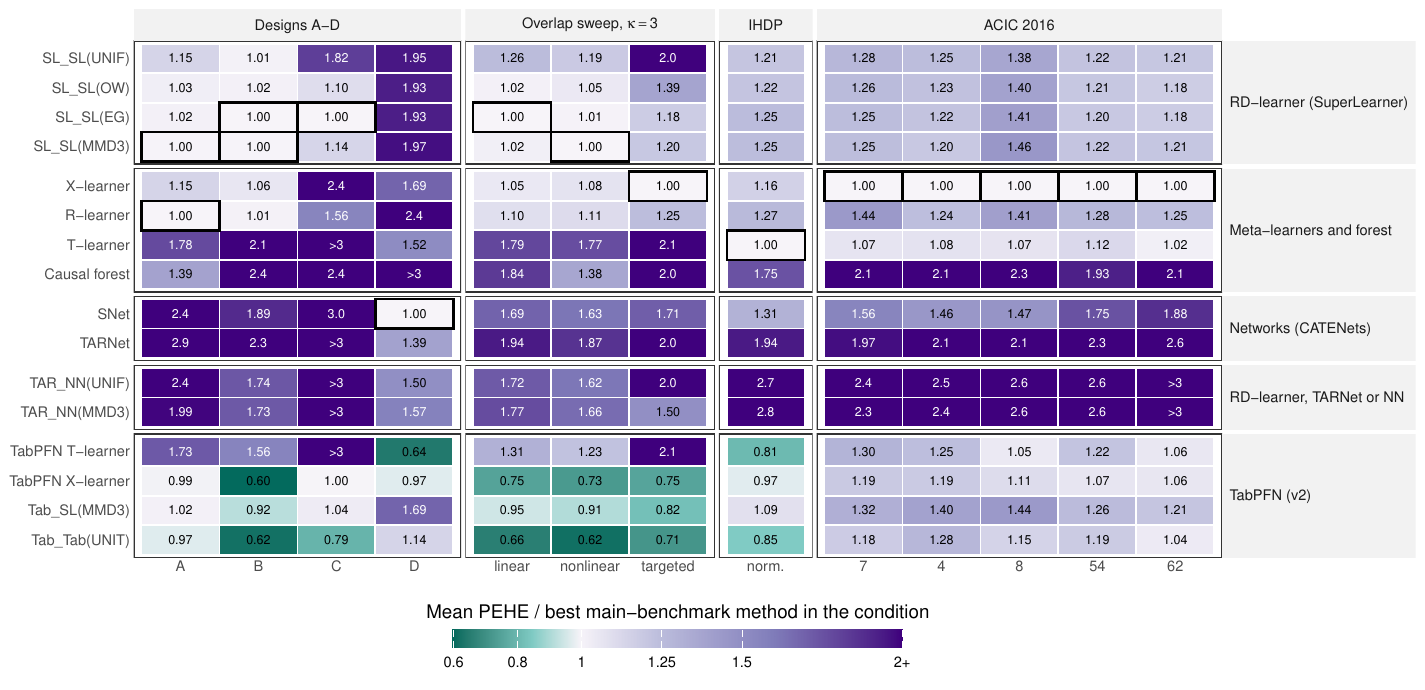}{0.92\textwidth}
\caption{Mean PEHE relative to the best Phase 1 or CATENets baseline per condition. Boxes mark the best baseline and practical ties ($\le 0.5\%$ gap); green indicates outperformance ($< 1$). Sweep shown at $\kappa=3$; IHDP is normalized. Full results: Figures~\ref{fig:app-mix-all} and~\ref{fig:app-p1-all}.}
\label{fig:overview}
\end{figure}

\paragraph{Overview.} Figure~\ref{fig:overview} shows three patterns. First, the weights matter only where the groups differ in prognosis: in Design B, a randomized trial, and Design D, whose groups have unrelated response surfaces, the four weightings are within 2\% of one another, while uniform weights have 1.82 times the error of energy balancing in Design C, whose propensity depends on features that drive the baseline, and 2.0 times that of the best learner under targeted selection (1.18 and 1.20 for energy and MMD3 weights). Second, no learner is best everywhere: the RD-learner with distributional weights is best or tied in Designs A--C and the linear and nonlinear sweeps, the T-learner on IHDP, SNet in Design D, and the X-learner under targeted selection and in all five ACIC settings. Third, a stronger outcome model, mostly TabPFN (green cells), beats every Phase 1 learner in the simulations and on IHDP, but not on ACIC 2016.

\begin{figure}[!ht]
\centering
\resfig{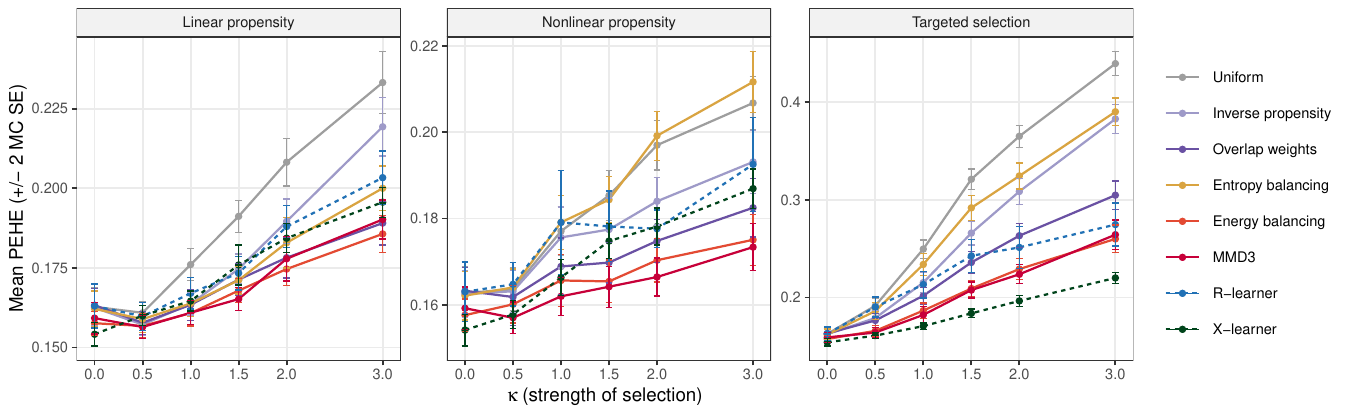}{0.86\textwidth}
\caption{Overlap sweep ($\sigma=0.5$): mean PEHE ($\pm2$ Monte Carlo standard errors) of the RD-learner under six weightings and of the R- and X-learners (dashed).}
\label{fig:sweep}
\end{figure}

\paragraph{Gains grow as overlap shrinks (\ref{pred:bias}).}\label{sec:res-sweep} The weightings give the same error in the randomized trial (UNIF $0.163$, MMD3 $0.159$) and separate as overlap shrinks (Figure~\ref{fig:sweep}). At $\kappa=3$, MMD3 $-$ UNIF is $-0.175$ under targeted selection, $-0.043$ under the linear propensity and $-0.033$ under the nonlinear one, and MMD3 has the lower error in 100\%, 88\% and 92\% of replications. The gain is largest where the propensity follows the main effect, so that imbalance and main-effect error coincide. With the true $\mu$ it disappears: MMD3 $-$ UNIF becomes $+0.013$, $+0.017$ and $+0.010$. There is then no bias to remove, and the small cost reflects what the weights still do: change the measure of approximation (Lemma~\ref{lem:resib}(b)) and add variance. Propensity weights keep up only where $\pihat$ is accurate (Section~\ref{sec:lemma}): overlap weights match distributional balancing under the linear propensity, which a logistic model captures ($0.189$ against $0.186$--$0.190$), but not under targeted selection ($0.305$ against $0.260$; Appendix~\ref{app:res-p1}). When noise dominates ($\sigma=2$), the S-learner is best at every $\kappa>0$ and the gain from MMD3 shrinks or reverses.

\begin{figure}[!ht]
\centering
\resfig{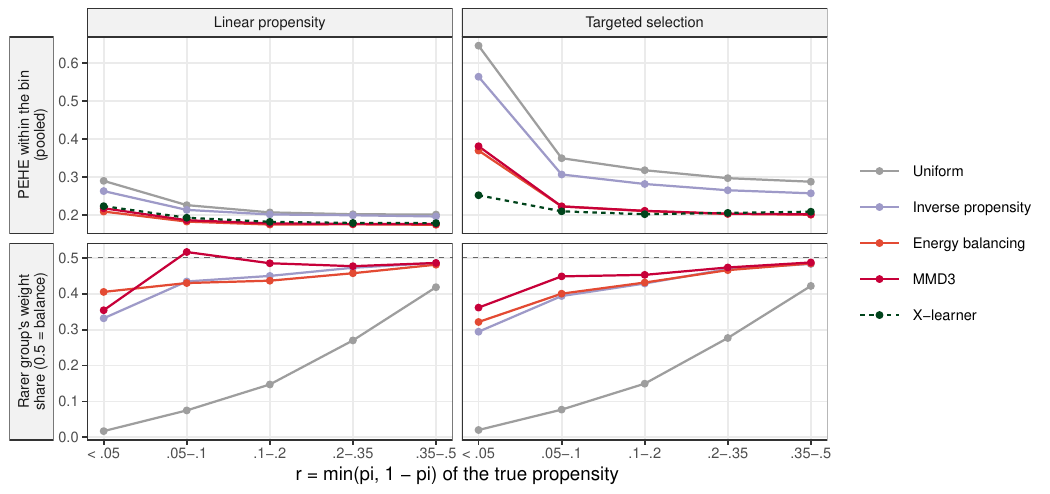}{0.68\textwidth}
\caption{Overlap sweep at $\kappa=3$, by bins of $r=\min\{\pi,1-\pi\}$ of the true propensity: PEHE within the bin and the rarer group's share of the weight. All three forms: Figure~\ref{fig:app-strata-full}.}
\label{fig:strata}
\end{figure}

\paragraph{Where one group is scarce (\ref{pred:limits}).}\label{sec:res-limits} Under targeted selection the X-learner leads every weighting at every $\kappa>0$ ($0.220$ against $0.260$ at $\kappa=3$), and Figure~\ref{fig:strata} locates the lead. Units with $r<0.05$ are as common under the linear propensity as under targeted selection, but only under targeted selection do they carry the error: in that bin MMD3 has PEHE $0.381$ against $0.252$ for the X-learner, while under the linear propensity the two are close ($0.217$ and $0.224$), and where $r>0.2$ energy and MMD3 weights match the X-learner ($0.201$--$0.204$ against $0.206$--$0.209$). The bottom row shows the trade-off of \ref{pred:limits}: in that bin under targeted selection, uniform weights give the rarer group 2\% of the weight, MMD3 raises this to 36\% only by giving the bin 31\% of its share of the sample, and inverse propensity weights keep 80\% of that share but give the rarer group 29\%. What remains is main-effect error, large exactly here: with the true $\mu$, uniform weights have PEHE $0.142$ in the bin, so $\muhat$ adds $0.50$, against $0.15$ under the linear propensity. A learner that extrapolates outcome models into the region, such as the X-learner, does better.

\begin{figure}[!ht]
\centering
\resfig{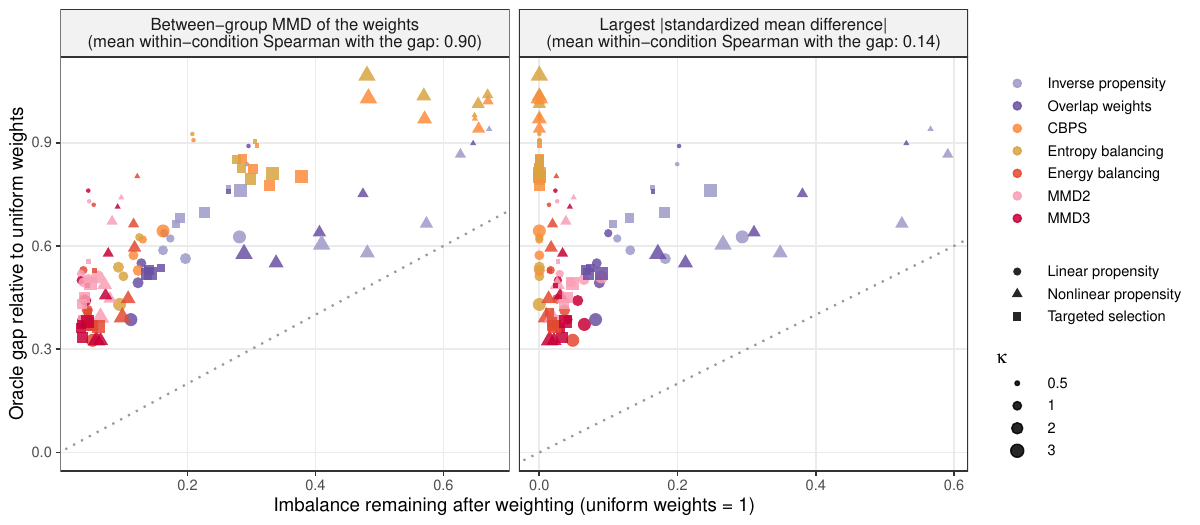}{0.74\textwidth}
\caption{Oracle gap of each weighting against the imbalance it leaves, both relative to uniform weights, in 15 conditions of the sweep. Left: between-group MMD. Right: largest absolute standardized mean difference.}
\label{fig:mechanism}
\end{figure}

\paragraph{Between-group balance tracks the gain (\ref{pred:balance}).}\label{sec:res-mechanism} The oracle gap, PEHE with $\muhat$ minus PEHE with the true $\mu$, is the accuracy lost by estimating $\mu$ under each weighting; under targeted selection it grows from $0.057$ at $\kappa=0.5$ to $0.304$ at $\kappa=3$ for uniform weights and from $0.028$ to $0.115$ for MMD3 (Table~\ref{tab:app-p1-oracle}). It is a performance gap, not a bias: by \eqref{eq:resib}, $d$ also enters the pseudo-outcome as noise $\Atil d$, which adds $4\piw(1-\piw)d^2$ to its conditional variance even where the bias vanishes (Appendix~\ref{app:proofs-noise}), so no weighting closes it. Within a condition, the between-group MMD of the weights ranks the weightings by this gap (mean Spearman correlation $0.90$), while the largest standardized mean difference does not ($0.14$; Figure~\ref{fig:mechanism}): empirically, weights that equalize means leave much of the gap in place. Dropping the between-group term costs accuracy: MMD3 $-$ MMD2 is $-0.037$ (targeted) and $-0.016$ (linear) at $\kappa=3$ (Table~\ref{tab:app-p1-contrasts}).

\paragraph{ACIC 2016.}\label{sec:res-acic} Before fitting any learner to ACIC 2016, we recorded three expected outcomes, each tied to a hypothesis (Appendix~\ref{app:designs}); the one about the region without treated units held, and the two about the weights did not. In that region the X-learner has the lowest error of all Phase 1 and TabPFN learners, but the weightings barely differ: MMD3 $-$ UNIF lies between $-0.054$ and $+0.085$, none significant (Holm-adjusted paired $t$-test). A diagnostic computed after the results suggests why: estimating $\mu$ is costly, but where both groups are present the propensity varies little, leaving the weights little imbalance to remove (Appendix~\ref{app:res-acic}).

\subsection{Phase 2: stronger outcome models}\label{sec:res-p2}\label{sec:res-substitutes}

\begin{figure}[!ht]
\centering
\resfig{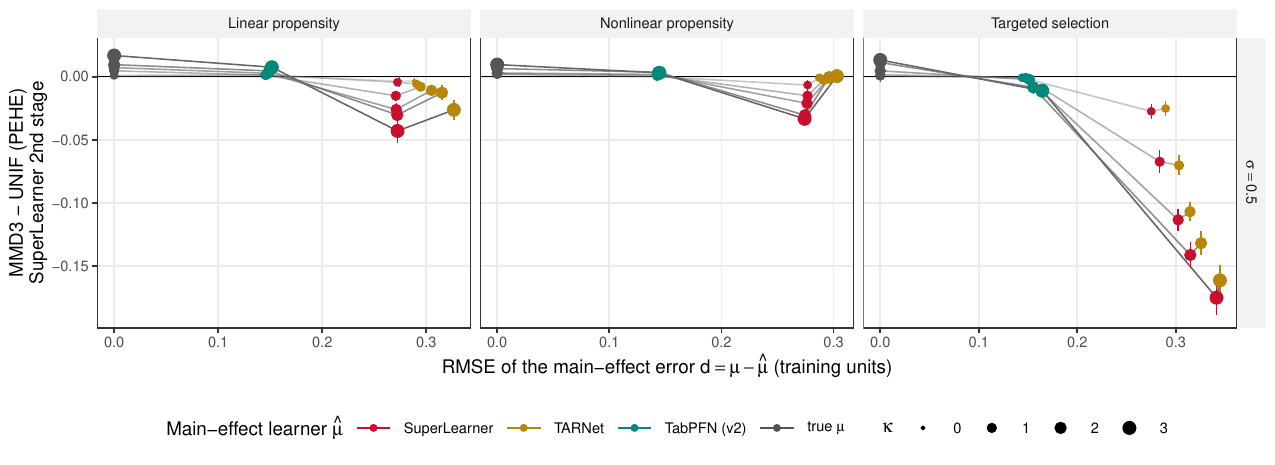}{0.8\textwidth}
\caption{Phase 2 ($\sigma=0.5$): MMD3 $-$ UNIF (SuperLearner second stage) against the root mean squared error of the main effect on training units; lines join the main-effect learners of one condition.}
\label{fig:substitutes}
\end{figure}

\paragraph{Weights and outcome models are substitutes (\ref{pred:substitutes}).} The more accurate the main effect, the less the weights add. Under targeted selection at $\kappa=3$, MMD3 $-$ UNIF is $-0.175$ with the SuperLearner $\muhat$, $-0.161$ with TARNet, $-0.011$ with TabPFN and $+0.013$ with the true $\mu$ (Figure~\ref{fig:substitutes}). There, a better main effect also beats better weights: in PEHE, the TabPFN $\muhat$ with uniform weights ($0.192$) is more accurate than the SuperLearner $\muhat$ with MMD3 weights ($0.264$; Table~\ref{tab:grid-results}). This is not general: in Design C, the SuperLearner $\muhat$ with energy weights ($0.054$) beats the TabPFN $\muhat$ with uniform weights ($0.061$; Tables~\ref{tab:app-p1-pehe-sim} and~\ref{tab:app-p2-pehe-sim}).

\paragraph{The second stage.} A TabPFN second stage pays off mainly with an accurate main effect. With the TabPFN $\muhat$ it lowers PEHE in every column of Table~\ref{tab:app-p2-pehe-sim} except Design A, where the two tie. With the SuperLearner $\muhat$ it helps in the randomized Design B ($0.121$ to $0.089$), where there is no bias to reproduce, but under targeted selection at $\kappa=3$, where UNIT and UNIF nearly agree, it raises PEHE from $0.440$ to $0.467$, while with the TabPFN $\muhat$ it lowers it from $0.192$ to $0.157$. Tab\_Tab(UNIT) is the best Phase 2 learner in 30 of 36 simulation conditions; in Design D, IHDP and ACIC 2016, these comparisons also change the weighting (Section~\ref{sec:grid}).

\paragraph{Phase 1 against Phase 2.} In every simulation condition and on IHDP, the best Phase 2 learner beats the best Phase 1 learner, with ratios of mean PEHE from $0.42$ to $0.94$ (Table~\ref{tab:best}): in these designs, stronger learners in one or both stages are worth more than any choice of weights. It also closes most of the gap Phase 1 left where one group is scarce: under targeted selection at $\kappa=3$, Tab\_Tab(UNIT) has PEHE $0.181$ in the $r<0.05$ bin, against $0.252$ for the X-learner and $0.381$ for MMD3 (Figure~\ref{fig:app-strata}). On IHDP the weights help only the poorest main effect, TARNet's (MMD3 $-$ UNIF $-0.056$, Holm-adjusted $p=0.03$, against $+0.010$ and $+0.008$ with the SuperLearner and TabPFN; Table~\ref{tab:app-p2-d}). ACIC 2016 offers neither route: TabPFN's $\muhat$ is no more accurate there than the SuperLearner's, and with TARNet's poorer $\muhat$, MMD3 $-$ UNIF is negative in all five settings but never significant (Appendix~\ref{app:res-acic}). The Phase 1 X-learner thus beats every Phase 2 learner by mean (ratios $1.04$--$1.18$); ACIC 2016 builds the two groups' response surfaces from separate terms, which favors learners that fit each group separately \citep{curth2021really}.

\section{Discussion}\label{sec:discussion}

We asked when balancing weights improve CATE estimation beyond outcome adjustment. Within RD-learning, Lemma~\ref{lem:resib} shows that the bias of the unrestricted population CATE target is proportional to local weighted treatment imbalance times main-effect error. Balancing and outcome modeling can reduce this same bias, while weights also determine which covariate regions receive emphasis in the second-stage approximation. Even with an exact main effect, approximation, regularization, and finite-sample variability can still differ across weights.

\paragraph{When balancing helps.}
The clearest gains from distributional balancing occurred when treatment followed prognosis under limited overlap and largely disappeared in oracle fits. In the targeted-selection comparison in Table~\ref{tab:grid-results}, a TabPFN main effect with uniform weights outperformed a SuperLearner main effect with MMD3 weights, holding the SuperLearner second stage fixed. TabPFN also reduced the incremental benefit of weighting, although patterns varied across assignment mechanisms and noise levels. In the selected ACIC 2016 settings, weighting yielded little aggregate improvement, neither prespecified weighting prediction was supported, and TabPFN did not consistently improve main-effect accuracy (Section~\ref{sec:res-acic}). Limited overlap alone does not ensure gains; their size depends on where main-effect error and treatment imbalance coincide.

\paragraph{Outcome modeling and the decision to weight.}
In practice, outcome-model specification and balance should be assessed together. Lower overall main-effect error need not imply greater accuracy where treatment groups remain imbalanced. A main effect constructed from separate group fits merits evaluation when response surfaces differ, but our ACIC comparisons do not establish its advantage within RD-learning because model form and nuisance-training sample size also differ across learners.

Assessing the relevant error remains difficult. Empirical balance and estimated overlap reveal discrepancies and sparse representation, but local main-effect error is unknown. Factual cross-validation may underrepresent errors for treatments rarely observed at particular covariate values. Our post hoc ACIC diagnostic suggested little imbalance where both groups were present but used true propensities; a version using estimated propensities has not been validated for choosing weights. We therefore favor sensitivity comparisons across plausible outcome models and weights.

\paragraph{Which weights, and what to report.}
Distributional balance complements balance in selected moments. Between-group MMD tracked the oracle performance gap more closely than mean balance in the simulations with varying overlap (Figure~\ref{fig:mechanism}), suggesting that mean balance can miss relevant discrepancies. Neither MMD nor this gap directly measures bias: the gap also reflects variability from main-effect estimation and second-stage fitting. We recommend reporting distributional balance, standardized mean differences, arm-specific effective sample sizes, and the intended prediction population.

The population choice matters because weights redistribute emphasis across covariate regions. With positive but limited overlap, retaining a region's share while balancing its treatment groups may require large weights; stable weights may instead reduce its influence. Where a treatment has no population support, weighting cannot supply the missing counterfactual information, and estimation requires extrapolation assumptions.

\paragraph{Limitations and future directions.}
Our simulated and semi-synthetic evidence concerns RD-learning with binary treatment under unconfoundedness. The mechanism depends on the pseudo-outcome and loss, as the DR-learner comparison illustrates (Appendix~\ref{app:proofs-dr}). The theory fixes weights and the main-effect estimate; it does not establish convergence rates or inference for estimated procedures or fully characterize variability from estimation. Proposition~\ref{prop:mmd} is also limited to fixed-basis second stages.

The broader empirical comparisons leave several implementation questions open. Some comparisons change arm weighting as well as the learner, and the TabPFN second stage was fitted without observation weights. Priorities for further work are matched comparisons of main-effect and second-stage learners, including main effects constructed from separate group fits; validation of feasible diagnostics for the incremental value of weighting; and inference for weighted RD-learning. Extensions to continuous treatments would require a corresponding analysis of how weighting interacts with outcome adjustment and second-stage approximation.

\bibliography{refs}

\begin{thebibliography}{44}
\providecommand{\natexlab}[1]{#1}
\providecommand{\url}[1]{\texttt{#1}}
\expandafter\ifx\csname urlstyle\endcsname\relax
  \providecommand{\doi}[1]{doi: #1}\else
  \providecommand{\doi}{doi: \begingroup \urlstyle{rm}\Url}\fi

\bibitem[Assaad et~al.(2021)Assaad, Zeng, Tao, Datta, Mehta, Henao, Li, and Carin]{assaad2021counterfactual}
Serge Assaad, Shuxi Zeng, Chenyang Tao, Shounak Datta, Nikhil Mehta, Ricardo Henao, Fan Li, and Lawrence Carin.
\newblock Counterfactual representation learning with balancing weights.
\newblock In \emph{Proceedings of the 24th International Conference on Artificial Intelligence and Statistics}, volume 130 of \emph{Proceedings of Machine Learning Research}, pages 1972--1980, 2021.

\bibitem[Athey and Imbens(2016)]{athey2016recursive}
Susan Athey and Guido Imbens.
\newblock Recursive partitioning for heterogeneous causal effects.
\newblock \emph{Proceedings of the National Academy of Sciences}, 113\penalty0 (27):\penalty0 7353--7360, 2016.

\bibitem[Athey et~al.(2018)Athey, Imbens, and Wager]{athey2018approximate}
Susan Athey, Guido~W. Imbens, and Stefan Wager.
\newblock Approximate residual balancing: Debiased inference of average treatment effects in high dimensions.
\newblock \emph{Journal of the Royal Statistical Society: Series B (Statistical Methodology)}, 80\penalty0 (4):\penalty0 597--623, 2018.

\bibitem[Balazadeh et~al.(2025)Balazadeh, Kamkari, Thomas, Ma, Li, Cresswell, and Krishnan]{balazadeh2025causalpfn}
Vahid Balazadeh, Hamidreza Kamkari, Valentin Thomas, Junwei Ma, Bingru Li, Jesse~C. Cresswell, and Rahul~G. Krishnan.
\newblock {CausalPFN}: Amortized causal effect estimation via in-context learning.
\newblock In \emph{Advances in Neural Information Processing Systems}, volume~38, 2025.

\bibitem[Bang and Robins(2005)]{bang2005doubly}
Heejung Bang and James~M. Robins.
\newblock Doubly robust estimation in missing data and causal inference models.
\newblock \emph{Biometrics}, 61\penalty0 (4):\penalty0 962--973, 2005.

\bibitem[Ben-Michael et~al.(2021)Ben-Michael, Feller, Hirshberg, and Zubizarreta]{benmichael2021balancing}
Eli Ben-Michael, Avi Feller, David~A. Hirshberg, and Jos{\'e}~R. Zubizarreta.
\newblock The balancing act in causal inference.
\newblock \emph{arXiv preprint arXiv:2110.14831}, 2021.

\bibitem[Chen et~al.(2024)Chen, Huling, Chen, and Yu]{chen2024robust}
Rui Chen, Jared~D. Huling, Guanhua Chen, and Menggang Yu.
\newblock Robust sample weighting to facilitate individualized treatment rule learning for a target population.
\newblock \emph{Biometrika}, 111\penalty0 (1):\penalty0 309--329, 2024.

\bibitem[Chen et~al.(2017)Chen, Tian, Cai, and Yu]{chen2017general}
Shuai Chen, Lu~Tian, Tianxi Cai, and Menggang Yu.
\newblock A general statistical framework for subgroup identification and comparative treatment scoring.
\newblock \emph{Biometrics}, 73\penalty0 (4):\penalty0 1199--1209, 2017.

\bibitem[Crump et~al.(2009)Crump, Hotz, Imbens, and Mitnik]{crump2009dealing}
Richard~K. Crump, V.~Joseph Hotz, Guido~W. Imbens, and Oscar~A. Mitnik.
\newblock Dealing with limited overlap in estimation of average treatment effects.
\newblock \emph{Biometrika}, 96\penalty0 (1):\penalty0 187--199, 2009.

\bibitem[Curth and van~der Schaar(2021)]{curth2021nonparametric}
Alicia Curth and Mihaela van~der Schaar.
\newblock Nonparametric estimation of heterogeneous treatment effects: From theory to learning algorithms.
\newblock In \emph{Proceedings of the 24th International Conference on Artificial Intelligence and Statistics}, volume 130 of \emph{Proceedings of Machine Learning Research}, pages 1810--1818, 2021.

\bibitem[Curth et~al.(2021)Curth, Svensson, Weatherall, and van~der Schaar]{curth2021really}
Alicia Curth, David Svensson, James Weatherall, and Mihaela van~der Schaar.
\newblock Really doing great at estimating {CATE}? {A} critical look at {ML} benchmarking practices in treatment effect estimation.
\newblock In \emph{Proceedings of the Neural Information Processing Systems Track on Datasets and Benchmarks}, volume~1, 2021.

\bibitem[D'Amour et~al.(2021)D'Amour, Ding, Feller, Lei, and Sekhon]{damour2021overlap}
Alexander D'Amour, Peng Ding, Avi Feller, Lihua Lei, and Jasjeet Sekhon.
\newblock Overlap in observational studies with high-dimensional covariates.
\newblock \emph{Journal of Econometrics}, 221\penalty0 (2):\penalty0 644--654, 2021.

\bibitem[Dorie et~al.(2019)Dorie, Hill, Shalit, Scott, and Cervone]{dorie2019automated}
Vincent Dorie, Jennifer Hill, Uri Shalit, Marc Scott, and Dan Cervone.
\newblock Automated versus do-it-yourself methods for causal inference: Lessons learned from a data analysis competition.
\newblock \emph{Statistical Science}, 34\penalty0 (1):\penalty0 43--68, 2019.

\bibitem[Fisher(2024)]{fisher2024inverse}
Aaron Fisher.
\newblock Inverse-variance weighting for estimation of heterogeneous treatment effects.
\newblock In \emph{Proceedings of the 41st International Conference on Machine Learning}, volume 235 of \emph{Proceedings of Machine Learning Research}, pages 13706--13733, 2024.

\bibitem[Gliszczy{\'n}ska-Schroeder(2026)]{gliszczynska2026kernel}
Karolina Gliszczy{\'n}ska-Schroeder.
\newblock Kernel balancing in tree-based methods.
\newblock \emph{arXiv preprint arXiv:2609.29440}, 2026.

\bibitem[Gretton et~al.(2012)Gretton, Borgwardt, Rasch, Sch{\"o}lkopf, and Smola]{gretton2012kernel}
Arthur Gretton, Karsten~M. Borgwardt, Malte~J. Rasch, Bernhard Sch{\"o}lkopf, and Alexander Smola.
\newblock A kernel two-sample test.
\newblock \emph{Journal of Machine Learning Research}, 13:\penalty0 723--773, 2012.

\bibitem[Hahn et~al.(2020)Hahn, Murray, and Carvalho]{hahn2020bayesian}
P.~Richard Hahn, Jared~S. Murray, and Carlos~M. Carvalho.
\newblock {Bayesian} regression tree models for causal inference: Regularization, confounding, and heterogeneous effects.
\newblock \emph{Bayesian Analysis}, 15\penalty0 (3):\penalty0 965--1056, 2020.

\bibitem[Hainmueller(2012)]{hainmueller2012entropy}
Jens Hainmueller.
\newblock Entropy balancing for causal effects: A multivariate reweighting method to produce balanced samples in observational studies.
\newblock \emph{Political Analysis}, 20\penalty0 (1):\penalty0 25--46, 2012.

\bibitem[Hill(2011)]{hill2011bayesian}
Jennifer~L. Hill.
\newblock {Bayesian} nonparametric modeling for causal inference.
\newblock \emph{Journal of Computational and Graphical Statistics}, 20\penalty0 (1):\penalty0 217--240, 2011.

\bibitem[Hollmann et~al.(2025)Hollmann, M{\"u}ller, Purucker, Krishnakumar, K{\"o}rfer, Hoo, Schirrmeister, and Hutter]{hollmann2025accurate}
Noah Hollmann, Samuel M{\"u}ller, Lennart Purucker, Arjun Krishnakumar, Max K{\"o}rfer, Shi~Bin Hoo, Robin~Tibor Schirrmeister, and Frank Hutter.
\newblock Accurate predictions on small data with a tabular foundation model.
\newblock \emph{Nature}, 637\penalty0 (8045):\penalty0 319--326, 2025.

\bibitem[Huling and Mak(2024)]{huling2024energy}
Jared~D. Huling and Simon Mak.
\newblock Energy balancing of covariate distributions.
\newblock \emph{Journal of Causal Inference}, 12\penalty0 (1):\penalty0 20220029, 2024.

\bibitem[Imai and Ratkovic(2014)]{imai2014covariate}
Kosuke Imai and Marc Ratkovic.
\newblock Covariate balancing propensity score.
\newblock \emph{Journal of the Royal Statistical Society: Series B (Statistical Methodology)}, 76\penalty0 (1):\penalty0 243--263, 2014.

\bibitem[Kallus(2020)]{kallus2020generalized}
Nathan Kallus.
\newblock Generalized optimal matching methods for causal inference.
\newblock \emph{Journal of Machine Learning Research}, 21\penalty0 (62):\penalty0 1--54, 2020.

\bibitem[Kennedy(2023)]{kennedy2023towards}
Edward~H. Kennedy.
\newblock Towards optimal doubly robust estimation of heterogeneous causal effects.
\newblock \emph{Electronic Journal of Statistics}, 17\penalty0 (2):\penalty0 3008--3049, 2023.

\bibitem[K{\"u}nzel et~al.(2019)K{\"u}nzel, Sekhon, Bickel, and Yu]{kunzel2019metalearners}
S{\"o}ren~R. K{\"u}nzel, Jasjeet~S. Sekhon, Peter~J. Bickel, and Bin Yu.
\newblock Metalearners for estimating heterogeneous treatment effects using machine learning.
\newblock \emph{Proceedings of the National Academy of Sciences}, 116\penalty0 (10):\penalty0 4156--4165, 2019.

\bibitem[Li et~al.(2018)Li, Morgan, and Zaslavsky]{li2018balancing}
Fan Li, Kari~Lock Morgan, and Alan~M. Zaslavsky.
\newblock Balancing covariates via propensity score weighting.
\newblock \emph{Journal of the American Statistical Association}, 113\penalty0 (521):\penalty0 390--400, 2018.

\bibitem[Ma et~al.(2026)Ma, Frauen, Javurek, and Feuerriegel]{ma2025foundation}
Yuchen Ma, Dennis Frauen, Emil Javurek, and Stefan Feuerriegel.
\newblock Foundation models for causal inference via prior-data fitted networks.
\newblock In \emph{International Conference on Learning Representations}, 2026.

\bibitem[Melnychuk et~al.(2026)Melnychuk, Frauen, Schweisthal, and Feuerriegel]{melnychuk2026overlap}
Valentyn Melnychuk, Dennis Frauen, Jonas Schweisthal, and Stefan Feuerriegel.
\newblock Overlap-adaptive regularization for conditional average treatment effect estimation.
\newblock In \emph{International Conference on Learning Representations}, 2026.

\bibitem[Meng and Qiao(2022)]{meng2022augmented}
Haomiao Meng and Xingye Qiao.
\newblock Augmented direct learning for conditional average treatment effect estimation with double robustness.
\newblock \emph{Electronic Journal of Statistics}, 16\penalty0 (1):\penalty0 3523--3560, 2022.

\bibitem[Morzywo{\l}ek et~al.(2026)Morzywo{\l}ek, Decruyenaere, and Vansteelandt]{morzywolek2023weighted}
Pawe{\l} Morzywo{\l}ek, Johan Decruyenaere, and Stijn Vansteelandt.
\newblock On weighted orthogonal learners for heterogeneous treatment effects.
\newblock \emph{Statistical Science}, 41\penalty0 (3):\penalty0 598--614, 2026.

\bibitem[Nie and Wager(2021)]{nie2021quasi}
Xinkun Nie and Stefan Wager.
\newblock Quasi-oracle estimation of heterogeneous treatment effects.
\newblock \emph{Biometrika}, 108\penalty0 (2):\penalty0 299--319, 2021.

\bibitem[Phillips et~al.(2023)Phillips, van~der Laan, Lee, and Gruber]{phillips2023practical}
Rachael~V. Phillips, Mark~J. van~der Laan, Hana Lee, and Susan Gruber.
\newblock Practical considerations for specifying a {Super Learner}.
\newblock \emph{International Journal of Epidemiology}, 52\penalty0 (4):\penalty0 1276--1285, 2023.

\bibitem[Robins et~al.(1994)Robins, Rotnitzky, and Zhao]{robins1994estimation}
James~M. Robins, Andrea Rotnitzky, and Lue~Ping Zhao.
\newblock Estimation of regression coefficients when some regressors are not always observed.
\newblock \emph{Journal of the American Statistical Association}, 89\penalty0 (427):\penalty0 846--866, 1994.

\bibitem[Robins et~al.(2000)Robins, Hern{\'a}n, and Brumback]{robins2000marginal}
James~M. Robins, Miguel~{\'A}ngel Hern{\'a}n, and Babette Brumback.
\newblock Marginal structural models and causal inference in epidemiology.
\newblock \emph{Epidemiology}, 11\penalty0 (5):\penalty0 550--560, 2000.

\bibitem[Rosenbaum and Rubin(1983)]{rosenbaum1983central}
Paul~R. Rosenbaum and Donald~B. Rubin.
\newblock The central role of the propensity score in observational studies for causal effects.
\newblock \emph{Biometrika}, 70\penalty0 (1):\penalty0 41--55, 1983.

\bibitem[Rubin(1974)]{rubin1974estimating}
Donald~B. Rubin.
\newblock Estimating causal effects of treatments in randomized and nonrandomized studies.
\newblock \emph{Journal of Educational Psychology}, 66\penalty0 (5):\penalty0 688--701, 1974.

\bibitem[Shalit et~al.(2017)Shalit, Johansson, and Sontag]{shalit2017estimating}
Uri Shalit, Fredrik~D. Johansson, and David Sontag.
\newblock Estimating individual treatment effect: Generalization bounds and algorithms.
\newblock In \emph{Proceedings of the 34th International Conference on Machine Learning}, volume~70 of \emph{Proceedings of Machine Learning Research}, pages 3076--3085, 2017.

\bibitem[Shi et~al.(2019)Shi, Blei, and Veitch]{shi2019adapting}
Claudia Shi, David~M. Blei, and Victor Veitch.
\newblock Adapting neural networks for the estimation of treatment effects.
\newblock In \emph{Advances in Neural Information Processing Systems}, volume~32, pages 2503--2513, 2019.

\bibitem[Sz{\'e}kely et~al.(2007)Sz{\'e}kely, Rizzo, and Bakirov]{szekely2007measuring}
G{\'a}bor~J. Sz{\'e}kely, Maria~L. Rizzo, and Nail~K. Bakirov.
\newblock Measuring and testing dependence by correlation of distances.
\newblock \emph{The Annals of Statistics}, 35\penalty0 (6):\penalty0 2769--2794, 2007.

\bibitem[Tian et~al.(2014)Tian, Alizadeh, Gentles, and Tibshirani]{tian2014simple}
Lu~Tian, Ash~A. Alizadeh, Andrew~J. Gentles, and Robert Tibshirani.
\newblock A simple method for estimating interactions between a treatment and a large number of covariates.
\newblock \emph{Journal of the American Statistical Association}, 109\penalty0 (508):\penalty0 1517--1532, 2014.

\bibitem[van~der Laan et~al.(2007)van~der Laan, Polley, and Hubbard]{vanderlaan2007super}
Mark~J. van~der Laan, Eric~C. Polley, and Alan~E. Hubbard.
\newblock {Super Learner}.
\newblock \emph{Statistical Applications in Genetics and Molecular Biology}, 6\penalty0 (1):\penalty0 Article 25, 2007.

\bibitem[Wager and Athey(2018)]{wager2018estimation}
Stefan Wager and Susan Athey.
\newblock Estimation and inference of heterogeneous treatment effects using random forests.
\newblock \emph{Journal of the American Statistical Association}, 113\penalty0 (523):\penalty0 1228--1242, 2018.

\bibitem[Wong and Chan(2018)]{wong2018kernel}
Raymond K.~W. Wong and Kwun Chuen~Gary Chan.
\newblock Kernel-based covariate functional balancing for observational studies.
\newblock \emph{Biometrika}, 105\penalty0 (1):\penalty0 199--213, 2018.

\bibitem[Zhao and Percival(2017)]{zhao2017entropy}
Qingyuan Zhao and Daniel Percival.
\newblock Entropy balancing is doubly robust.
\newblock \emph{Journal of Causal Inference}, 5\penalty0 (1):\penalty0 20160010, 2017.

\end{thebibliography}

\appendix

\clearpage
\section{Related work}\label{app:related}

\paragraph{Balance and outcome models for average effects.}
For the average effect, the bias of an augmented weighting estimator equals the imbalance of the weights measured on the error of the outcome model. Augmented estimators are therefore consistent if either the weights or the outcome model is right \citep{robins1994estimation,bang2005doubly}. Balancing weights fit the same pattern: entropy balancing is doubly robust for a linear outcome and a logistic propensity \citep{zhao2017entropy}, approximate residual balancing bounds the bias by the imbalance of the weights times the error of a sparse outcome model \citep{athey2018approximate}, and kernel balancing gives a worst-case version of the same bound \citep{wong2018kernel,kallus2020generalized}; \citet{benmichael2021balancing} review this view. Lemma~\ref{lem:resib} is a pointwise analogue for the CATE. The product of imbalance and outcome error appears at each $x$, through $2\pi_w(x)-1$ and $d(x)$, rather than once for the whole sample. This is why balance that holds only on average, such as equal means, can leave the CATE biased where the two factors meet.

\paragraph{Weights in orthogonal CATE learners.}
\citet{morzywolek2023weighted} show that the DR- and R-learners belong to one family of Neyman-orthogonal learners indexed by a weight on the loss; the weight sets the population the learner targets, and $\pi(1-\pi)$ recovers the R-learner. \citet{fisher2024inverse} chooses this weight to minimize variance, and \citet{melnychuk2026overlap} use overlap to set the strength of regularization. In this line the weights are functions of the propensity score, chosen for efficiency or for the target. We study weights chosen for balance, several of which never estimate a propensity score, and show that inside the RD-learner they also remove bias. The same weights would hurt the DR-learner: its bias is already second order, and weights that move $\pi_w$ toward $1/2$ make it first order again (Appendix~\ref{app:proofs-dr}).

\paragraph{Balance in representation learning.}
Counterfactual regression penalizes the distance between the groups' learned representations \citep{shalit2017estimating}, DragonNet adds a propensity head and targeted regularization \citep{shi2019adapting}, and \citet{assaad2021counterfactual} combine representation balance with balancing weights. \citet{gliszczynska2026kernel} puts kernel balancing weights into causal forests and the X-learner. Each changes the learner together with the weights. Benchmarks of CATE learners compare learner families \citep{curth2021nonparametric} and show that semi-synthetic designs can favor some families over others \citep{curth2021really}, which our ACIC 2016 results also show.

\paragraph{Foundation models.}
CausalPFN and CausalFM pretrain transformers on simulated causal problems and estimate effects in context \citep{balazadeh2025causalpfn,ma2025foundation}. We use the general-purpose TabPFN only as a component of the RD-learner, to ask whether a stronger outcome model leaves the weights anything to correct.

\clearpage
\section{Proofs for Section~\ref{sec:theory}}\label{app:proofs}

Throughout, $w(x,a)\ge0$ is a fixed function of the features and treatment, $w_a=w(x,a)$ at a given $x$, and $\piw$, $\omega$ are as in \eqref{eq:piw-omega}. The main-effect estimate $\muhat$ is fixed, as under cross-fitting, and $d=\mu-\muhat$.

\subsection{The weighted loss and RD-learning}\label{app:proofs-resib}

\citet{meng2022augmented} code treatment as $\Atil\in\{-1,1\}$, write $Y=\mu(X)+\Atil\,\delta(X)+\varepsilon$ with $\delta=\tau/2$, and estimate $\delta$ by minimizing $\sum_i\{Y_i-\muhat(X_i)-\Atil_i f(X_i)\}^2/\hat p_{A_i}(X_i)$, with $\hat p_1=\pihat$ and $\hat p_0=1-\pihat$ (their eq.~3). Since $\Atil_i^2=1$, each term equals $w_i\{\Ytil_i-f(X_i)\}^2$ with inverse propensity weights, so their estimator is \eqref{eq:resib-loss} with $g=f$, up to the normalization of the weights within groups. By \eqref{eq:resib}, $\E[\Ytil\mid X,A=1]=\tau/2+d$ and $\E[\Ytil\mid X,A=0]=\tau/2-d$, and $\mathrm{Var}(\Ytil\mid X,A=a)=\sigma_a^2(X)$, with $\sigma_a^2(x)=\mathrm{Var}(Y\mid X=x,A=a)$.

\subsection{Proof of Lemma~\ref{lem:resib}}\label{app:proofs-lemma}

Fix $x$ with $\omega(x)>0$; below, $\pi$, $w_a$, $\omega$, $\tau$, $d$ and $g^*$ are evaluated at this $x$. Because $w$ depends on $(X,A)$ only, for any number $g$,
\[
\E\big[w(\Ytil-g)^2\mid X=x\big]=\omega\{g-g^*\}^2+\E[w\Ytil^{\,2}\mid x]-\omega\,(g^*)^2,
\qquad g^*=\E[w\Ytil\mid x]/\omega.
\]
The last two terms do not depend on $g$. Taking expectations over $X$ gives part (b) for every $g\in L^2(\omega P_X)$; since $R(g)-R(g^*)$ is the squared distance from $g$ to $g^*$ in this Hilbert space, the minimizer over a closed convex $\mathcal G$ is the projection of $g^*$. For part (a), by Appendix~\ref{app:proofs-resib},
\[
\E[w\Ytil\mid x]=\pi w_1\Big(\frac{\tau}{2}+d\Big)+(1-\pi)w_0\Big(\frac{\tau}{2}-d\Big)=\omega\,\frac{\tau}{2}+\{\pi w_1-(1-\pi)w_0\}\,d .
\]
Dividing by $\omega$ and using $\{\pi w_1-(1-\pi)w_0\}/\omega=2\piw-1$, which follows from \eqref{eq:piw-omega},
\[
g^*=\frac{\tau}{2}+(2\piw-1)\,d ,
\]
and doubling gives \eqref{eq:lemma1}.

\subsection{Consequences of Lemma~\ref{lem:resib}}\label{app:proofs-balance}

\paragraph{Balance gives $\piw=1/2$.} Normalizing within groups is the sample version of $\E[w\,\mathbb{I}\{A=1\}]=\E[w\,\mathbb{I}\{A=0\}]=c$, so the weighted feature densities of the groups are $\pi w_1 f/c$ and $(1-\pi)w_0 f/c$, with $f$ the feature density. They are equal exactly when $\pi w_1=(1-\pi)w_0$, that is, when $\piw=1/2$. With unequal group totals $c_1\ne c_0$, equal weighted distributions would instead give $\piw=c_1/(c_1+c_0)$, and the bias would not vanish; this is why the weights are normalized within groups.

\paragraph{Propensity weights after normalization.}\label{app:proofs-propensity} Let $w_1=h(\pihat)/\pihat$ and $w_0=h(\pihat)/(1-\pihat)$ for some $h>0$ ($h=1$: inverse propensity; $h=\pihat(1-\pihat)$: overlap weights), normalized within groups by $c_1(h)=\E[\pi h(\pihat)/\pihat]$ and $c_0(h)=\E[(1-\pi)h(\pihat)/(1-\pihat)]$. By \eqref{eq:piw-omega},
\[
\frac{\piw}{1-\piw}=\frac{\pi/(1-\pi)}{\pihat/(1-\pihat)}\cdot\frac{c_0(h)}{c_1(h)} .
\]
The first factor does not depend on $h$; the second does, so these weightings share $\piw$ only up to a constant factor on the odds scale and in general leave different biases. If the odds of $\pihat$ are a constant multiple $k$ of those of $\pi$, then $(1-\pi)/(1-\pihat)=k\,\pi/\pihat$ pointwise, so $c_0(h)=k\,c_1(h)$ and $\piw\equiv1/2$ for every $h$; $\pihat=\pi$ is the case $k=1$.

\paragraph{Approximation without displacement.}\label{app:proofs-retarget} Part (b) acts even when $d=0$. Let $X\in\{0,1\}$ with equal probabilities, $\pi(0)=0.1$, $\pi(1)=0.5$, $\mu=0$, $\tau(X)=X$, no outcome noise, $\muhat=\mu$, and let $\mathcal G$ be the constants. Inverse propensity and overlap weights from the true $\pi$, normalized within groups, both give $\piw\equiv1/2$ and $g^*=\tau/2$, but $\omega\propto1$ for the first and $\omega\propto\pi(1-\pi)$ for the second. Projecting $\tau/2$ onto the constants in $L^2(\omega P_X)$ gives $\hat\tau=0.500$ and $\hat\tau=0.25/0.34=0.735$, with population PEHE $0.500$ and $0.553$. There is no bias and no estimation variance; the difference comes from the weighted projection alone.

\paragraph{The noise term.}\label{app:proofs-noise} Part (a) concerns the mean of the weighted regression target; $d$ also changes its spread. Given $X=x$, the weighted pseudo-population mixes the two groups in proportions $\piw$ and $1-\piw$, whose pseudo-outcomes have means $\tau/2\pm d$ and variances $\sigma_1^2$ and $\sigma_0^2$ (Appendix~\ref{app:proofs-resib}). Hence
\[
\mathrm{Var}_w(\Ytil\mid X=x)=\piw\sigma_1^2+(1-\piw)\sigma_0^2+4\piw(1-\piw)\,d^2 .
\]
The last term is largest, $d^2$, exactly when the groups are balanced and the bias of (a) vanishes. A fit with $\muhat$ is therefore noisier than the oracle fit with $\mu$ even without bias, and the oracle gap of Section~\ref{sec:res-mechanism}, PEHE with $\muhat$ minus PEHE with $\mu$, combines the bias of (a), this added variance and the behavior of the fitted second stage: it is a performance gap, not a bias.

\paragraph{Balance in a scarce region.} Balance on a region $R$ means $\pi w_1=(1-\pi)w_0$ there, so $\omega=2\pi w_1$ on $R$. If $w(x,1)\le M$ on $R$, then $\int_R\omega\,\mathrm dP_X\le 2M\,\Prob(X\in R,A=1)$, which is small when treated units in $R$ are rare; the same holds with the groups' roles swapped. Balanced, bounded weights can therefore give a scarce region only a small share of the target.

\subsection{Between-group balance and the bias of a fixed-basis second stage}\label{app:proofs-mmd}

\begin{proposition}[Between-group discrepancy]\label{prop:mmd}
Let the second stage be weighted least squares on basis functions $g_1,\dots,g_K$ that are fixed given the features and treatments (linear models, fixed splines). Relative to the same weighted fit applied to $\tau/2$, the conditional bias of the coefficients is $G_w^{-1}\Delta_w$, with $G_w$ the weighted Gram matrix and
\[
\Delta_{w,k}=\int g_k\,d\ \mathrm d\big(\Fnaw{1}-\Fnaw{0}\big),\qquad
|\Delta_{w,k}|\le \|g_k d\|_{\mathcal H}\cdot \MMD_k\big(\Fnaw{1},\Fnaw{0}\big)
\]
whenever $g_kd$ lies in the reproducing kernel Hilbert space $\mathcal H$ of a kernel $k$. The bias is thus a signed discrepancy between the weighted groups, bounded through the MMD, the norms $\|g_kd\|_{\mathcal H}$ and $G_w^{-1}$. The MMD bounds its size but not its sign or direction, so two weightings with the same MMD can leave different biases. For data-adaptive second stages, whose basis depends on $\Ytil$, the statement does not apply, and Section~\ref{sec:res-mechanism} checks the relation empirically.
\end{proposition}

\begin{proof}
With $\mathbf g=(g_1,\dots,g_K)^\top$ and $G_w=\sum_i w_i\,\mathbf g(X_i)\mathbf g(X_i)^\top$ invertible, $\hat\beta=G_w^{-1}\sum_i w_i\,\mathbf g(X_i)\Ytil_i$. Substituting \eqref{eq:resib} and conditioning on features and treatments, on which the weights depend,
\[
\E[\hat\beta\mid X_{1:n},A_{1:n}]=G_w^{-1}\sum_i w_i\,\mathbf g(X_i)\,\frac{\tau(X_i)}{2}+G_w^{-1}\Delta_w,\qquad
\Delta_{w,k}=\sum_i w_i\Atil_i\,g_k(X_i)\,d(X_i).
\]
Since $\Atil_i=\pm1$ by group and $\Fnaw{a}=\sum_{i:A_i=a}w_i\delta_{X_i}$, $\Delta_{w,k}=\int g_kd\,\mathrm d\Fnaw{1}-\int g_kd\,\mathrm d\Fnaw{0}$. If $h=g_kd\in\mathcal H$, then $\int h\,\mathrm d(P-Q)=\langle h,\phi_P-\phi_Q\rangle_{\mathcal H}$ for the mean embeddings $\phi_P=\int k(\cdot,x)\,\mathrm dP(x)$, and the Cauchy--Schwarz inequality gives the bound \citep{gretton2012kernel}.
\end{proof}

\subsection{Why the weights go into the RD-learner}\label{app:proofs-dr}

Weights matter in the RD-learner because it fits both groups in one regression on the features. In a T-learner, weights that depend on $(X,A)$ cannot change each group's target $m_a$. In the DR-learner, with pseudo-outcome $\phi$ \citep{kennedy2023towards} and $e_a=m_a-\hat m_a$, a weighted regression of $\phi$ on $X$ has error
\[
\piw\,\E[\phi\mid x,1]+(1-\piw)\,\E[\phi\mid x,0]-\tau=(\piw-\pihat)\Big(\frac{e_1}{\pihat}+\frac{e_0}{1-\pihat}\Big).
\]
Without weights $\piw=\pi$, and the error is a product of propensity and outcome-model errors, which is the DR-learner's orthogonality. Balancing weights move $\piw$ toward $1/2$ and make the error first order in the outcome-model errors, scaled by $1/\pihat$ or $1/(1-\pihat)$, which is large exactly where overlap is limited.

\clearpage
\section{Data-generating designs}\label{app:designs}

In every simulation, $Y=\mu(X)+(A-1/2)\,\tau(X)+\sigma\varepsilon$ with $\varepsilon\sim N(0,1)$. Each replication draws two training splits of $n=1000$ units and a test set, with $p=25$ features, and every condition has 100 replications. Table~\ref{tab:app-overlap} (Appendix~\ref{app:results}) gives the measured overlap of every condition, together with two diagnostics defined at the end of this appendix.

\paragraph{Designs A--D \citep{nie2021quasi}.} Table~\ref{tab:designs-ad} gives the functions. In Design A the propensity is bounded in $[0.1,0.9]$; in B it is constant. In C and D it lies in $(0,1)$ without a bound away from $0$ and $1$; the share of units with $r<0.05$ is $3.7\%$ in C and $0.5\%$ in D. Design D uses the main effect $(s_1+s_2)/2$ of \citet{nie2021quasi}, so that the two groups' surfaces $\mu+\tau/2=s_1$ and $\mu-\tau/2=s_2$ are unrelated.

\begin{table}[h]
\centering
\caption{Designs A--D. $s_1=(x_1+x_2+x_3)_+$, $s_2=(x_4+x_5)_+$.}
\label{tab:designs-ad}
\footnotesize
\begin{tabular}{@{}lllll@{}}
\toprule
 & $X$ & $\mu(x)$ & $\pi(x)$ & $\tau(x)$ \\
\midrule
A & $U(0,1)^p$ & $\sin(\pi x_1x_2)+2(x_3-\tfrac12)^2+x_4+\tfrac12x_5$ & $\max\{0.1,\min[\sin(\pi x_1x_2),0.9]\}$ & $(x_1+x_2)/2$ \\
B & $N(0,I_p)$ & $\max\{0,x_1+x_2,x_3\}+(x_4+x_5)_+$ & $1/2$ & $x_1+\log(1+e^{x_2})$ \\
C & $N(0,I_p)$ & $2\log(1+e^{x_1+x_2+x_3})$ & $1/(1+e^{x_2+x_3})$ & $1$ \\
D & $N(0,I_p)$ & $(s_1+s_2)/2$ & $1/(1+e^{-x_1}+e^{-x_2})$ & $s_1-s_2$ \\
\bottomrule
\end{tabular}
\end{table}

\paragraph{Overlap sweep.} The design of Section~\ref{sec:data}, in full. With $X\sim N(0,I_{25})$,
\begin{gather*}
\mu(x)=\log(1+e^{x_1+x_2+x_3})+x_4^2/2+\sin x_5,\qquad \tau(x)=1+x_1/2+\mathbb{I}\{x_2>0\}/2,\\
\pi(x)=\mathrm{expit}\{\kappa\,s(x)\},\qquad \kappa\in\{0,0.5,1,1.5,2,3\},
\end{gather*}
and noise level $\sigma=0.5$; $\sigma=2$ is a sensitivity analysis fixed before any result was seen. The index $s$ is standardized to mean zero and unit variance, so $\kappa$ is the log-odds of treatment per standard deviation of $s$, and $\kappa=0$, a randomized trial, is the same for every index. Across conditions only $\kappa$ and the form of $s$ change; $\mu$, $\tau$, $\sigma$, the feature distribution and the sample sizes do not, so differences along $\kappa$ come from assignment alone. The three indices differ in what a propensity model and a balancing criterion must capture:
\begin{itemize}[leftmargin=*,itemsep=2pt]
\item \emph{Linear,} $s\propto x_1+x_2+x_6+x_7$. A logistic model in $X$ is correctly specified, and equal feature means in the two groups balance the index. The confounders $x_1,x_2$ enter $\mu$ and $\tau$, while $x_6,x_7$ affect treatment only. At $\kappa=3$, $\E[\pi(1-\pi)]=0.114$ and $33\%$ of units have $r<0.05$.
\item \emph{Nonlinear,} $s\propto x_1x_2+x_1^2/2+\mathrm{sign}(x_6)+x_2x_7/2$. A logistic model in $X$ is misspecified, and equal feature means leave the index imbalanced. At $\kappa=3$, $\E[\pi(1-\pi)]=0.116$ and $25\%$ of units have $r<0.05$.
\item \emph{Targeted,} $s\propto\mu$. Units with the best prognosis are the most likely to be treated \citep{hahn2020bayesian}, so all of the imbalance is imbalance in the main effect. At $\kappa=3$, $\E[\pi(1-\pi)]=0.119$ and $31\%$ of units have $r<0.05$.
\end{itemize}
At $\kappa=0$, $\E[\pi(1-\pi)]=0.25$ and no unit has $r<0.05$; Table~\ref{tab:app-overlap} gives the intermediate values of $\kappa$.

\paragraph{IHDP.} The 747 units and 25 features of the Infant Health and Development Program, with 100 realizations of response surface B \citep{hill2011bayesian}, each split into 672 training and 75 test units. The treated children of nonwhite mothers are removed by construction, leaving 139 treated and 608 untreated units, so positivity fails in that part of the feature space. Because the outcome scale varies across realizations, PEHE is divided by the standard deviation of the training outcome \citep{curth2021really}.

\paragraph{ACIC 2016.} The 4802 units and real covariates of \citet{dorie2019automated}. The competition's generator builds the propensity and the two outcome surfaces from transformed covariates, according to the levels of a few factors: the form of the assignment model, the target share of treated units, overlap, the form of the response model, alignment (the share of response-surface terms copied from the assignment model) and the degree of heterogeneity. Each replication draws new functions, and the outcome noise has standard deviation 1. The learners see the covariates as given, with factors one-hot encoded (79 columns), not the generator's transformed covariates. All five settings have an exponential response model, a low target share of treated units and high heterogeneity, and differ from setting 7 in one factor (Table~\ref{tab:acic-settings}).

\begin{table}[h]
\centering
\caption{ACIC 2016 settings. Treated share and $r<0.05$ are measured from the true propensity, averaged over replications (Table~\ref{tab:app-overlap}). The planned role was recorded before any learner was fitted.}
\label{tab:acic-settings}
\footnotesize
\begin{tabular}{@{}llllll>{\raggedright\arraybackslash}p{0.28\textwidth}@{}}
\toprule
Setting & Assignment & Overlap & Alignment & Treated & $r<0.05$ & Planned role \\
\midrule
7 & polynomial & penalized & 0.75 & 28\% & 22\% & base \\
4 & polynomial & full & 0.75 & 35\% & 0.2\% & overlap contrast with 7 \\
8 & polynomial & penalized & 0 & 28\% & 22\% & negative control for \ref{pred:bias} \\
54 & step function & penalized & 0.75 & 28\% & 22\% & 7, step assignment \\
62 & step function & full & 0.75 & 36\% & 0.1\% & 4, step assignment \\
\bottomrule
\end{tabular}
\end{table}

Penalized overlap adds a large negative term to the treatment logit on a corner of the covariate space defined by extreme values of a few randomly chosen covariates. Units in that corner have $\pi\approx0$ and are all untreated: $22\%$ of units on average, and 12--58\% across replications. The competition enforced overlap for the treated units only, since its estimand was the effect on the treated, so the violation is one-sided and in the corner every learner must extrapolate the treated surface. Elsewhere the propensity varies little ($\E[\pi(1-\pi)]=0.22$ under full overlap, against $0.25$ in a randomized trial). Setting 7 against setting 4 therefore contrasts a region without treated units with none, not thin overlap with ample overlap, although we had planned it as an overlap contrast for \ref{pred:bias}.

\paragraph{ACIC 2016: expected outcomes, recorded before fitting.} We chose the settings from properties of the data-generating process only, computed from the truth. Before fitting any learner to ACIC 2016, we recorded the following directional expectations, each tied to a hypothesis of Section~\ref{sec:predictions}:
\begin{enumerate}[label=(\roman*),leftmargin=*,itemsep=1pt]
\item within the RD-learner, MMD3 and EG at or below CBPS, ET and IPWW in settings 7 and 54, and MMD3 $-$ UNIF more negative in 7 than in 4 and in 54 than in 62 (\ref{pred:bias}, \ref{pred:balance});
\item MMD3 $-$ UNIF closer to zero in setting 8 than in setting 7 (\ref{pred:bias});
\item in settings 7 and 54, the X- and T-learners below every weighting in the $r<0.05$ bin (\ref{pred:limits}); that bin holds untreated units only, so the comparison is about extrapolating the treated surface.
\end{enumerate}
Section~\ref{sec:res-acic} and Appendix~\ref{app:res-acic} report how each came out.

\paragraph{ACIC 2016: replications and split.} We generated the replications with the competition's generator (\texttt{aciccomp2016}; R 4.5.2, macOS arm64). They match the released competition files in 483 of the 500 replications. In the other 17, all with penalized overlap, 11--117 of the 4802 units are assigned differently, because a cutoff of the overlap penalty falls on a tied covariate value that platforms resolve differently. On the 483 matching replications (Tables~\ref{tab:app-p1-official} and~\ref{tab:app-p1-official-pehe}) the conclusions are unchanged: the mean contrasts move by at most 0.027, no sign-test decision changes, and two $t$-test decisions do (MMD3 $-$ DR-learner in setting 7 loses significance; MMD3 $-$ DRNet in setting 54 gains it). Each replication is split at random into 80\% training units (two halves of 1921) and 20\% test units (960). We do not use the fixed split of earlier work, which takes the last rows as the test set: the data file is sorted, and those rows differ from the rest (largest absolute standardized mean difference $0.92$, against about $0.09$ under a random split).

\paragraph{Design diagnostics (post hoc).} After the results were seen, we added two diagnostics, computed from the true propensity and reported for every simulated design and ACIC 2016 setting in Table~\ref{tab:app-overlap}. By Lemma~\ref{lem:resib}, the bias of the RD-learner at $x$ is $2\{2\piw(x)-1\}d(x)$, and weights can shrink it only through $2\piw-1$, and only where both groups are present.
\begin{itemize}[leftmargin=*,itemsep=1pt]
\item \emph{Imbalance:} the mean of $(2\piw-1)^2$ over units with $r\ge0.05$, with $\piw$ that of uniform weights normalized within each group. It measures how much room the data leave for weights to act.
\item \emph{SMD of $\mu$:} the treated minus untreated mean of $\mu$, in standard deviations of $\mu$, the difference in prognosis between the groups.
\end{itemize}
Figure~\ref{fig:app-leverage} relates the imbalance to the share of the oracle gap of uniform weights that MMD3 and energy weights remove, and Appendix~\ref{app:res-acic} uses it to read the ACIC 2016 results. We did not change the ACIC 2016 settings on its account: no setting of that benchmark thins overlap gradually with both groups present, and choosing settings after the results would be selection on the outcome.

\clearpage
\section{Implementation}\label{app:implementation}

\paragraph{Order of steps.} Algorithm~\ref{alg:rd} lists the steps of one RD-learner fit in the order the pipeline runs them. It describes how the study was run, not a new estimator: every cell of the study uses it, and the cells differ only in the weighting and the learners passed in. Features are screened on each training split with a distance covariance test \citep{szekely2007measuring}: within each treatment group, each feature $X_j$ is tested against the outcome $Y$ (99 permutations), and $X_j$ is kept if the smaller of its two $p$-values is below $0.05$, without multiplicity adjustment; if fewer than three features pass, the three with the smallest $p$-values are kept. The union of the features kept on the two splits is used, and nuisance functions are cross-fitted across the two splits.

\begin{algorithm}[h]
\caption{One RD-learner fit, as run in every cell of the study. In the oracle refits, $\muhat$ is replaced by the true $\mu$.}
\label{alg:rd}
\begin{algorithmic}[1]
\REQUIRE Training splits $\mathcal D_A$ and $\mathcal D_B$; test features $X^{\mathrm{te}}$; a weighting; an outcome learner; a propensity learner (propensity weights only); a second-stage learner.
\ENSURE $\hat\tau(X^{\mathrm{te}})$
\STATE Screen features on $\mathcal D_A$ and on $\mathcal D_B$; keep the union, and standardize with the pooled training means and standard deviations.
\FOR{$(S,S')\in\{(A,B),(B,A)\}$}
\STATE Fit the outcome regression $\hat Q(x,a)$, and $\pihat$ if needed, on $\mathcal D_S$; predict on $\mathcal D_{S'}$.
\ENDFOR
\STATE For every training unit, set $\muhat(X_i)=\{\hat Q(X_i,1)+\hat Q(X_i,0)\}/2$, $\Atil_i=2A_i-1$ and $\Ytil_i=\Atil_i\{Y_i-\muhat(X_i)\}$.
\STATE Compute the weights $w_i$ on the pooled training sample from $(X,A)$, using the cross-fitted $\pihat$ for propensity weights, and normalize them within each group.
\STATE On the pooled training sample, fit $\hat g$ by minimizing $\sum_i w_i\{\Ytil_i-g(X_i)\}^2$: the weights are observation weights for the SuperLearner and loss weights rescaled to mean one for the NN; TabPFN takes no weights and is run with unit weights $w_i\equiv1$ (UNIT), not normalized within groups.
\RETURN $\hat\tau(X^{\mathrm{te}})=2\hat g(X^{\mathrm{te}})$
\end{algorithmic}
\end{algorithm}

\paragraph{Weights.} All weights use the pooled training sample and are normalized to sum to one within each group, except the unit weights of the TabPFN second stage (UNIT). Unit weights give $\piw=\pi$ in \eqref{eq:piw-omega}, while UNIF multiplies the odds of $\pi$ by $(1-p)/p$, with $p$ the treated share, so the two differ by a constant odds factor that is near one only when $p$ is near $1/2$. With $\pi(x)=p=0.28$, for example, UNIF gives $\piw=1/2$ and no bias, while unit weights give $\piw=0.28$ and bias $-0.88\,d(x)$ by \eqref{eq:lemma1}. Inverse propensity and overlap weights use the cross-fitted $\pihat$, clipped to $[0.01,0.99]$. Covariate balancing propensity scores and entropy balancing balance the means of the screened features \citep{imai2014covariate,hainmueller2012entropy}. For energy and MMD balancing, the Gaussian kernel uses the median pairwise distance as bandwidth, and $\lambda$ in \eqref{eq:threeway} is chosen from a grid of 12 values to minimize the between-group term of the renormalized weights, averaged over 50 subsamples of 80\% of the training units drawn within each group.

\paragraph{Learners.} Every SuperLearner, for nuisances and second stages alike, uses one library fixed before any run (mean, elastic net, MARS, generalized additive model, random forest, and boosted trees of depth 2 and 6), with the number of cross-validation folds set by the rule of \citet{phillips2023practical}. TARNet is tuned within each training split on held-out factual risk. TabPFN v2 uses the \texttt{tabpfn-v2-regressor} checkpoint with default settings and eight internal estimators. The NN second stage uses the second-stage architecture of the CATENets R-learner network \citep{curth2021nonparametric} (three hidden layers of 200 units and two of 100, ELU activations), with the weights rescaled to mean one; it is tuned and early-stopped on the held-out value of its own weighted loss on a 70/30 split of the training sample. No gradient passes from the second stage to the main-effect model, and no units are resampled. Networks are tuned on held-out observed-data risks only, each on its own loss (factual outcome, DR, R or weighted RD-learner risk).

\paragraph{Evaluation.}\label{app:evaluation} Every condition has 100 replications, each with two training splits and an independent test set; no tuning step uses the true CATE. We report the following, with the exhibits that show each:
\begin{enumerate}[leftmargin=*,itemsep=0pt]
\item \emph{PEHE} on the test set, with Monte Carlo standard errors; on IHDP, divided by the standard deviation of the training outcome \citep{curth2021really} (Tables~\ref{tab:app-p1-pehe-sim}, \ref{tab:app-p1-pehe-bench}, \ref{tab:app-p2-pehe-sim} and~\ref{tab:app-p2-pehe-bench}).
\item \emph{Overlap-weighted PEHE}, with weights $\pi(1-\pi)$ from the true propensity, the target of $\omega$ in Lemma~\ref{lem:resib}(b); simulations and ACIC 2016 only, since the propensity of IHDP is unknown (Figure~\ref{fig:app-sweep-ow}, Table~\ref{tab:app-acic-ow}).
\item \emph{PEHE by overlap stratum}: five bins of $r$ (cut points $0.05$, $0.1$, $0.2$, $0.35$), pooled over replications, with the share of test units per bin (Figures~\ref{fig:strata} and~\ref{fig:app-strata-full}, Table~\ref{tab:app-p1-strata-acic}).
\item \emph{Oracle gap}: PEHE with $\muhat$ minus PEHE with the true $\mu$ in the same replication; simulations and ACIC 2016 (Tables~\ref{tab:app-p1-oracle} and~\ref{tab:app-p1-oracle-acic}).
\item \emph{Main-effect error}: RMSE of $d=\mu-\muhat$ on training units, per outcome learner (Table~\ref{tab:app-p2-d}).
\item \emph{Weight diagnostics}: Kish ESS by group, largest absolute SMD, and between-group MMD and energy distance (Table~\ref{tab:app-p1-weights}).
\item \emph{Decisions}: policy regret at the top 20\% (mean true CATE of the top 20\% of test units ranked by the true CATE minus that of the top 20\% ranked by the estimate) and calibration slope (decile means of the true on the estimated CATE; 1 is calibrated) (Table~\ref{tab:app-policy}).
\item \emph{Agreement between metrics}: Kendall's $\tau$ between the ranking of the learners by PEHE and by each other metric (Figure~\ref{fig:app-metric-ranks}).
\item \emph{Tests}: MMD3 minus each comparator on the replications where both fits succeed, by a paired $t$-test (primary) and an exact sign test (ties dropped), each Holm-corrected within a comparator family, a metric and a group of conditions (Designs A--D, the sweep at one $\sigma$, IHDP, ACIC 2016). Families: propensity weights (inverse propensity, overlap), two-way MMD (MMD2), moment balancing (CBPS, entropy), orthogonal learners (DR, R), and other references (uniform, energy, X-learner). Phase 2: MMD3 $-$ uniform for each main-effect learner and second stage, $t$-test, Holm across all conditions (Table~\ref{tab:app-p2-gain}).
\end{enumerate}
The contrasts with inverse propensity, overlap, MMD2, DR and R were planned before the results; the other five contrasts, the correction by family rather than by comparator, and the sign test were added after the first results were seen.

\paragraph{Reproducibility and failures.} The R and Python pipelines generate identical data from shared seeds, verified by a checksum in every replication, so all learners see the same data. A fit counts as a failure if it stops with an error, returns a non-finite prediction, or, for a weighting, puts zero weight on every unit of a group; failures are reported and not replaced. Table~\ref{tab:app-implementation} lists them. Entropy balancing fails in 3 IHDP realizations and in 4--13 replications per ACIC 2016 setting (49 of 500); the CATENets baselines fail in at most 2 replications per condition on ACIC 2016 and at most 3 on IHDP; TabPFN, the TARNet outcome fits and the NN second stage never fail. All runs use one software container fixed by its digest.

\providecommand{\resfig}[2]{\IfFileExists{figures/#1}{\includegraphics[width=#2]{figures/#1}}{\fbox{\parbox[c][0.18\textheight][c]{#2}{\centering\small figure placeholder:\\\texttt{figures/\detokenize{#1}}}}}}
\providecommand{\apptabland}[3]{\begin{table}[p]\centering\rotatebox{90}{\begin{minipage}{\textheight}\centering\caption{#1}\label{#2}\footnotesize\resizebox{\textheight}{!}{\input{figures/#3}}\end{minipage}}\end{table}}
\providecommand{\appfigland}[3]{\begin{figure}[p]\centering\rotatebox{90}{\begin{minipage}{\textheight}\centering\resfig{#1}{\textheight}\caption{#2}\label{#3}\end{minipage}}\end{figure}}

\clearpage
\section{Additional results}\label{app:results}

This appendix gives the numbers behind Section~\ref{sec:results}, in the same order: Phase 1, ACIC 2016, Phase 2, the other metrics, then the measured overlap of every design and the failed fits of every pipeline. Unless stated otherwise, entries are means over 100 replications at $\sigma=0.5$, with Monte Carlo standard errors in parentheses, and the overlap sweep is shown at $\kappa=3$. Paired contrasts report the mean difference in PEHE and, in parentheses, the percentage of replications in which MMD3 has the lower error; $^{*}$ marks a Holm-adjusted paired $t$-test with $p<0.05$ and $^{\dagger}$ a Holm-adjusted sign test with $p<0.05$, with Holm's correction applied within each comparator family across the conditions of its group (Appendix~\ref{app:evaluation}).

In the figures and tables, a variant of the RD-learner is named \emph{first stage}\_\emph{second stage}(\emph{weights}): SL is SuperLearner, TAR is TARNet, NN is the neural-network second stage, Tab is TabPFN, and Oracle uses the true $\mu$ in place of $\muhat$; the weights are those of Table~\ref{tab:weights}. For example, TAR\_NN(MMD3) fits $\muhat$ with TARNet and the second stage with a network under MMD3 weights, and Tab\_Tab(UNIT) uses TabPFN in both stages. A TabPFN second stage takes no weights and uses unit weights (UNIT), not normalized within groups (Section~\ref{sec:grid}). SL\_SL(IPWW) is the RD-learner with inverse propensity weights; the IPW-learner, which regresses an inverse-propensity pseudo-outcome, keeps its name. Where a heatmap names the first stage on the right, its rows give only the second stage and the weights.

\appfigland{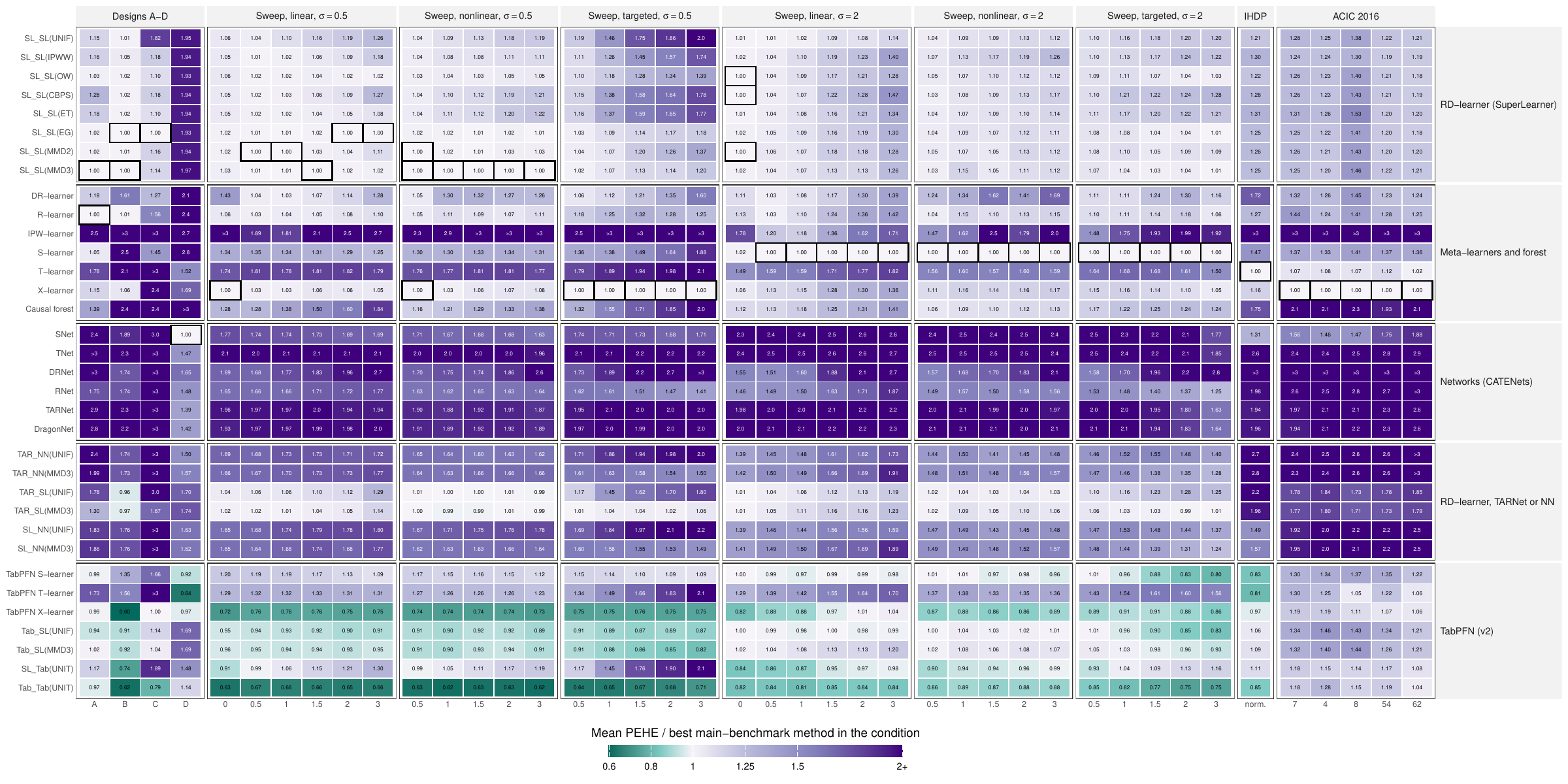}{Both phases across all conditions: Mean PEHE relative to the best main-benchmark learner (Phase 1 and CATENets, excluding oracles), formatted as in Figure~\ref{fig:overview}. The overlap sweep is arranged by propensity form and $\sigma$ (panels), and $\kappa$ (columns).}{fig:app-mix-all}

\subsection{Phase 1}\label{app:res-p1}

\begin{figure}[t]
\centering
\resfig{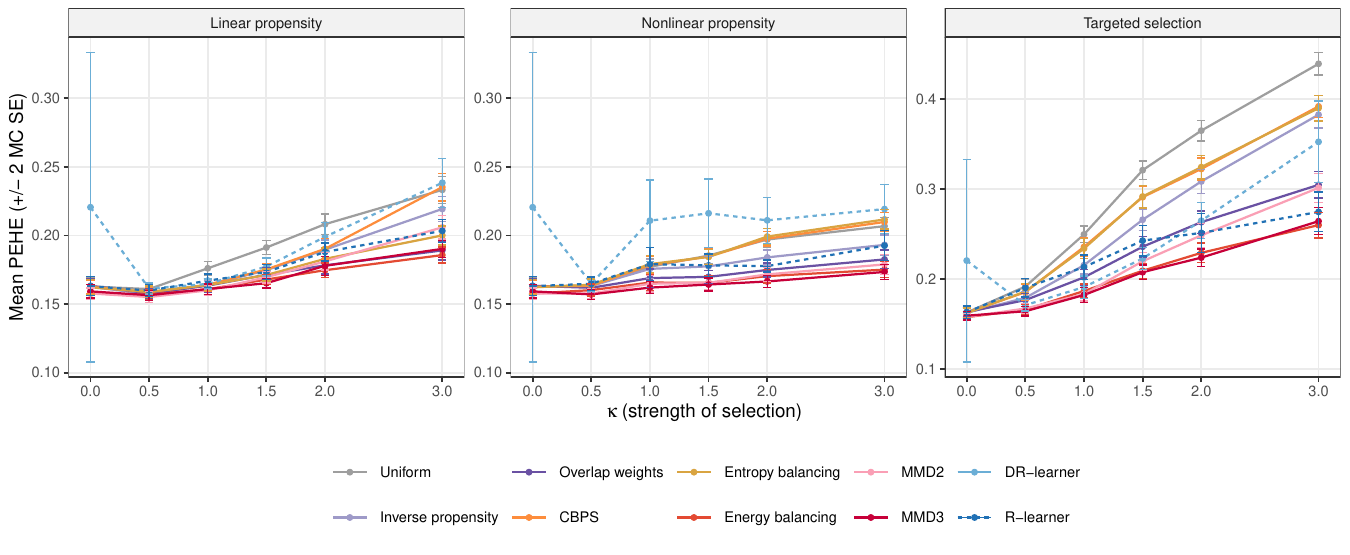}{\textwidth}
\caption{Overlap sweep ($\sigma=0.5$): mean PEHE ($\pm2$ Monte Carlo standard errors) against $\kappa$ for the RD-learner under all eight weightings, with the DR- and R-learners (dashed).}
\label{fig:app-p1-sweep}
\end{figure}

\begin{figure}[t]
\centering
\resfig{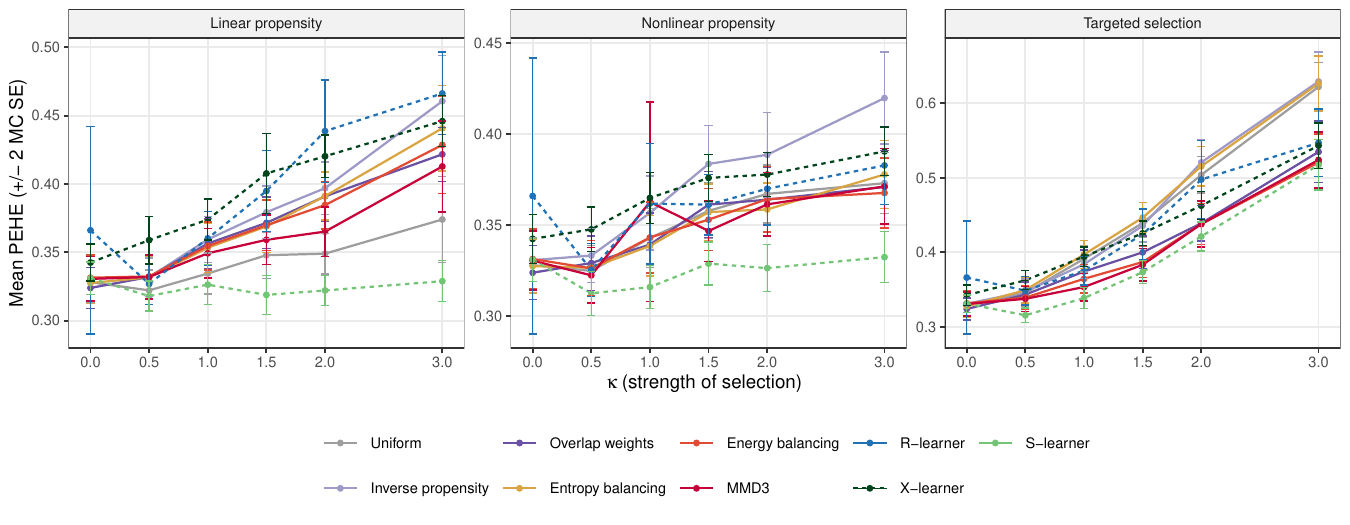}{\textwidth}
\caption{Overlap sweep at $\sigma=2$: mean PEHE ($\pm2$ Monte Carlo standard errors) against $\kappa$ for the RD-learner under six weightings, with the R-, S- and X-learners (dashed).}
\label{fig:app-p1-noise}
\end{figure}

\begin{figure}[t]
\centering
\resfig{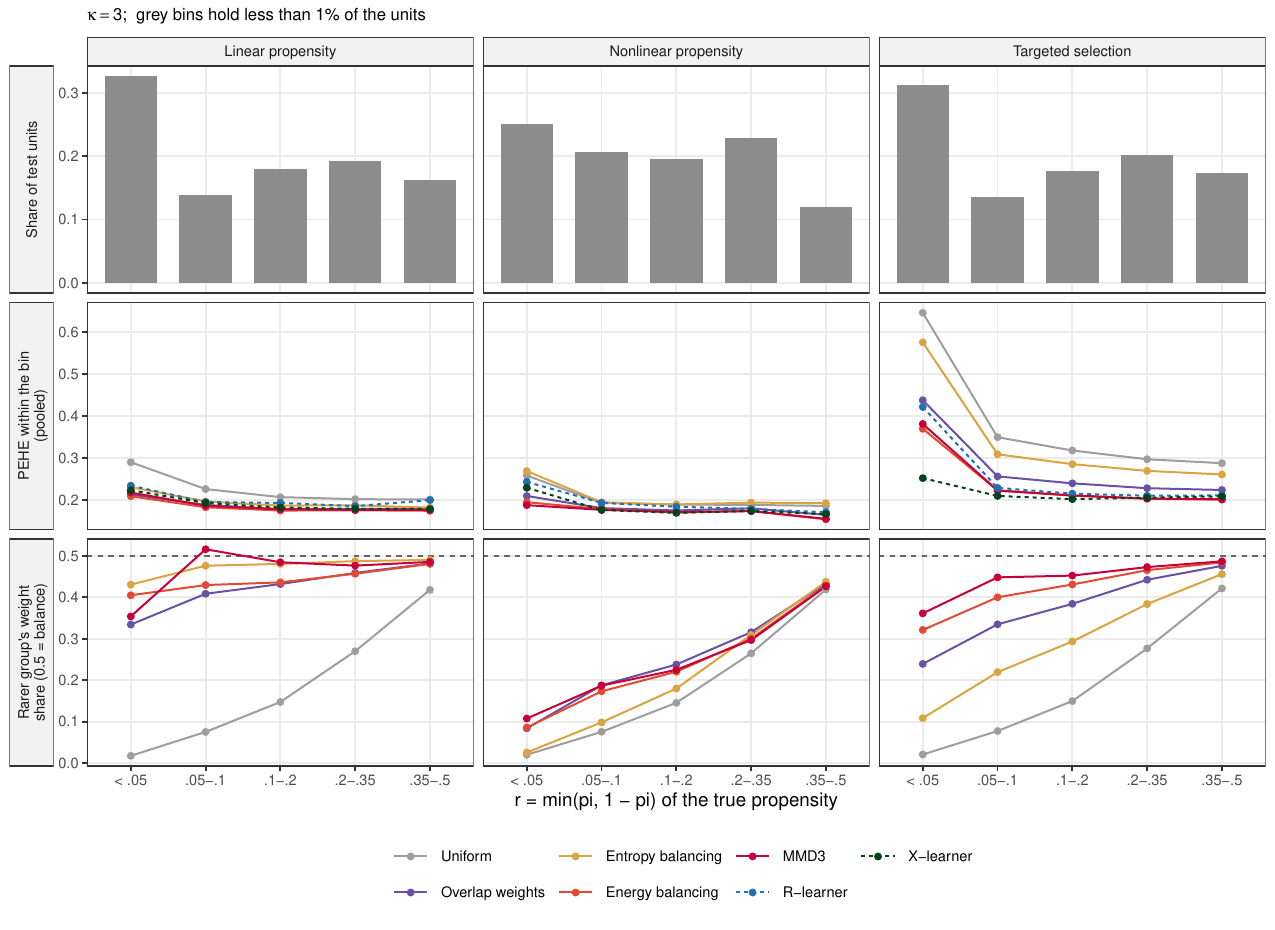}{0.9\textwidth}
\caption{Overlap sweep at $\kappa=3$, by bins of $r=\min\{\pi,1-\pi\}$ of the true propensity, for all three propensity forms: share of test units (top), PEHE within the bin (middle), and the share of weight that the rarer group receives (bottom; $0.5$ = balanced), for the RD-learner under five weightings and the R- and X-learners. Grey bins hold less than 1\% of the units.}
\label{fig:app-strata-full}
\end{figure}

Figure~\ref{fig:app-p1-all} shows all eight weightings of the RD-learner in every condition, scaled to the best Phase 1 learner. Figures~\ref{fig:app-p1-sweep} and~\ref{fig:app-p1-noise} show the sweep with all eight weightings at $\sigma=0.5$ and the sweep at $\sigma=2$, and Figure~\ref{fig:app-strata-full} the analysis by $r$ of Figure~\ref{fig:strata} for all three propensity forms. Tables~\ref{tab:app-p1-pehe-sim} and~\ref{tab:app-p1-pehe-bench} give the PEHE behind the heatmaps, Table~\ref{tab:app-p1-contrasts} the paired contrasts of MMD3 with every other Phase 1 learner, Table~\ref{tab:app-p1-oracle} the oracle gap of each weighting, and Table~\ref{tab:app-p1-weights} the balance and effective sample size that each weighting achieves.

\paragraph{Propensity and mean-balancing weights.} Under targeted selection at $\kappa=3$, covariate balancing propensity scores and entropy balancing reach PEHE $0.39$ against $0.44$ for uniform weights, and under the nonlinear propensity they do no better than uniform weights ($0.21$). MMD3 beats inverse propensity, CBPS and entropy balancing weights by $0.12$--$0.13$ under targeted selection (in 93--98\% of replications) and is indistinguishable from energy balancing ($+0.004$). Inverse propensity and overlap weights built from one $\pihat$ have the same $\piw$ up to a constant odds factor (Appendix~\ref{app:proofs-propensity}) but different errors ($0.383$ against $0.305$): by Lemma~\ref{lem:resib}(b), overlap weights give little total weight to units with extreme propensities, where both $|2\piw-1|$ and the weights are largest. In the oracle gap at $\kappa=3$, inverse propensity ($0.231$) and overlap weights ($0.158$) lie between uniform weights ($0.304$) and MMD3 ($0.115$), and MMD3 $-$ MMD2 is $-0.005$ under the nonlinear propensity.

\paragraph{Noise.} At $\sigma=2$ the S-learner is best in every condition with $\kappa>0$ (at $\kappa=3$: $0.329$ against $0.413$ for MMD3 under the linear propensity, $0.517$ against $0.521$ for energy balancing under targeted selection). When noise dominates, a single regression that shrinks the effect toward homogeneity wins, and weights, which remove bias, mainly add variance: MMD3 $-$ UNIF falls to $-0.098$ under targeted selection and turns positive under the linear propensity ($+0.039$).

\appfigland{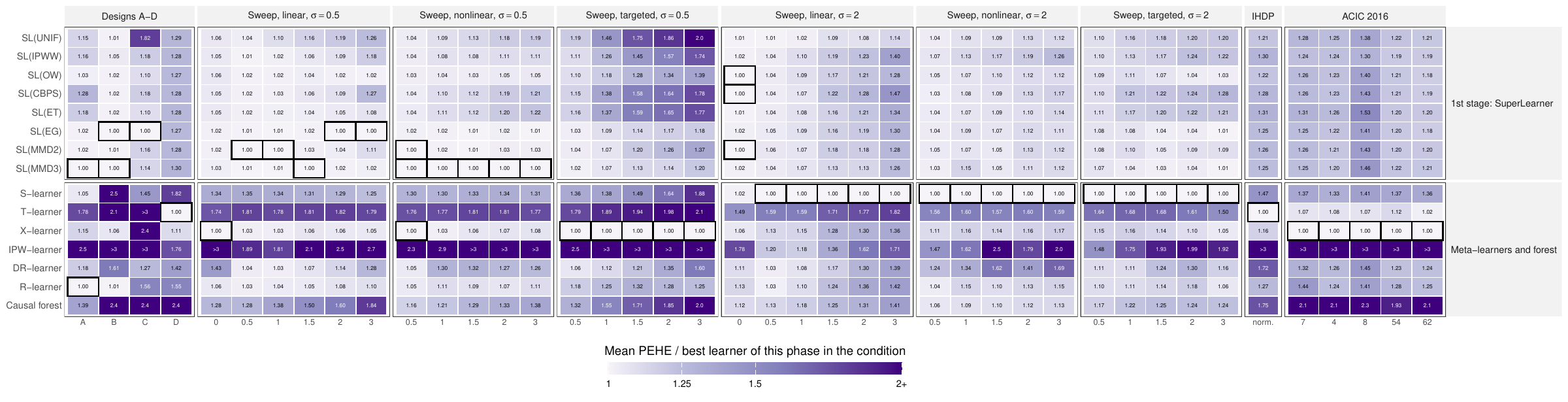}{Phase 1 across all conditions: Mean PEHE relative to the best Phase 1 learner. Boxes mark the best baseline and practical ties ($\le 0.5\%$ gap). Rows show the RD-learner under all eight weightings (SuperLearner in both stages) alongside meta-learners and the causal forest. The overlap sweep is arranged by propensity form and $\sigma$ (panels), and $\kappa$ (columns).}{fig:app-p1-all}

\begin{table}[t]
\centering
\caption{Phase 1, simulations: mean PEHE (Monte Carlo standard error). Bold: best Phase 1 learner in the column, oracle fits with the true $\mu$ (Oracle\_SL) excluded.}
\label{tab:app-p1-pehe-sim}
\footnotesize
\resizebox{\textwidth}{!}{\begin{tabular}{lccccccc}
\toprule
Method & A & B & C & D & Sweep lin & Sweep non & Sweep tar \\
\midrule
\multicolumn{8}{l}{\textit{1st stage: SuperLearner}} \\
\quad SL(UNIF) & .107 (.003) & .121 (.002) & .098 (.004) & .361 (.003) & .233 (.005) & .207 (.003) & .440 (.006) \\
\quad SL(IPWW) & .108 (.004) & .125 (.003) & .063 (.004) & .360 (.003) & .219 (.005) & .193 (.004) & .383 (.007) \\
\quad SL(OW) & .096 (.003) & .122 (.002) & .059 (.005) & .358 (.002) & .189 (.003) & .182 (.003) & .305 (.007) \\
\quad SL(CBPS) & .120 (.004) & .122 (.002) & .063 (.005) & .360 (.002) & .235 (.005) & .210 (.003) & .392 (.006) \\
\quad SL(ET) & .110 (.003) & .122 (.002) & .059 (.004) & .359 (.002) & .200 (.003) & .212 (.004) & .390 (.007) \\
\quad SL(EG) & .095 (.003) & \textbf{.120 (.002)} & \textbf{.054 (.004)} & .358 (.003) & \textbf{.186 (.003)} & .175 (.003) & .260 (.007) \\
\quad SL(MMD2) & .095 (.003) & .121 (.002) & .062 (.004) & .359 (.003) & .206 (.004) & .179 (.004) & .302 (.008) \\
\quad SL(MMD3) & .094 (.003) & .120 (.002) & .061 (.004) & .365 (.007) & .190 (.003) & \textbf{.173 (.003)} & .264 (.007) \\
\multicolumn{8}{l}{\textit{1st stage: oracle (true main effect)}} \\
\quad SL(UNIF) & -- & -- & -- & -- & .138 (.001) & .143 (.005) & .136 (.002) \\
\quad SL(MMD3) & -- & -- & -- & -- & .155 (.002) & .153 (.005) & .149 (.002) \\
\multicolumn{8}{l}{\textit{Meta-learners and forest}} \\
\quad S-learner & .099 (.002) & .295 (.007) & .078 (.003) & .512 (.004) & .232 (.003) & .228 (.002) & .414 (.005) \\
\quad T-learner & .167 (.002) & .248 (.002) & .279 (.005) & \textbf{.281 (.003)} & .333 (.004) & .307 (.003) & .454 (.005) \\
\quad X-learner & .107 (.002) & .127 (.002) & .129 (.003) & .313 (.002) & .196 (.002) & .187 (.002) & \textbf{.220 (.003)} \\
\quad IPW-learner & .232 (.009) & .460 (.166) & .528 (.066) & .494 (.011) & .502 (.014) & .536 (.032) & 1.031 (.021) \\
\quad DR-learner & .110 (.004) & .192 (.055) & .068 (.009) & .398 (.005) & .238 (.009) & .219 (.009) & .353 (.023) \\
\quad R-learner & \textbf{.093 (.003)} & .121 (.002) & .084 (.008) & .437 (.010) & .203 (.004) & .193 (.005) & .275 (.011) \\
\quad Causal forest & .130 (.002) & .293 (.003) & .126 (.003) & .688 (.004) & .342 (.004) & .238 (.003) & .451 (.005) \\
\bottomrule
\end{tabular}
}
\end{table}

\begin{table}[t]
\centering
\caption{Phase 1, benchmarks: mean PEHE (Monte Carlo standard error) and median over replications. IHDP$^\dagger$: normalized PEHE. Bold: best Phase 1 learner by mean, oracle fits (Oracle\_SL) excluded.}
\label{tab:app-p1-pehe-bench}
\footnotesize
\resizebox{\textwidth}{!}{\begin{tabular}{lcrcrcrcrcrcr}
\toprule
 & \multicolumn{2}{c}{IHDP$^\dagger$} & \multicolumn{2}{c}{ACIC 7} & \multicolumn{2}{c}{ACIC 4} & \multicolumn{2}{c}{ACIC 8} & \multicolumn{2}{c}{ACIC 54} & \multicolumn{2}{c}{ACIC 62} \\
\cmidrule(lr){2-3}\cmidrule(lr){4-5}\cmidrule(lr){6-7}\cmidrule(lr){8-9}\cmidrule(lr){10-11}\cmidrule(lr){12-13}
Method & mean (SE) & median & mean (SE) & median & mean (SE) & median & mean (SE) & median & mean (SE) & median & mean (SE) & median \\
\midrule
\multicolumn{13}{l}{\textit{1st stage: SuperLearner}} \\
\quad SL(UNIF) & .305 (.013) & .289 & 1.658 (.106) & 1.407 & 1.423 (.135) & 1.031 & 1.431 (.169) & 1.030 & 1.532 (.132) & 1.182 & 1.176 (.113) & .800 \\
\quad SL(IPWW) & .327 (.017) & .296 & 1.604 (.104) & 1.358 & 1.411 (.125) & 1.020 & 1.356 (.110) & 1.051 & 1.495 (.125) & 1.224 & 1.166 (.113) & .796 \\
\quad SL(OW) & .307 (.012) & .285 & 1.633 (.107) & 1.336 & 1.402 (.137) & 1.013 & 1.453 (.137) & 1.003 & 1.511 (.126) & 1.210 & 1.149 (.111) & .774 \\
\quad SL(CBPS) & .323 (.017) & .294 & 1.631 (.103) & 1.365 & 1.400 (.131) & 1.015 & 1.484 (.174) & 1.045 & 1.515 (.128) & 1.196 & 1.159 (.111) & .791 \\
\quad SL(ET) & .330 (.019) & .299 & 1.696 (.117) & 1.376 & 1.439 (.142) & 1.062 & 1.588 (.220) & 1.073 & 1.506 (.124) & 1.206 & 1.173 (.114) & .776 \\
\quad SL(EG) & .316 (.014) & .290 & 1.620 (.105) & 1.358 & 1.392 (.134) & 1.026 & 1.468 (.147) & 1.056 & 1.502 (.124) & 1.118 & 1.152 (.111) & .795 \\
\quad SL(MMD2) & .318 (.014) & .293 & 1.629 (.103) & 1.353 & 1.379 (.130) & 1.003 & 1.483 (.181) & 1.059 & 1.501 (.122) & 1.164 & 1.174 (.114) & .773 \\
\quad SL(MMD3) & .315 (.014) & .300 & 1.613 (.103) & 1.369 & 1.369 (.124) & 1.010 & 1.516 (.192) & 1.053 & 1.524 (.123) & 1.173 & 1.181 (.114) & .823 \\
\multicolumn{13}{l}{\textit{1st stage: oracle (true main effect)}} \\
\quad SL(UNIF) & -- & -- & 1.097 (.132) & .678 & .943 (.101) & .653 & .922 (.086) & .634 & .903 (.091) & .650 & .854 (.101) & .554 \\
\quad SL(MMD3) & -- & -- & 1.044 (.094) & .673 & .943 (.100) & .638 & .916 (.086) & .632 & .921 (.091) & .661 & .866 (.099) & .575 \\
\multicolumn{13}{l}{\textit{Meta-learners and forest}} \\
\quad S-learner & .371 (.018) & .339 & 1.769 (.106) & 1.498 & 1.514 (.117) & 1.198 & 1.463 (.095) & 1.209 & 1.714 (.126) & 1.301 & 1.327 (.109) & 1.055 \\
\quad T-learner & \textbf{.252 (.010)} & .232 & 1.385 (.102) & 1.023 & 1.233 (.118) & .850 & 1.117 (.091) & .790 & 1.408 (.124) & 1.031 & .999 (.097) & .696 \\
\quad X-learner & .291 (.012) & .272 & \textbf{1.294 (.106)} & .949 & \textbf{1.140 (.116)} & .797 & \textbf{1.040 (.093)} & .729 & \textbf{1.253 (.119)} & .921 & \textbf{.976 (.103)} & .697 \\
\quad IPW-learner & 1.156 (.087) & .916 & 8.256 (1.110) & 4.094 & 3.656 (.242) & 2.909 & 5.475 (.689) & 2.878 & 7.707 (1.670) & 3.607 & 3.284 (.246) & 2.695 \\
\quad DR-learner & .434 (.035) & .360 & 1.705 (.110) & 1.471 & 1.437 (.125) & 1.024 & 1.505 (.139) & 1.048 & 1.541 (.116) & 1.252 & 1.206 (.114) & .803 \\
\quad R-learner & .319 (.012) & .289 & 1.870 (.140) & 1.533 & 1.419 (.117) & 1.054 & 1.468 (.103) & 1.171 & 1.602 (.130) & 1.295 & 1.215 (.109) & .858 \\
\quad Causal forest & .441 (.020) & .444 & 2.659 (.121) & 2.462 & 2.443 (.126) & 2.212 & 2.392 (.108) & 2.233 & 2.414 (.144) & 2.187 & 2.025 (.122) & 1.786 \\
\bottomrule
\end{tabular}
}
\end{table}

\begin{table}[p]\centering\rotatebox{90}{\begin{minipage}{\textheight}\centering\caption{MMD3 minus each Phase 1 comparator in the simulations and on IHDP (normalized PEHE). tar, non, lin: targeted, nonlinear and linear propensity of the overlap sweep. Negative values favor MMD3.}\label{tab:app-p1-contrasts}\footnotesize\resizebox{\textheight}{!}{
\begin{tabular}{lrrrrrrrrrrr}
\toprule
Comparator & tar $\kappa{=}1$ & tar $\kappa{=}3$ & non $\kappa{=}1$ & non $\kappa{=}3$ & lin $\kappa{=}1$ & lin $\kappa{=}3$ & A & B & C & D & IHDP \\
\midrule
\multicolumn{12}{l}{\textit{Propensity-based weights}} \\
\quad Inverse propensity & $-$.033\,(85)$^{*}$$^{\dagger}$ & $-$.119\,(93)$^{*}$$^{\dagger}$ & $-$.014\,(68)$^{*}$$^{\dagger}$ & $-$.020\,(85)$^{*}$$^{\dagger}$ & $-$.003\,(56) & $-$.029\,(77)$^{*}$$^{\dagger}$ & $-$.015\,(76)$^{*}$$^{\dagger}$ & $-$.005\,(56) & $-$.002\,(49) & +.005\,(51) & $-$.012\,(57) \\
\quad Overlap weights & $-$.020\,(82)$^{*}$$^{\dagger}$ & $-$.040\,(74)$^{*}$$^{\dagger}$ & $-$.007\,(60)$^{*}$ & $-$.009\,(69)$^{*}$$^{\dagger}$ & $-$.003\,(51) & +.001\,(47) & $-$.002\,(53) & $-$.002\,(58) & +.002\,(47) & +.008\,(41) & +.009\,(43) \\
\multicolumn{12}{l}{\textit{Two-way MMD}} \\
\quad MMD2 & $-$.001\,(47) & $-$.037\,(77)$^{*}$$^{\dagger}$ & $-$.003\,(55) & $-$.005\,(63) & +.001\,(51) & $-$.016\,(71)$^{*}$$^{\dagger}$ & $-$.001\,(49) & $-$.001\,(58) & $-$.001\,(56) & +.006\,(50) & $-$.002\,(47) \\
\multicolumn{12}{l}{\textit{Moment balancing}} \\
\quad CBPS & $-$.054\,(94)$^{*}$$^{\dagger}$ & $-$.128\,(97)$^{*}$$^{\dagger}$ & $-$.016\,(81)$^{*}$$^{\dagger}$ & $-$.036\,(90)$^{*}$$^{\dagger}$ & $-$.003\,(55) & $-$.045\,(85)$^{*}$$^{\dagger}$ & $-$.026\,(80)$^{*}$$^{\dagger}$ & $-$.002\,(57) & $-$.002\,(49) & +.006\,(52) & $-$.008\,(42) \\
\quad Entropy balancing & $-$.052\,(93)$^{*}$$^{\dagger}$ & $-$.126\,(98)$^{*}$$^{\dagger}$ & $-$.017\,(82)$^{*}$$^{\dagger}$ & $-$.038\,(94)$^{*}$$^{\dagger}$ & $-$.003\,(59) & $-$.010\,(56) & $-$.017\,(78)$^{*}$$^{\dagger}$ & $-$.002\,(57) & +.002\,(45) & +.006\,(44) & $-$.014\,(49) \\
\multicolumn{12}{l}{\textit{Orthogonal learners}} \\
\quad DR-learner & $-$.009\,(61) & $-$.088\,(81)$^{*}$$^{\dagger}$ & $-$.049\,(81)$^{*}$$^{\dagger}$ & $-$.046\,(87)$^{*}$$^{\dagger}$ & $-$.004\,(67)$^{\dagger}$ & $-$.048\,(73)$^{*}$$^{\dagger}$ & $-$.016\,(66)$^{*}$$^{\dagger}$ & $-$.072\,(63) & $-$.007\,(43) & $-$.033\,(81)$^{*}$$^{\dagger}$ & $-$.119\,(79)$^{*}$$^{\dagger}$ \\
\quad R-learner & $-$.031\,(79)$^{*}$$^{\dagger}$ & $-$.010\,(49) & $-$.017\,(70)$^{\dagger}$ & $-$.019\,(69)$^{*}$$^{\dagger}$ & $-$.006\,(60) & $-$.013\,(69)$^{*}$$^{\dagger}$ & +.000\,(48) & $-$.001\,(57) & $-$.023\,(56)$^{*}$ & $-$.072\,(99)$^{*}$$^{\dagger}$ & $-$.004\,(52) \\
\multicolumn{12}{l}{\textit{No weighting, energy balancing, X-learner}} \\
\quad Uniform & $-$.067\,(93)$^{*}$$^{\dagger}$ & $-$.175\,(100)$^{*}$$^{\dagger}$ & $-$.015\,(80)$^{*}$$^{\dagger}$ & $-$.033\,(92)$^{*}$$^{\dagger}$ & $-$.015\,(79)$^{*}$$^{\dagger}$ & $-$.043\,(88)$^{*}$$^{\dagger}$ & $-$.013\,(64)$^{*}$$^{\dagger}$ & $-$.001\,(58) & $-$.037\,(85)$^{*}$$^{\dagger}$ & +.004\,(61) & +.010\,(46)$^{*}$ \\
\quad Energy balancing & $-$.004\,(63) & +.004\,(45) & $-$.004\,(50) & $-$.002\,(47) & +.000\,(46) & +.005\,(50) & $-$.001\,(53) & +.000\,(57) & +.007\,(42) & +.008\,(43) & $-$.001\,(49) \\
\quad X-learner & +.012\,(49) & +.044\,(28)$^{*}$$^{\dagger}$ & $-$.004\,(60) & $-$.014\,(73)$^{*}$$^{\dagger}$ & $-$.004\,(62) & $-$.005\,(60) & $-$.013\,(65)$^{*}$$^{\dagger}$ & $-$.007\,(70)$^{*}$$^{\dagger}$ & $-$.067\,(95)$^{*}$$^{\dagger}$ & +.052\,(4)$^{*}$$^{\dagger}$ & +.024\,(43)$^{*}$ \\
\bottomrule
\end{tabular}
}\end{minipage}}\end{table}

\begin{table}[t]
\centering
\caption{Oracle gap along the overlap sweep: mean PEHE with $\muhat$ minus mean PEHE with the true $\mu$ ($\pm$ half-width of a 95\% interval). Bold: smallest gap in the row.}
\label{tab:app-p1-oracle}
\footnotesize
\resizebox{\textwidth}{!}{
\begin{tabular}{lrrrrrrrr}
\toprule
Condition & Uniform & Inverse propensity & Overlap weights & CBPS & Entropy balancing & Energy balancing & MMD2 & MMD3 \\
\midrule
$\kappa = 0$ & .027\,$\pm$\,.006 & .026\,$\pm$\,.006 & .028\,$\pm$\,.006 & .027\,$\pm$\,.005 & .028\,$\pm$\,.005 & \textbf{.020\,$\pm$\,.005} & .022\,$\pm$\,.004 & .023\,$\pm$\,.005 \\
linear, $\kappa = 0.5$ & .023\,$\pm$\,.004 & .019\,$\pm$\,.003 & .020\,$\pm$\,.004 & .021\,$\pm$\,.004 & .021\,$\pm$\,.004 & \textbf{.017\,$\pm$\,.004} & .017\,$\pm$\,.004 & .017\,$\pm$\,.004 \\
linear, $\kappa = 1$ & .040\,$\pm$\,.006 & .025\,$\pm$\,.004 & .025\,$\pm$\,.005 & .025\,$\pm$\,.005 & .025\,$\pm$\,.004 & .021\,$\pm$\,.005 & .021\,$\pm$\,.004 & \textbf{.020\,$\pm$\,.005} \\
linear, $\kappa = 1.5$ & .054\,$\pm$\,.006 & .032\,$\pm$\,.005 & .030\,$\pm$\,.006 & .031\,$\pm$\,.006 & .028\,$\pm$\,.005 & .024\,$\pm$\,.004 & .027\,$\pm$\,.005 & \textbf{.021\,$\pm$\,.005} \\
linear, $\kappa = 2$ & .071\,$\pm$\,.008 & .040\,$\pm$\,.007 & .035\,$\pm$\,.007 & .038\,$\pm$\,.008 & .038\,$\pm$\,.009 & \textbf{.029\,$\pm$\,.006} & .036\,$\pm$\,.007 & .031\,$\pm$\,.008 \\
linear, $\kappa = 3$ & .095\,$\pm$\,.010 & .060\,$\pm$\,.009 & .037\,$\pm$\,.007 & .061\,$\pm$\,.010 & .041\,$\pm$\,.007 & \textbf{.031\,$\pm$\,.006} & .049\,$\pm$\,.009 & .035\,$\pm$\,.007 \\
nonlinear, $\kappa = 0.5$ & .029\,$\pm$\,.005 & .028\,$\pm$\,.005 & .026\,$\pm$\,.007 & .029\,$\pm$\,.005 & .029\,$\pm$\,.005 & .024\,$\pm$\,.005 & .022\,$\pm$\,.004 & \textbf{.021\,$\pm$\,.004} \\
nonlinear, $\kappa = 1$ & .041\,$\pm$\,.006 & .036\,$\pm$\,.006 & .031\,$\pm$\,.006 & .042\,$\pm$\,.006 & .043\,$\pm$\,.006 & .027\,$\pm$\,.006 & .028\,$\pm$\,.006 & \textbf{.024\,$\pm$\,.004} \\
nonlinear, $\kappa = 1.5$ & .044\,$\pm$\,.011 & .029\,$\pm$\,.014 & .028\,$\pm$\,.007 & .042\,$\pm$\,.014 & .045\,$\pm$\,.008 & .026\,$\pm$\,.005 & \textbf{.020\,$\pm$\,.011} & .020\,$\pm$\,.009 \\
nonlinear, $\kappa = 2$ & .055\,$\pm$\,.009 & .032\,$\pm$\,.014 & .030\,$\pm$\,.006 & .053\,$\pm$\,.012 & .057\,$\pm$\,.009 & .024\,$\pm$\,.008 & .027\,$\pm$\,.005 & \textbf{.018\,$\pm$\,.009} \\
nonlinear, $\kappa = 3$ & .064\,$\pm$\,.012 & .038\,$\pm$\,.014 & .037\,$\pm$\,.010 & .066\,$\pm$\,.012 & .070\,$\pm$\,.010 & .025\,$\pm$\,.012 & .025\,$\pm$\,.014 & \textbf{.021\,$\pm$\,.011} \\
targeted, $\kappa = 0.5$ & .057\,$\pm$\,.008 & .044\,$\pm$\,.008 & .043\,$\pm$\,.008 & .051\,$\pm$\,.009 & .051\,$\pm$\,.009 & .030\,$\pm$\,.006 & .032\,$\pm$\,.007 & \textbf{.028\,$\pm$\,.006} \\
targeted, $\kappa = 1$ & .109\,$\pm$\,.013 & .072\,$\pm$\,.012 & .058\,$\pm$\,.013 & .093\,$\pm$\,.014 & .093\,$\pm$\,.013 & .044\,$\pm$\,.010 & .042\,$\pm$\,.010 & \textbf{.040\,$\pm$\,.010} \\
targeted, $\kappa = 1.5$ & .185\,$\pm$\,.011 & .126\,$\pm$\,.012 & .098\,$\pm$\,.011 & .153\,$\pm$\,.012 & .153\,$\pm$\,.013 & .070\,$\pm$\,.008 & .080\,$\pm$\,.010 & \textbf{.067\,$\pm$\,.009} \\
targeted, $\kappa = 2$ & .229\,$\pm$\,.012 & .160\,$\pm$\,.013 & .119\,$\pm$\,.012 & .178\,$\pm$\,.012 & .182\,$\pm$\,.013 & .084\,$\pm$\,.011 & .103\,$\pm$\,.013 & \textbf{.077\,$\pm$\,.010} \\
targeted, $\kappa = 3$ & .304\,$\pm$\,.013 & .231\,$\pm$\,.016 & .158\,$\pm$\,.015 & .243\,$\pm$\,.013 & .246\,$\pm$\,.015 & \textbf{.111\,$\pm$\,.015} & .149\,$\pm$\,.016 & .115\,$\pm$\,.015 \\
\bottomrule
\end{tabular}
}
\end{table}

\begin{table}[p]
\centering
\caption{Weight diagnostics along the overlap sweep, averaged over replications: Kish effective sample size of each group as a fraction of its size, largest absolute standardized mean difference over the screened covariates, and the between-group MMD and energy distance of the weighted groups.}
\label{tab:app-p1-weights}
\scriptsize
{\def\longtable{\tabular}\def\endlongtable{\endtabular}\let\endhead\relax
\begin{longtable}{llrrrrr}
\toprule
Condition & Weighting & ESS control & ESS treated & max $|$SMD$|$ & MMD & Energy \\
\midrule
\endhead
linear, $\kappa = 1$ & Uniform & 1.00 & 1.00 & 0.459 & 0.1282 & 0.1152 \\
 & Inverse propensity & 0.87 & 0.87 & 0.052 & 0.0222 & 0.0063 \\
 & Overlap weights & 0.90 & 0.90 & 0.046 & 0.0210 & 0.0058 \\
 & CBPS & 0.85 & 0.85 & 0.000 & 0.0167 & 0.0047 \\
 & Entropy balancing & 0.88 & 0.88 & 0.000 & 0.0160 & 0.0045 \\
 & Energy balancing & 0.82 & 0.82 & 0.007 & 0.0048 & 0.0026 \\
 & MMD2 & 0.82 & 0.82 & 0.014 & 0.0043 & 0.0031 \\
 & MMD3 & 0.83 & 0.83 & 0.012 & 0.0043 & 0.0030 \\
\addlinespace[2pt]
linear, $\kappa = 3$ & Uniform & 1.00 & 1.00 & 0.781 & 0.2439 & 0.4353 \\
 & Inverse propensity & 0.31 & 0.30 & 0.229 & 0.0686 & 0.0474 \\
 & Overlap weights & 0.51 & 0.51 & 0.064 & 0.0272 & 0.0110 \\
 & CBPS & 0.18 & 0.18 & 0.000 & 0.0395 & 0.0313 \\
 & Entropy balancing & 0.41 & 0.40 & 0.000 & 0.0229 & 0.0107 \\
 & Energy balancing & 0.47 & 0.47 & 0.038 & 0.0126 & 0.0064 \\
 & MMD2 & 0.37 & 0.36 & 0.070 & 0.0145 & 0.0114 \\
 & MMD3 & 0.45 & 0.45 & 0.051 & 0.0115 & 0.0078 \\
\addlinespace[2pt]
nonlinear, $\kappa = 1$ & Uniform & 1.00 & 1.00 & 0.136 & 0.0478 & 0.0195 \\
 & Inverse propensity & 0.82 & 0.86 & 0.080 & 0.0299 & 0.0102 \\
 & Overlap weights & 0.95 & 0.93 & 0.052 & 0.0227 & 0.0059 \\
 & CBPS & 0.99 & 0.99 & 0.000 & 0.0320 & 0.0086 \\
 & Entropy balancing & 0.99 & 0.99 & 0.000 & 0.0320 & 0.0086 \\
 & Energy balancing & 0.85 & 0.87 & 0.003 & 0.0055 & 0.0024 \\
 & MMD2 & 0.83 & 0.88 & 0.005 & 0.0039 & 0.0028 \\
 & MMD3 & 0.83 & 0.88 & 0.005 & 0.0036 & 0.0027 \\
\addlinespace[2pt]
nonlinear, $\kappa = 3$ & Uniform & 1.00 & 1.00 & 0.418 & 0.0955 & 0.0888 \\
 & Inverse propensity & 0.64 & 0.57 & 0.111 & 0.0391 & 0.0164 \\
 & Overlap weights & 0.76 & 0.75 & 0.072 & 0.0275 & 0.0089 \\
 & CBPS & 0.90 & 0.89 & 0.000 & 0.0461 & 0.0168 \\
 & Entropy balancing & 0.92 & 0.91 & 0.000 & 0.0459 & 0.0166 \\
 & Energy balancing & 0.70 & 0.71 & 0.004 & 0.0094 & 0.0035 \\
 & MMD2 & 0.61 & 0.70 & 0.008 & 0.0061 & 0.0042 \\
 & MMD3 & 0.63 & 0.69 & 0.006 & 0.0055 & 0.0040 \\
\addlinespace[2pt]
targeted, $\kappa = 1$ & Uniform & 1.00 & 1.00 & 0.396 & 0.1322 & 0.1186 \\
 & Inverse propensity & 0.83 & 0.81 & 0.042 & 0.0240 & 0.0067 \\
 & Overlap weights & 0.87 & 0.86 & 0.029 & 0.0210 & 0.0057 \\
 & CBPS & 0.88 & 0.84 & 0.000 & 0.0378 & 0.0114 \\
 & Entropy balancing & 0.88 & 0.89 & 0.000 & 0.0366 & 0.0109 \\
 & Energy balancing & 0.76 & 0.79 & 0.006 & 0.0059 & 0.0027 \\
 & MMD2 & 0.73 & 0.80 & 0.011 & 0.0046 & 0.0033 \\
 & MMD3 & 0.75 & 0.80 & 0.010 & 0.0044 & 0.0031 \\
\addlinespace[2pt]
targeted, $\kappa = 3$ & Uniform & 1.00 & 1.00 & 0.712 & 0.2303 & 0.3501 \\
 & Inverse propensity & 0.48 & 0.27 & 0.177 & 0.0652 & 0.0363 \\
 & Overlap weights & 0.55 & 0.58 & 0.064 & 0.0328 & 0.0112 \\
 & CBPS & 0.62 & 0.33 & 0.000 & 0.0870 & 0.0497 \\
 & Entropy balancing & 0.64 & 0.60 & 0.000 & 0.0767 & 0.0394 \\
 & Energy balancing & 0.49 & 0.47 & 0.016 & 0.0139 & 0.0052 \\
 & MMD2 & 0.39 & 0.39 & 0.034 & 0.0112 & 0.0078 \\
 & MMD3 & 0.44 & 0.45 & 0.027 & 0.0101 & 0.0063 \\
\addlinespace[2pt]
\bottomrule
\end{longtable}
}
\end{table}

\clearpage
\subsection{ACIC 2016}\label{app:res-acic}

Table~\ref{tab:app-p1-contrasts-acic} gives the paired contrasts of MMD3 with every other Phase 1 learner, Table~\ref{tab:app-p1-oracle-acic} the oracle gap of each weighting, and Table~\ref{tab:app-p1-strata-acic} PEHE by bin of $r$, which checks expected outcome (iii) of Appendix~\ref{app:designs}. Tables~\ref{tab:app-p1-official} and~\ref{tab:app-p1-official-pehe} repeat the Phase 1 results on the 483 replications that match the released competition files. By median rather than mean, the TabPFN X-learner beats the X-learner in settings 54 ($0.903$ against $0.921$) and 62 ($0.597$ against $0.697$; Table~\ref{tab:app-p2-pehe-bench}), so the X-learner's lead on ACIC 2016 holds for means only.

\paragraph{Expected outcomes.} Outcome (iii) held: in the region without treated units ($r<0.05$), the X-learner has the lowest error of all Phase 1 and TabPFN learners, $2.82$ against $2.96$--$3.18$ for the eight weightings in setting 7 and $2.27$ against $2.41$--$2.53$ in setting 54; the T-learner does so only in setting 7 (Table~\ref{tab:app-p1-strata-acic}). Outcomes (i) and (ii) did not: the weightings barely differ (MMD3 $-$ UNIF between $-0.054$ and $+0.085$, none significant by the Holm-adjusted paired $t$-test; the Holm-adjusted sign test favors MMD3 only in setting 4, where it is better in 64\% of replications; Table~\ref{tab:app-p1-contrasts-acic}), and MMD3 $-$ UNIF is neither more negative in setting 7 than in setting 4 ($-0.045$ against $-0.054$) nor closer to zero in setting 8 ($+0.085$).

\paragraph{Post hoc reading.} Lemma~\ref{lem:resib} accounts for this after the fact. Estimating $\mu$ is costly (the oracle gap is 27--41\% of PEHE), but the factor that weights can shrink is small where both groups are present: under uniform weights, the mean of $(2\piw-1)^2$ over units with $r\ge0.05$ is $0.035$--$0.074$, against $0.15$--$0.41$ in the sweep at $\kappa\ge1$. Across the 20 conditions with oracle fits, this diagnostic ranks how much of the gap the weights remove (Spearman correlation $0.83$; Figure~\ref{fig:app-leverage}), and setting 8, with no difference in average prognosis between the groups, has a gap similar to that of setting 7 ($0.51$ against $0.56$). This is consistent with a large contribution from the noise term of Appendix~\ref{app:proofs-noise}, which needs no imbalance, but it does not show that the gap is mainly noise: equal average prognosis does not rule out a local bias. The X-learner's overall lead comes mostly from the 75\% of units with $r>0.2$ ($1.03$ against $1.30$ for MMD3 in setting 7), not from the scarce region. There the comparison is not like-for-like: the RD-learner's $\muhat$ is one regression on $(X,A)$, the form of the S-learner (1.33--1.41 times the error of the best learner here), cross-fitted on halves of 1921 units, while the T- and X-learners fit each group on all 3842 training units; with the true $\mu$ the RD-learner with uniform weights beats the X-learner in every setting ($0.85$--$1.10$ against $0.98$--$1.29$).

\paragraph{Phase 2.} TabPFN's $\muhat$ is no better than the SuperLearner's (root mean squared error of $d$ $0.72$--$1.33$ against $0.78$--$1.32$), whereas in the sweep it halves the error, and TARNet's is worse ($1.94$--$2.40$). With the TARNet $\muhat$, MMD3 $-$ UNIF is negative in all five settings ($-0.005$ to $-0.065$, MMD3 better in 61--75\% of replications), the direction of \ref{pred:substitutes}, but none is significant by the Holm-adjusted paired $t$-test. A TabPFN second stage uses unit weights, which differ from UNIF here ($p=0.28$--$0.36$), so SL\_Tab(UNIT) and Tab\_Tab(UNIT) differ from the other Phase 2 learners in the weighting as well as the learner.

\begin{table}[!ht]
\centering
\caption{MMD3 minus each Phase 1 comparator in ACIC 2016: mean paired difference in PEHE and, in parentheses, the percentage of replications in which MMD3 is better. $^{*}$: Holm-adjusted paired $t$-test $p<0.05$; $^{\dagger}$: Holm-adjusted sign test $p<0.05$ (Holm within each comparator, across settings). Settings: 7, penalized overlap; 4, full overlap; 8, alignment 0 (no terms shared between the outcome and assignment models); 54 and 62, settings 7 and 4 with step-function assignment.}
\label{tab:app-p1-contrasts-acic}
\footnotesize
\begin{tabular}{lrrrrr}
\toprule
Comparator & 7 (pen.) & 4 (full) & 8 (align.\ 0) & 54 (step, pen.) & 62 (step, full) \\
\midrule
\multicolumn{6}{l}{\textit{Propensity-based weights}} \\
\quad Inverse propensity & +.009\,(49) & $-$.042\,(55) & +.160\,(46) & +.029\,(41) & +.015\,(49) \\
\quad Overlap weights & $-$.020\,(50) & $-$.032\,(51) & +.063\,(43) & +.013\,(40) & +.033\,(39) \\
\multicolumn{6}{l}{\textit{Two-way MMD}} \\
\quad MMD2 & $-$.016\,(58) & $-$.010\,(48) & +.033\,(46) & +.022\,(49) & +.007\,(49) \\
\multicolumn{6}{l}{\textit{Moment balancing}} \\
\quad CBPS & $-$.018\,(48) & $-$.031\,(61) & +.032\,(50) & +.009\,(40) & +.023\,(42) \\
\quad Entropy balancing & $-$.039\,(52) & $-$.062\,(59) & $-$.096\,(53) & $-$.008\,(45) & $-$.012\,(45) \\
\multicolumn{6}{l}{\textit{Orthogonal learners}} \\
\quad DR-learner & $-$.092\,(62)$^{*}$ & $-$.068\,(62) & +.011\,(62) & $-$.017\,(66)$^{\dagger}$ & $-$.025\,(59) \\
\quad R-learner & $-$.257\,(73)$^{*}$$^{\dagger}$ & $-$.050\,(64)$^{\dagger}$ & +.049\,(78)$^{\dagger}$ & $-$.079\,(68)$^{\dagger}$ & $-$.034\,(64)$^{\dagger}$ \\
\multicolumn{6}{l}{\textit{No weighting, energy balancing, X-learner}} \\
\quad Uniform & $-$.045\,(56) & $-$.054\,(64)$^{\dagger}$ & +.085\,(41) & $-$.008\,(46) & +.005\,(49) \\
\quad Energy balancing & $-$.007\,(51) & $-$.022\,(52) & +.048\,(52) & +.021\,(32)$^{\dagger}$ & +.029\,(48) \\
\quad X-learner & +.319\,(11)$^{*}$$^{\dagger}$ & +.229\,(17)$^{*}$$^{\dagger}$ & +.476\,(12)$^{\dagger}$ & +.270\,(19)$^{*}$$^{\dagger}$ & +.205\,(20)$^{*}$$^{\dagger}$ \\
\bottomrule
\end{tabular}

\end{table}

\begin{table}[!ht]
\centering
\caption{Oracle gap in ACIC 2016, as in Table~\ref{tab:app-p1-oracle}.}
\label{tab:app-p1-oracle-acic}
\footnotesize
\resizebox{\textwidth}{!}{
\begin{tabular}{lrrrrrrrr}
\toprule
Condition & Uniform & Inverse propensity & Overlap weights & CBPS & Entropy balancing & Energy balancing & MMD2 & MMD3 \\
\midrule
ACIC 7 (pen.) & .561\,$\pm$\,.215 & \textbf{.502\,$\pm$\,.216} & .509\,$\pm$\,.256 & .503\,$\pm$\,.251 & .597\,$\pm$\,.164 & .504\,$\pm$\,.227 & .530\,$\pm$\,.210 & .569\,$\pm$\,.135 \\
ACIC 4 (full) & .481\,$\pm$\,.128 & .465\,$\pm$\,.122 & .457\,$\pm$\,.132 & .459\,$\pm$\,.124 & .459\,$\pm$\,.125 & .439\,$\pm$\,.124 & .428\,$\pm$\,.116 & \textbf{.426\,$\pm$\,.111} \\
ACIC 8 (align.\ 0) & .509\,$\pm$\,.287 & \textbf{.446\,$\pm$\,.127} & .534\,$\pm$\,.218 & .573\,$\pm$\,.293 & .685\,$\pm$\,.382 & .535\,$\pm$\,.244 & .568\,$\pm$\,.314 & .601\,$\pm$\,.339 \\
ACIC 54 (step, pen.) & .629\,$\pm$\,.159 & \textbf{.583\,$\pm$\,.148} & .591\,$\pm$\,.147 & .592\,$\pm$\,.147 & .584\,$\pm$\,.156 & .588\,$\pm$\,.154 & .595\,$\pm$\,.141 & .602\,$\pm$\,.144 \\
ACIC 62 (step, full) & .323\,$\pm$\,.131 & .321\,$\pm$\,.123 & .309\,$\pm$\,.113 & .315\,$\pm$\,.129 & .352\,$\pm$\,.145 & \textbf{.307\,$\pm$\,.121} & .333\,$\pm$\,.126 & .316\,$\pm$\,.127 \\
\bottomrule
\end{tabular}
}
\end{table}

\begin{table}[t]
\centering
\caption{ACIC 2016, PEHE within bins of $r=\min\{\pi,1-\pi\}$ of the true propensity, pooled over replications, in the two penalized-overlap settings and in setting 4 for contrast. The bins $.05$--$.1$ and $.1$--$.2$ are merged (2--3\% of units), and so are $.2$--$.35$ and $.35$--$.5$, by pooling squared errors. In setting 4 the bin $r<.05$ holds 0.2\% of units and its PEHE is not reliable. Bold: smallest in the column.}
\label{tab:app-p1-strata-acic}
\footnotesize
\resizebox{\textwidth}{!}{
\begin{tabular}{lrrrrrrrrr}
\toprule
 & \multicolumn{3}{c}{ACIC 7: penalized overlap} & \multicolumn{3}{c}{ACIC 54: step, penalized} & \multicolumn{3}{c}{ACIC 4: full overlap} \\
\cmidrule(lr){2-4}\cmidrule(lr){5-7}\cmidrule(lr){8-10}
$r$ & $<.05$ & $.05$--$.2$ & $>.2$ & $<.05$ & $.05$--$.2$ & $>.2$ & $<.05$ & $.05$--$.2$ & $>.2$ \\
Share of units & 22.0\% & 2.5\% & 75.6\% & 22.3\% & 2.9\% & 74.8\% & 0.2\% & 3.2\% & 96.7\% \\
\midrule
\multicolumn{10}{l}{\textit{RD-learner (SuperLearner)}} \\
\quad SL\_SL(UNIF) & 3.09 & 3.92 & 1.36 & 2.53 & 3.33 & 1.76 & 27.87 & 5.43 & 1.32 \\
\quad SL\_SL(IPWW) & 2.96 & 4.06 & 1.32 & 2.49 & 3.37 & 1.67 & 28.81 & 5.09 & 1.21 \\
\quad SL\_SL(OW) & 3.05 & 4.14 & 1.33 & 2.44 & 3.30 & 1.72 & 28.58 & 5.37 & 1.30 \\
\quad SL\_SL(CBPS) & 2.98 & 4.22 & 1.32 & 2.53 & 3.32 & 1.70 & 28.05 & 5.33 & 1.26 \\
\quad SL\_SL(ET) & 3.18 & 4.24 & 1.36 & 2.49 & 3.31 & 1.64 & 28.33 & 5.74 & 1.29 \\
\quad SL\_SL(EG) & 2.97 & 4.21 & 1.33 & 2.41 & 3.03 & 1.72 & 27.63 & 5.55 & 1.27 \\
\quad SL\_SL(MMD2) & 2.98 & 4.21 & 1.32 & 2.43 & 3.18 & 1.68 & 27.41 & 5.49 & 1.23 \\
\quad SL\_SL(MMD3) & 2.97 & 4.25 & 1.30 & 2.42 & 3.30 & 1.71 & \textbf{27.16} & 5.29 & 1.18 \\
\multicolumn{10}{l}{\textit{Meta-learners}} \\
\quad S-learner & 3.04 & 4.16 & 1.53 & 2.60 & 3.18 & 1.91 & 30.71 & 4.25 & 1.29 \\
\quad T-learner & 2.86 & \textbf{2.85} & 1.13 & 2.79 & \textbf{2.23} & 1.48 & 30.21 & \textbf{3.84} & 1.03 \\
\quad X-learner & \textbf{2.82} & 3.13 & \textbf{1.03} & \textbf{2.27} & 2.61 & \textbf{1.48} & 28.50 & 4.00 & \textbf{.94} \\
\quad R-learner & 3.87 & 4.49 & 1.48 & 2.85 & 3.50 & 1.67 & 27.86 & 4.79 & 1.21 \\
\multicolumn{10}{l}{\textit{TabPFN (v2)}} \\
\quad Tab\_Tab(UNIT) & 3.14 & 4.31 & 1.20 & 2.95 & 3.44 & 1.58 & 35.51 & 4.97 & 1.11 \\
\quad TabPFN X-learner & 3.85 & 4.31 & 1.06 & 2.33 & 3.51 & 1.56 & 32.07 & 5.06 & 1.12 \\
\bottomrule
\end{tabular}
}
\end{table}

\begin{table}[t]
\centering
\caption{Table~\ref{tab:app-p1-contrasts-acic} recomputed on the 483 replications that match the released competition files.}
\label{tab:app-p1-official}
\footnotesize
\begin{tabular}{lrrrrr}
\toprule
Comparator & 7 (pen.) & 4 (full) & 8 (align.\ 0) & 54 (step, pen.) & 62 (step, full) \\
\midrule
\multicolumn{6}{l}{\textit{Propensity-based weights}} \\
\quad Inverse propensity & +.008\,(48) & $-$.042\,(55) & +.160\,(45) & +.037\,(40) & +.015\,(49) \\
\quad Overlap weights & $-$.027\,(52) & $-$.032\,(51) & +.059\,(43) & +.014\,(41) & +.033\,(39) \\
\multicolumn{6}{l}{\textit{Two-way MMD}} \\
\quad MMD2 & $-$.021\,(60) & $-$.010\,(48) & +.036\,(45) & +.025\,(48) & +.007\,(49) \\
\multicolumn{6}{l}{\textit{Moment balancing}} \\
\quad CBPS & $-$.018\,(48) & $-$.031\,(61) & +.034\,(51) & +.017\,(40) & +.023\,(42) \\
\quad Entropy balancing & $-$.043\,(53) & $-$.062\,(59) & $-$.098\,(53) & +.009\,(42) & $-$.012\,(45) \\
\multicolumn{6}{l}{\textit{Orthogonal learners}} \\
\quad DR-learner & $-$.073\,(61) & $-$.068\,(62) & +.009\,(63) & $-$.009\,(66)$^{\dagger}$ & $-$.025\,(59) \\
\quad R-learner & $-$.267\,(74)$^{*}$$^{\dagger}$ & $-$.050\,(64)$^{\dagger}$ & +.051\,(78)$^{\dagger}$ & $-$.073\,(67)$^{\dagger}$ & $-$.034\,(64)$^{\dagger}$ \\
\multicolumn{6}{l}{\textit{No weighting, energy balancing, X-learner}} \\
\quad Uniform & $-$.051\,(56) & $-$.054\,(64)$^{\dagger}$ & +.065\,(42) & +.001\,(45) & +.005\,(49) \\
\quad Energy balancing & $-$.009\,(53) & $-$.022\,(52) & +.052\,(52) & +.022\,(33)$^{\dagger}$ & +.029\,(48) \\
\quad X-learner & +.312\,(11)$^{*}$$^{\dagger}$ & +.229\,(17)$^{*}$$^{\dagger}$ & +.449\,(13)$^{\dagger}$ & +.281\,(17)$^{*}$$^{\dagger}$ & +.205\,(20)$^{*}$$^{\dagger}$ \\
\bottomrule
\end{tabular}

\end{table}

\begin{table}[t]
\centering
\caption{Mean PEHE (Monte Carlo standard error) and median of the Phase 1 learners in ACIC 2016 on the 483 replications that match the released competition files.}
\label{tab:app-p1-official-pehe}
\footnotesize
\resizebox{\textwidth}{!}{
\begin{tabular}{lrrrrrrrrrr}
\toprule
 & \multicolumn{2}{c}{7 (pen.)} & \multicolumn{2}{c}{4 (full)} & \multicolumn{2}{c}{8 (align.\ 0)} & \multicolumn{2}{c}{54 (step, pen.)} & \multicolumn{2}{c}{62 (step, full)} \\
Method & Mean (SE) & Median & Mean (SE) & Median & Mean (SE) & Median & Mean (SE) & Median & Mean (SE) & Median \\
\midrule
Uniform & 1.603 (0.089) & 1.404 & 1.423 (0.135) & 1.031 & 1.434 (0.178) & 1.025 & 1.460 (0.126) & 1.182 & 1.176 (0.113) & 0.800 \\
Inverse propensity & 1.544 (0.088) & 1.341 & 1.411 (0.125) & 1.020 & 1.339 (0.113) & 1.037 & 1.423 (0.120) & 1.223 & 1.166 (0.113) & 0.796 \\
Overlap weights & 1.579 (0.091) & 1.317 & 1.402 (0.137) & 1.013 & 1.440 (0.142) & 0.983 & 1.446 (0.122) & 1.196 & 1.149 (0.111) & 0.774 \\
CBPS & 1.570 (0.087) & 1.347 & 1.400 (0.131) & 1.015 & 1.465 (0.180) & 1.027 & 1.443 (0.122) & 1.168 & 1.159 (0.111) & 0.791 \\
Entropy balancing & 1.632 (0.100) & 1.342 & 1.439 (0.142) & 1.062 & 1.561 (0.228) & 1.024 & 1.417 (0.116) & 1.104 & 1.173 (0.114) & 0.776 \\
Energy balancing & 1.560 (0.089) & 1.356 & 1.392 (0.134) & 1.026 & 1.447 (0.151) & 1.029 & 1.438 (0.120) & 1.095 & 1.152 (0.111) & 0.795 \\
MMD2 & 1.572 (0.087) & 1.322 & 1.379 (0.130) & 1.003 & 1.463 (0.187) & 1.016 & 1.435 (0.117) & 1.076 & 1.174 (0.114) & 0.773 \\
MMD3 & 1.552 (0.087) & 1.347 & 1.369 (0.124) & 1.010 & 1.499 (0.199) & 1.041 & 1.460 (0.120) & 1.090 & 1.181 (0.114) & 0.823 \\
DR-learner & 1.624 (0.088) & 1.454 & 1.437 (0.125) & 1.024 & 1.490 (0.144) & 1.040 & 1.469 (0.108) & 1.228 & 1.206 (0.114) & 0.803 \\
R-learner & 1.819 (0.131) & 1.545 & 1.419 (0.117) & 1.054 & 1.448 (0.106) & 1.139 & 1.533 (0.128) & 1.261 & 1.215 (0.109) & 0.858 \\
IPW-learner & 8.403 (1.165) & 4.108 & 3.656 (0.242) & 2.909 & 5.410 (0.709) & 2.860 & 6.459 (1.079) & 3.528 & 3.284 (0.246) & 2.695 \\
S-learner & 1.720 (0.091) & 1.484 & 1.514 (0.117) & 1.198 & 1.475 (0.100) & 1.254 & 1.637 (0.120) & 1.283 & 1.327 (0.109) & 1.055 \\
T-learner & 1.327 (0.082) & 1.022 & 1.233 (0.118) & 0.850 & 1.120 (0.095) & 0.775 & 1.319 (0.109) & 1.023 & 0.999 (0.097) & 0.696 \\
X-learner & \textbf{1.240 (0.086)} & 0.948 & \textbf{1.140 (0.116)} & 0.797 & \textbf{1.050 (0.097)} & 0.731 & \textbf{1.179 (0.111)} & 0.909 & \textbf{0.976 (0.103)} & 0.697 \\
Causal forest & 2.595 (0.108) & 2.449 & 2.443 (0.126) & 2.212 & 2.381 (0.112) & 2.216 & 2.293 (0.132) & 2.127 & 2.025 (0.122) & 1.786 \\
\bottomrule
\end{tabular}
}
\end{table}

\clearpage
\subsection{Phase 2}\label{app:res-p2}

\begin{figure}[t]
\centering
\resfig{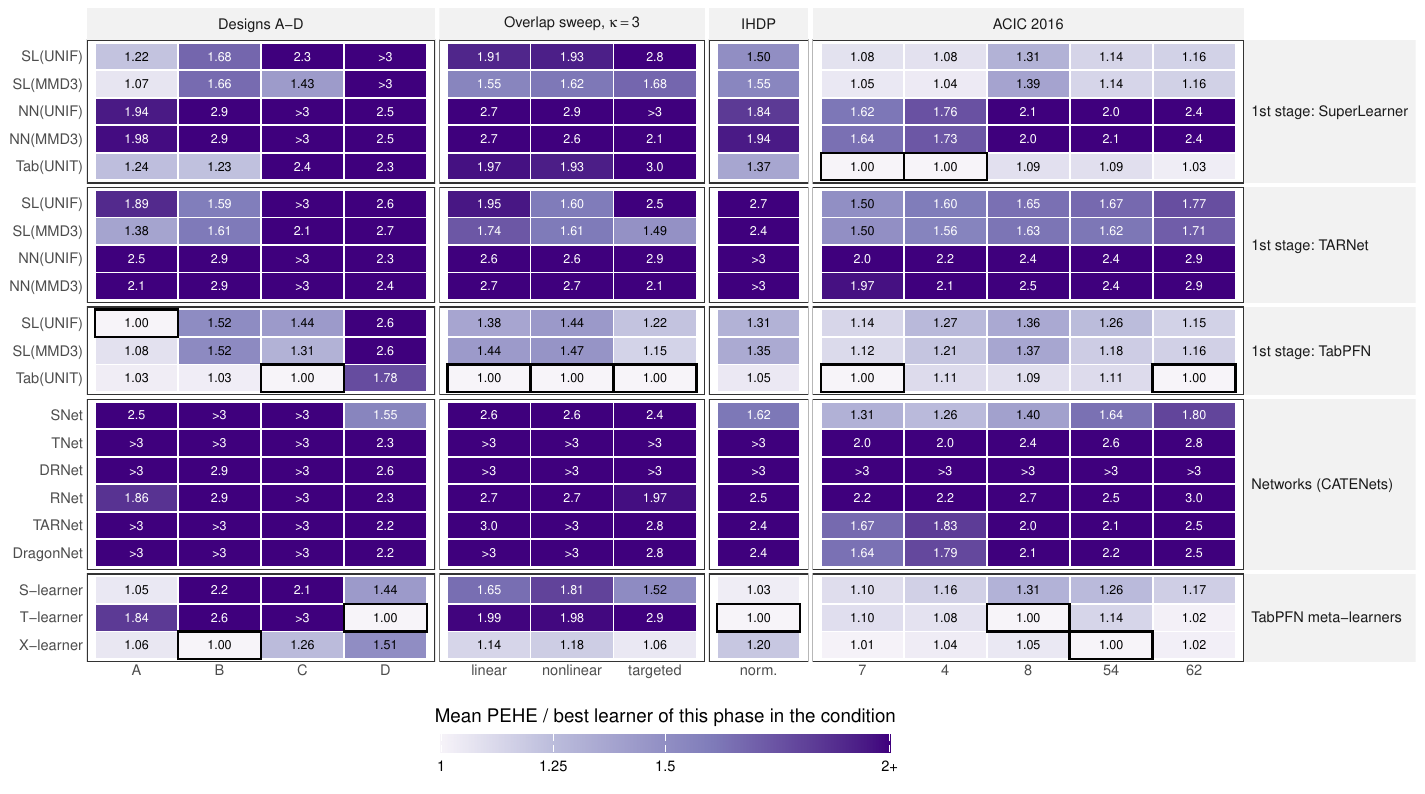}{\textwidth}
\caption{Phase 2 overview: mean PEHE divided by that of the best Phase 2 learner in the condition (boxed, with any learner within 0.5\%). Rows of the RD-learner are grouped by the first stage (main-effect learner, named on the right) and give the second stage and the weights, e.g.\ NN(MMD3); then the CATENets networks and the TabPFN meta-learners.}
\label{fig:app-p2-overview}
\end{figure}

\begin{figure}[t]
\centering
\resfig{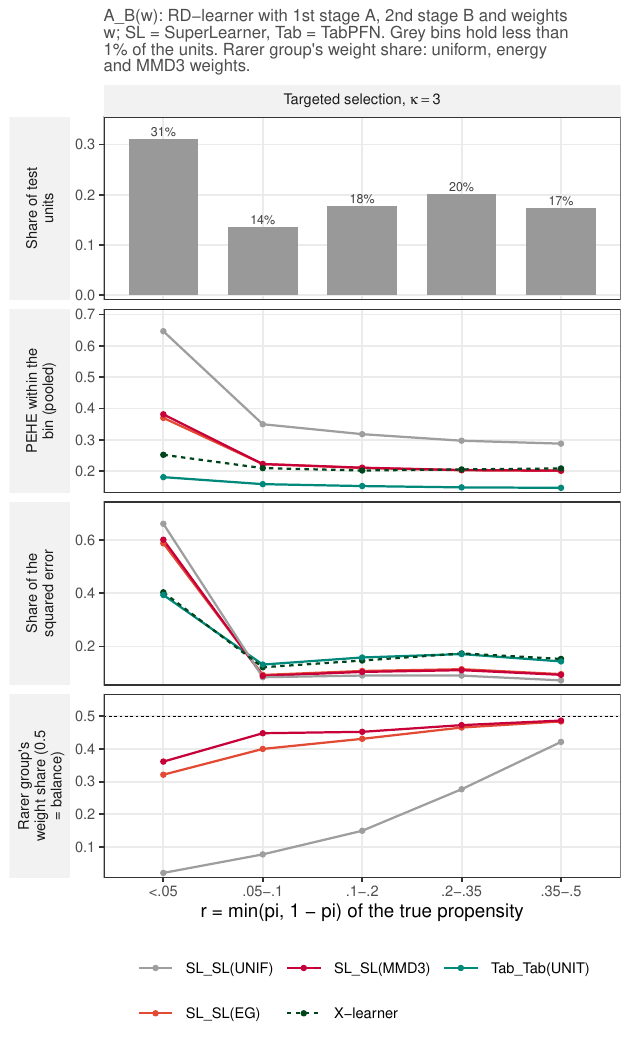}{0.55\textwidth}
\caption{Targeted selection, $\kappa=3$, by bins of $r$: share of test units, PEHE, share of the squared error, and the share of weight that the rarer group receives ($0.5$ = balanced), for SL\_SL(UNIF), SL\_SL(EG) and SL\_SL(MMD3), the X-learner and Tab\_Tab(UNIT).}
\label{fig:app-strata}
\end{figure}

Table~\ref{tab:grid-results} gives the Phase 2 grid under targeted selection and on IHDP, Table~\ref{tab:best} the best learner of each phase in every condition, and Figure~\ref{fig:app-p2-overview} every Phase 2 learner scaled to the best of the phase. Table~\ref{tab:app-p2-gain} gives MMD3 $-$ UNIF for every main-effect learner and second stage, Table~\ref{tab:app-p2-d} the error of each main-effect learner next to the gain from weighting, and Tables~\ref{tab:app-p2-pehe-sim} and~\ref{tab:app-p2-pehe-bench} the PEHE of every Phase 2 learner. Figure~\ref{fig:app-strata} repeats the analysis by $r$ under targeted selection with Tab\_Tab(UNIT) added.

\paragraph{The NN second stage.} The NN second stage carries the weights into the loss of a neural network. Under targeted selection at $\kappa=3$, MMD3 $-$ UNIF is $-0.121$ with the TARNet $\muhat$ (TAR\_NN) and $-0.166$ with the SuperLearner $\muhat$ (SL\_NN) (MMD3 better in 99\% and 98\% of replications), and the gain fades as overlap improves, as with the SuperLearner second stage. The network is the weaker second stage, however: with the SuperLearner $\muhat$ and uniform weights its PEHE is $0.254$ in the randomized trial against $0.163$ for the SuperLearner (SL\_NN(UNIF) against SL\_SL(UNIF)), and with MMD3 weights and the TARNet $\muhat$ at $\kappa=3$ it is $0.330$ against $0.234$ (TAR\_NN(MMD3) against TAR\_SL(MMD3)). The mechanism of Lemma~\ref{lem:resib} carries over to a network trained on the weighted loss; choosing the second-stage learner is a separate question.

\begin{table}[!ht]
\centering
\caption{Phase 2 grid: mean PEHE by main-effect learner, second stage and weights, under targeted selection at $\kappa=3$ (left) and on IHDP (normalized PEHE, right). The TabPFN second stage uses unit weights (UNIT), which differ from UNIF on IHDP. ``--'': not run. Every condition: Table~\ref{tab:app-p2-pehe-sim}.}
\label{tab:grid-results}
\footnotesize
\setlength{\tabcolsep}{3pt}
\begin{tabular}{@{}l ccccc c ccccc@{}}
\toprule
& \multicolumn{5}{c}{Overlap sweep, targeted, $\kappa=3$} && \multicolumn{5}{c}{IHDP} \\
\cmidrule{2-6}\cmidrule{8-12}
Second stage & \multicolumn{2}{c}{SuperLearner} & \multicolumn{2}{c}{NN} & TabPFN && \multicolumn{2}{c}{SuperLearner} & \multicolumn{2}{c}{NN} & TabPFN \\
$\muhat$ & UNIF & MMD3 & UNIF & MMD3 & UNIT && UNIF & MMD3 & UNIF & MMD3 & UNIT \\
\midrule
SuperLearner & 0.440 & 0.264 & 0.495 & 0.328 & 0.467 && 0.305 & 0.315 & 0.374 & 0.395 & 0.279 \\
TARNet & 0.395 & 0.234 & 0.451 & 0.330 & -- && 0.549 & 0.493 & 0.679 & 0.700 & -- \\
TabPFN & 0.192 & 0.181 & -- & -- & 0.157 && 0.266 & 0.275 & -- & -- & 0.214 \\
True $\mu$ & 0.136 & 0.149 & -- & -- & -- && -- & -- & -- & -- & -- \\
\bottomrule
\end{tabular}

\end{table}

\begin{table}[t]
\centering
\caption{Best Phase 1 learner and best Phase 2 learner (stronger outcome models and their references) in each condition, and the ratio of their mean PEHE. Sweep at $\sigma=0.5$, $\kappa=3$. IHDP$^\dagger$: normalized PEHE. Names of the RD-learner variants: first stage\_second stage(weights), as at the start of this appendix.}
\label{tab:best}
\footnotesize
\setlength{\tabcolsep}{4pt}
\begin{tabular}{@{}llrlrr@{}}
\toprule
Condition & Best of Phase 1 & PEHE & Best of Phase 2 & PEHE & Ratio \\
\midrule
Design A & R-learner & .093 & Tab\_SL(UNIF) & .088 & 0.94 \\
Design B & SL\_SL(EG) & .120 & TabPFN X-learner & .072 & 0.60 \\
Design C & SL\_SL(EG) & .054 & Tab\_Tab(UNIT) & .043 & 0.79 \\
Design D & T-learner & .281 & TabPFN T-learner & .119 & 0.42 \\
Sweep, linear & SL\_SL(EG) & .186 & Tab\_Tab(UNIT) & .122 & 0.66 \\
Sweep, nonlinear & SL\_SL(MMD3) & .173 & Tab\_Tab(UNIT) & .107 & 0.62 \\
Sweep, targeted & X-learner & .220 & Tab\_Tab(UNIT) & .157 & 0.71 \\
IHDP$^\dagger$ & T-learner & .252 & TabPFN T-learner & .203 & 0.81 \\
ACIC 7 & X-learner & 1.294 & SL\_Tab(UNIT) & 1.532 & 1.18 \\
ACIC 4 & X-learner & 1.140 & SL\_Tab(UNIT) & 1.313 & 1.15 \\
ACIC 8 & X-learner & 1.040 & TabPFN T-learner & 1.094 & 1.05 \\
ACIC 54 & X-learner & 1.253 & TabPFN X-learner & 1.338 & 1.07 \\
ACIC 62 & X-learner & .976 & Tab\_Tab(UNIT) & 1.018 & 1.04 \\
\bottomrule
\end{tabular}

\end{table}

\begin{table}[p]\centering\rotatebox{90}{\begin{minipage}{\textheight}\centering\caption{MMD3 $-$ UNIF in the RD-learner for each pair of first and second stage (rows: first stage\_second stage, e.g.\ TAR\_NN for the TARNet $\muhat$ with an NN second stage). The last row, Oracle\_SL, uses the true $\mu$.}\label{tab:app-p2-gain}\footnotesize\resizebox{\textheight}{!}{\begin{tabular}{lcccccccccc}
\toprule
1st\_2nd stage & Design C & Sweep lin $\kappa{=}3$ & Sweep tar $\kappa{=}3$ & Sweep tar $\kappa{=}3$, $\sigma{=}2$ & IHDP & ACIC 7 & ACIC 4 & ACIC 8 & ACIC 54 & ACIC 62 \\
\midrule
\multicolumn{11}{l}{\textit{MMD3 minus uniform weights in the RD-learner loss}} \\
\quad SL\_SL & $-$.037 (85)$^{*}$ & $-$.043 (88)$^{*}$ & $-$.175 (100)$^{*}$ & $-$.098 (80)$^{*}$ & +.010 (46) & $-$.045 (56) & $-$.054 (64) & +.085 (41) & $-$.008 (46) & +.005 (49) \\
\quad Tab\_SL & $-$.006 (48) & +.008 (33) & $-$.011 (70)$^{*}$ & +.054 (26)$^{*}$ & +.008 (32)$^{*}$ & $-$.027 (48) & $-$.076 (64) & +.016 (47) & $-$.104 (53) & +.006 (48) \\
\quad TAR\_SL & $-$.070 (93)$^{*}$ & $-$.026 (75)$^{*}$ & $-$.161 (99)$^{*}$ & $-$.124 (81)$^{*}$ & $-$.056 (68)$^{*}$ & $-$.005 (66) & $-$.048 (75) & $-$.018 (61) & $-$.065 (66) & $-$.057 (75) \\
\quad TAR\_NN & $-$.045 (88)$^{*}$ & +.009 (39) & $-$.121 (99)$^{*}$ & $-$.063 (62)$^{*}$ & +.021 (46) & $-$.090 (54) & $-$.098 (56) & +.061 (30) & +.055 (34) & $-$.009 (44) \\
\quad SL\_NN & $-$.003 (54) & $-$.006 (52) & $-$.166 (98)$^{*}$ & $-$.067 (71)$^{*}$ & +.021 (28) & +.036 (32) & $-$.032 (45) & $-$.078 (24) & +.071 (21)$^{*}$ & $-$.009 (31) \\
\quad Oracle\_SL &  & +.017 (16)$^{*}$ & +.013 (20)$^{*}$ &  &  & $-$.053 (43) & +.000 (39) & $-$.006 (46) & +.019 (26) & +.012 (37) \\
\bottomrule
\end{tabular}
}\end{minipage}}\end{table}

\begin{table}[t]
\centering
\caption{Root mean squared error of the main effect, $\|\mu-\muhat\|$ on training units (outcome scale), and the gain from weighting (MMD3 $-$ UNIF, SuperLearner second stage; IHDP in normalized PEHE) for each main-effect learner, in selected conditions of the overlap sweep at both noise levels, on IHDP and in the five ACIC 2016 settings. Paired tests: Table~\ref{tab:app-p2-gain}.}
\label{tab:app-p2-d}
\footnotesize
\begin{tabular}{lcccccc}
\toprule
 & \multicolumn{2}{c}{SuperLearner $\hat\mu$} & \multicolumn{2}{c}{TARNet $\hat\mu$} & \multicolumn{2}{c}{TabPFN $\hat\mu$} \\
\cmidrule(lr){2-3}\cmidrule(lr){4-5}\cmidrule(l){6-7}
Condition & RMSE$(d)$ & gain & RMSE$(d)$ & gain & RMSE$(d)$ & gain \\
\midrule
\multicolumn{7}{l}{\textit{Overlap sweep, $\sigma=0.5$}} \\
\quad randomized, $\kappa=0$ & .274 & $-$.004 & .288 & $-$.004 & .143 & +.001 \\
\quad linear, $\kappa=3$ & .272 & $-$.043 & .326 & $-$.026 & .152 & +.008 \\
\quad nonlinear, $\kappa=3$ & .274 & $-$.033 & .303 & +.000 & .145 & +.003 \\
\quad targeted, $\kappa=1$ & .284 & $-$.067 & .303 & $-$.070 & .148 & $-$.001 \\
\quad targeted, $\kappa=3$ & .341 & $-$.175 & .345 & $-$.161 & .164 & $-$.011 \\
\multicolumn{7}{l}{\textit{Overlap sweep, $\sigma=2$}} \\
\quad randomized, $\kappa=0$ & .473 & +.002 & .553 & +.002 & .370 & +.005 \\
\quad linear, $\kappa=3$ & .497 & +.039 & .605 & +.012 & .378 & +.069 \\
\quad nonlinear, $\kappa=3$ & .475 & $-$.002 & .556 & +.011 & .368 & +.020 \\
\quad targeted, $\kappa=1$ & .487 & $-$.038 & .564 & $-$.044 & .371 & +.022 \\
\quad targeted, $\kappa=3$ & .567 & $-$.098 & .637 & $-$.124 & .424 & +.054 \\
\multicolumn{7}{l}{\textit{IHDP (gain in normalized PEHE)}} \\
\quad IHDP & 1.617 & +.010 & 2.393 & $-$.056 & .849 & +.008 \\
\multicolumn{7}{l}{\textit{ACIC 2016}} \\
\quad setting 7 & 1.323 & $-$.045 & 2.402 & $-$.005 & 1.332 & $-$.027 \\
\quad setting 4 & 1.023 & $-$.054 & 2.057 & $-$.048 & 1.156 & $-$.076 \\
\quad setting 8 & 1.023 & +.085 & 1.937 & $-$.018 & 1.063 & +.016 \\
\quad setting 54 & 1.120 & $-$.008 & 2.368 & $-$.065 & 1.090 & $-$.104 \\
\quad setting 62 & .782 & +.005 & 2.040 & $-$.057 & .716 & +.006 \\
\bottomrule
\end{tabular}

\end{table}

\begin{table}[t]
\centering
\caption{Phase 2, simulations: mean PEHE (Monte Carlo standard error). Bold: best Phase 2 learner in the column. Tab(UNIT): TabPFN second stage with unit weights, not normalized within groups; they nearly match UNIF except in Design D.}
\label{tab:app-p2-pehe-sim}
\footnotesize
\resizebox{\textwidth}{!}{\begin{tabular}{lccccccc}
\toprule
Method & A & B & C & D & Sweep lin & Sweep non & Sweep tar \\
\midrule
\multicolumn{8}{l}{\textit{1st stage: SuperLearner}} \\
\quad SL(UNIF) & .107 (.003) & .121 (.002) & .098 (.004) & .361 (.003) & .233 (.005) & .207 (.003) & .440 (.006) \\
\quad SL(MMD3) & .094 (.003) & .120 (.002) & .061 (.004) & .365 (.007) & .190 (.003) & .173 (.003) & .264 (.007) \\
\quad NN(UNIF) & .171 (.004) & .211 (.003) & .191 (.003) & .302 (.004) & .334 (.004) & .309 (.004) & .495 (.007) \\
\quad NN(MMD3) & .173 (.004) & .210 (.003) & .188 (.003) & .300 (.004) & .328 (.004) & .284 (.003) & .328 (.004) \\
\quad Tab(UNIT) & .109 (.003) & .089 (.002) & .101 (.004) & .275 (.003) & .241 (.006) & .207 (.004) & .467 (.007) \\
\multicolumn{8}{l}{\textit{1st stage: TARNet}} \\
\quad SL(UNIF) & .166 (.004) & .115 (.002) & .160 (.006) & .315 (.002) & .239 (.017) & .172 (.002) & .395 (.006) \\
\quad SL(MMD3) & .121 (.004) & .116 (.003) & .090 (.005) & .322 (.003) & .213 (.017) & .172 (.003) & .234 (.005) \\
\quad NN(UNIF) & .221 (.005) & .208 (.003) & .241 (.005) & .278 (.004) & .320 (.004) & .281 (.004) & .451 (.006) \\
\quad NN(MMD3) & .186 (.005) & .207 (.003) & .196 (.004) & .291 (.004) & .330 (.005) & .288 (.004) & .330 (.005) \\
\multicolumn{8}{l}{\textit{1st stage: TabPFN}} \\
\quad SL(UNIF) & \textbf{.088 (.003)} & .109 (.002) & .061 (.006) & .312 (.002) & .168 (.002) & .155 (.002) & .192 (.003) \\
\quad SL(MMD3) & .095 (.003) & .110 (.002) & .056 (.003) & .313 (.002) & .176 (.002) & .158 (.002) & .181 (.003) \\
\quad Tab(UNIT) & .090 (.003) & .074 (.002) & \textbf{.043 (.002)} & .211 (.002) & \textbf{.122 (.002)} & \textbf{.107 (.002)} & \textbf{.157 (.004)} \\
\multicolumn{8}{l}{\textit{Networks (CATENets)}} \\
\quad SNet & .223 (.005) & .227 (.004) & .161 (.005) & .185 (.004) & .314 (.004) & .282 (.004) & .376 (.006) \\
\quad TNet & .283 (.005) & .273 (.004) & .262 (.004) & .272 (.004) & .388 (.004) & .340 (.004) & .480 (.005) \\
\quad DRNet & .291 (.015) & .208 (.006) & .230 (.009) & .305 (.008) & .505 (.026) & .443 (.072) & 1.055 (.184) \\
\quad RNet & .163 (.004) & .208 (.003) & .173 (.003) & .274 (.004) & .328 (.006) & .285 (.004) & .310 (.005) \\
\quad TARNet & .269 (.005) & .278 (.005) & .240 (.005) & .258 (.004) & .361 (.004) & .323 (.004) & .446 (.006) \\
\quad DragonNet & .263 (.005) & .266 (.004) & .247 (.005) & .263 (.004) & .371 (.005) & .328 (.004) & .446 (.005) \\
\multicolumn{8}{l}{\textit{TabPFN meta-learners}} \\
\quad S-learner & .092 (.002) & .161 (.002) & .089 (.002) & .171 (.002) & .202 (.002) & .194 (.002) & .239 (.003) \\
\quad T-learner & .161 (.002) & .187 (.001) & .209 (.004) & \textbf{.119 (.002)} & .244 (.002) & .213 (.002) & .453 (.005) \\
\quad X-learner & .093 (.002) & \textbf{.072 (.002)} & .054 (.002) & .180 (.002) & .140 (.002) & .126 (.002) & .166 (.002) \\
\bottomrule
\end{tabular}
}
\end{table}

\begin{table}[t]
\centering
\caption{Phase 2, benchmarks: mean PEHE (Monte Carlo standard error) and median over replications. IHDP$^\dagger$: normalized PEHE. Bold: best Phase 2 learner by mean. Tab(UNIT): TabPFN second stage with unit weights, which differ from UNIF in these benchmarks.}
\label{tab:app-p2-pehe-bench}
\footnotesize
\resizebox{\textwidth}{!}{\begin{tabular}{lcrcrcrcrcrcr}
\toprule
 & \multicolumn{2}{c}{IHDP$^\dagger$} & \multicolumn{2}{c}{ACIC 7} & \multicolumn{2}{c}{ACIC 4} & \multicolumn{2}{c}{ACIC 8} & \multicolumn{2}{c}{ACIC 54} & \multicolumn{2}{c}{ACIC 62} \\
\cmidrule(lr){2-3}\cmidrule(lr){4-5}\cmidrule(lr){6-7}\cmidrule(lr){8-9}\cmidrule(lr){10-11}\cmidrule(lr){12-13}
Method & mean (SE) & median & mean (SE) & median & mean (SE) & median & mean (SE) & median & mean (SE) & median & mean (SE) & median \\
\midrule
\multicolumn{13}{l}{\textit{1st stage: SuperLearner}} \\
\quad SL(UNIF) & .305 (.013) & .289 & 1.658 (.106) & 1.407 & 1.423 (.135) & 1.031 & 1.431 (.169) & 1.030 & 1.532 (.132) & 1.182 & 1.176 (.113) & .800 \\
\quad SL(MMD3) & .315 (.014) & .300 & 1.613 (.103) & 1.369 & 1.369 (.124) & 1.010 & 1.516 (.192) & 1.053 & 1.524 (.123) & 1.173 & 1.181 (.114) & .823 \\
\quad NN(UNIF) & .374 (.012) & .344 & 2.484 (.111) & 2.087 & 2.309 (.121) & 2.000 & 2.307 (.151) & 1.976 & 2.707 (.141) & 2.340 & 2.454 (.130) & 2.148 \\
\quad NN(MMD3) & .395 (.011) & .375 & 2.519 (.110) & 2.219 & 2.277 (.119) & 1.971 & 2.229 (.088) & 1.990 & 2.778 (.143) & 2.375 & 2.445 (.126) & 2.140 \\
\quad Tab(UNIT) & .279 (.011) & .263 & \textbf{1.532 (.118)} & 1.117 & \textbf{1.313 (.123)} & .964 & 1.189 (.089) & .883 & 1.464 (.140) & 1.064 & 1.052 (.114) & .675 \\
\multicolumn{13}{l}{\textit{1st stage: TARNet}} \\
\quad SL(UNIF) & .549 (.031) & .490 & 2.299 (.133) & 1.836 & 2.100 (.130) & 1.643 & 1.799 (.102) & 1.495 & 2.237 (.123) & 1.895 & 1.802 (.127) & 1.389 \\
\quad SL(MMD3) & .493 (.022) & .449 & 2.294 (.215) & 1.726 & 2.052 (.136) & 1.606 & 1.782 (.106) & 1.465 & 2.172 (.132) & 1.798 & 1.744 (.120) & 1.378 \\
\quad NN(UNIF) & .679 (.039) & .543 & 3.099 (.127) & 2.824 & 2.835 (.124) & 2.630 & 2.669 (.101) & 2.410 & 3.197 (.131) & 2.886 & 2.957 (.130) & 2.699 \\
\quad NN(MMD3) & .700 (.043) & .550 & 3.010 (.118) & 2.740 & 2.736 (.118) & 2.470 & 2.730 (.101) & 2.461 & 3.252 (.141) & 2.935 & 2.948 (.133) & 2.637 \\
\multicolumn{13}{l}{\textit{1st stage: TabPFN}} \\
\quad SL(UNIF) & .266 (.011) & .251 & 1.740 (.134) & 1.331 & 1.668 (.130) & 1.260 & 1.485 (.107) & 1.109 & 1.681 (.148) & 1.258 & 1.176 (.117) & .802 \\
\quad SL(MMD3) & .275 (.010) & .252 & 1.712 (.129) & 1.309 & 1.591 (.132) & 1.198 & 1.500 (.114) & 1.101 & 1.577 (.117) & 1.251 & 1.182 (.118) & .788 \\
\quad Tab(UNIT) & .214 (.010) & .210 & 1.532 (.117) & 1.112 & 1.460 (.135) & 1.096 & 1.195 (.087) & .921 & 1.487 (.140) & 1.066 & \textbf{1.018 (.111)} & .617 \\
\multicolumn{13}{l}{\textit{Networks (CATENets)}} \\
\quad SNet & .329 (.010) & .325 & 2.014 (.129) & 1.474 & 1.660 (.111) & 1.346 & 1.531 (.077) & 1.315 & 2.198 (.117) & 1.883 & 1.833 (.113) & 1.464 \\
\quad TNet & .645 (.048) & .493 & 3.083 (.140) & 2.654 & 2.686 (.129) & 2.374 & 2.617 (.132) & 2.236 & 3.450 (.176) & 2.938 & 2.867 (.115) & 2.603 \\
\quad DRNet & 22.471 (9.665) & 1.688 & 62.924 (35.476) & 4.544 & 16.425 (11.856) & 3.665 & 74.856 (41.137) & 4.212 & 21.429 (10.297) & 4.489 & 4.130 (.353) & 3.427 \\
\quad RNet & .498 (.018) & .479 & 3.310 (.172) & 3.017 & 2.851 (.123) & 2.606 & 2.914 (.102) & 2.690 & 3.338 (.133) & 3.067 & 3.025 (.131) & 2.785 \\
\quad TARNet & .489 (.029) & .404 & 2.556 (.121) & 2.178 & 2.405 (.127) & 2.077 & 2.227 (.083) & 1.992 & 2.848 (.129) & 2.559 & 2.539 (.122) & 2.235 \\
\quad DragonNet & .492 (.030) & .399 & 2.515 (.111) & 2.227 & 2.350 (.124) & 1.999 & 2.246 (.091) & 2.014 & 2.885 (.133) & 2.532 & 2.554 (.122) & 2.132 \\
\multicolumn{13}{l}{\textit{TabPFN meta-learners}} \\
\quad S-learner & .210 (.010) & .194 & 1.688 (.131) & 1.169 & 1.525 (.145) & 1.131 & 1.429 (.114) & 1.017 & 1.692 (.160) & 1.229 & 1.192 (.128) & .760 \\
\quad T-learner & \textbf{.203 (.009)} & .187 & 1.683 (.165) & 1.184 & 1.420 (.123) & 1.102 & \textbf{1.094 (.080)} & .812 & 1.527 (.134) & 1.122 & 1.035 (.110) & .636 \\
\quad X-learner & .245 (.010) & .233 & 1.546 (.148) & 1.077 & 1.359 (.134) & .912 & 1.153 (.106) & .813 & \textbf{1.338 (.128)} & .903 & 1.039 (.121) & .597 \\
\bottomrule
\end{tabular}
}
\end{table}

\clearpage
\subsection{Other metrics}\label{app:res-metrics}

\begin{figure}[!ht]
\centering
\resfig{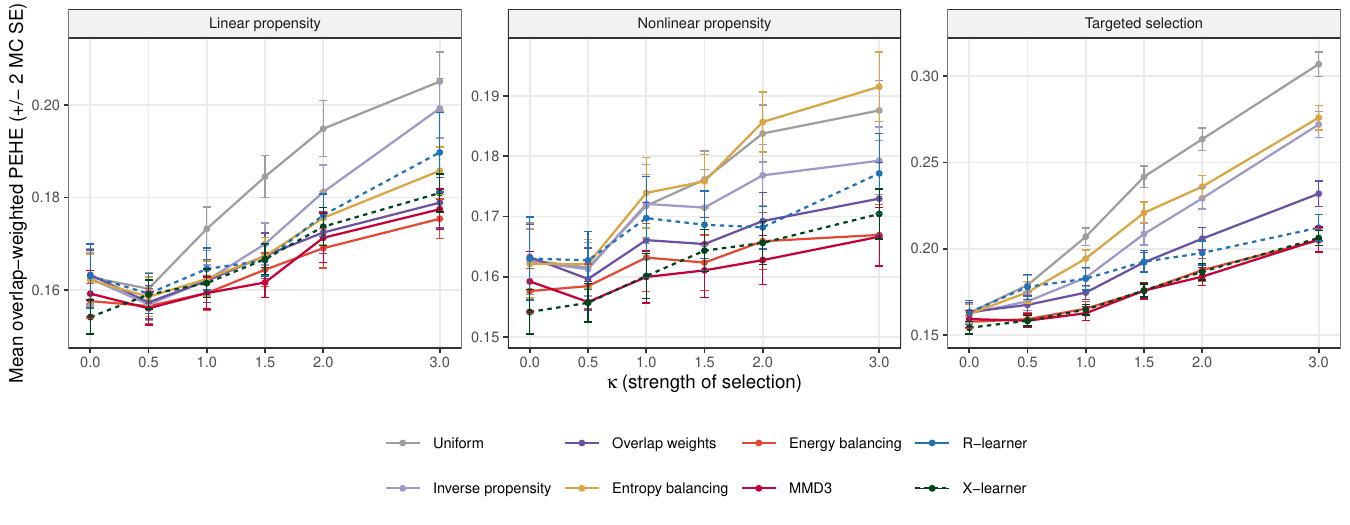}{\textwidth}
\caption{Overlap sweep ($\sigma=0.5$): mean overlap-weighted PEHE, with weights $\pi(1-\pi)$ from the true propensity ($\pm2$ Monte Carlo standard errors), against $\kappa$, for the RD-learner under six weightings and the R- and X-learners (dashed).}
\label{fig:app-sweep-ow}
\end{figure}

\begin{figure}[t]
\centering
\resfig{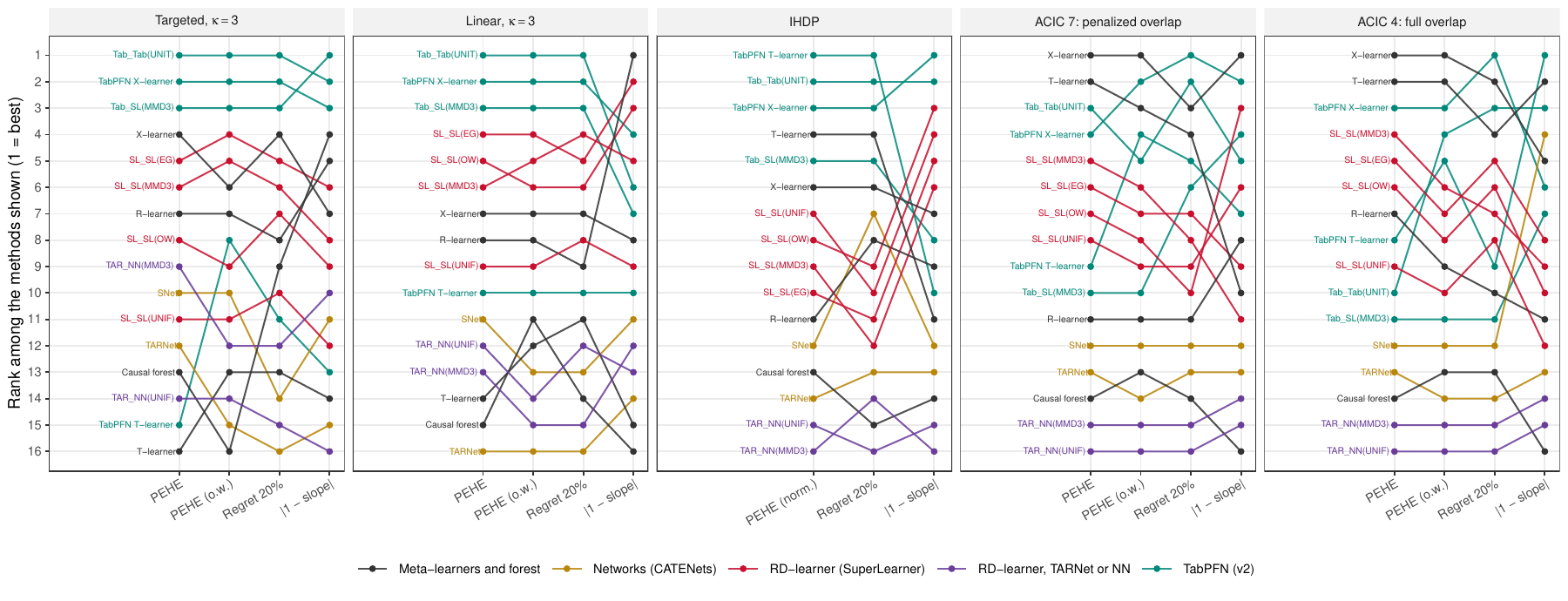}{\textwidth}
\caption{Rank of each learner of Table~\ref{tab:app-policy} among the 16 shown, by PEHE (normalized on IHDP), overlap-weighted PEHE (not on IHDP), policy regret at the top 20\% and $|1-\text{calibration slope}|$. Kendall's $\tau$ with the PEHE ranking: $0.73$--$0.87$ for the overlap-weighted PEHE, $0.75$--$0.87$ for the regret and $0.48$--$0.68$ for the calibration slope.}
\label{fig:app-metric-ranks}
\end{figure}

Figure~\ref{fig:app-sweep-ow} and Table~\ref{tab:app-acic-ow} give the overlap-weighted PEHE, Table~\ref{tab:app-policy} the policy regret and calibration slope of selected learners of both phases, and Figure~\ref{fig:app-metric-ranks} how the ranking of these learners changes from one metric to another. The overlap-weighted PEHE and the policy regret rank the learners much as PEHE does (Kendall's $\tau$ with the PEHE ranking $0.73$--$0.87$ and $0.75$--$0.87$); the calibration slope agrees less ($0.48$--$0.68$). On ACIC 2016 the X-learner keeps the lowest overlap-weighted PEHE in every setting, and the eight weightings lie within 6\% of each other except in setting 8. Calibration separates the weightings where PEHE does: under targeted selection at $\kappa=3$, the slope is $0.70$ with uniform weights and $0.86$ with MMD3 weights, that is, the estimates under uniform weights overstate the heterogeneity more.

\begin{table}[t]
\centering
\caption{ACIC 2016: mean overlap-weighted PEHE (Monte Carlo standard error) and median of the Phase 1 learners. Bold: best mean in the setting.}
\label{tab:app-acic-ow}
\footnotesize
\resizebox{\textwidth}{!}{
\begin{tabular}{lrrrrrrrrrr}
\toprule
 & \multicolumn{2}{c}{7 (pen.)} & \multicolumn{2}{c}{4 (full)} & \multicolumn{2}{c}{8 (align.\ 0)} & \multicolumn{2}{c}{54 (step, pen.)} & \multicolumn{2}{c}{62 (step, full)} \\
Method & Mean (SE) & Median & Mean (SE) & Median & Mean (SE) & Median & Mean (SE) & Median & Mean (SE) & Median \\
\midrule
Uniform & 1.261 (0.066) & 1.124 & 1.157 (0.086) & 0.891 & 1.408 (0.194) & 1.014 & 1.329 (0.116) & 1.033 & 1.059 (0.100) & 0.772 \\
Inverse propensity & 1.238 (0.064) & 1.063 & 1.126 (0.074) & 0.885 & 1.323 (0.120) & 1.009 & 1.294 (0.107) & 1.026 & 1.054 (0.101) & 0.778 \\
Overlap weights & 1.249 (0.066) & 1.061 & 1.127 (0.087) & 0.867 & 1.427 (0.150) & 1.026 & 1.324 (0.110) & 1.053 & 1.042 (0.100) & 0.772 \\
CBPS & 1.262 (0.061) & 1.110 & 1.132 (0.081) & 0.890 & 1.462 (0.199) & 1.009 & 1.309 (0.111) & 1.004 & 1.045 (0.099) & 0.772 \\
Entropy balancing & 1.286 (0.071) & 1.135 & 1.152 (0.087) & 0.926 & 1.610 (0.250) & 1.028 & 1.299 (0.100) & 1.009 & 1.049 (0.100) & 0.777 \\
Energy balancing & 1.248 (0.064) & 1.072 & 1.123 (0.084) & 0.859 & 1.444 (0.166) & 1.043 & 1.311 (0.112) & 1.022 & 1.043 (0.100) & 0.788 \\
MMD2 & 1.252 (0.063) & 1.065 & 1.107 (0.080) & 0.858 & 1.476 (0.208) & 1.036 & 1.308 (0.108) & 1.041 & 1.059 (0.102) & 0.765 \\
MMD3 & 1.238 (0.060) & 1.104 & 1.100 (0.074) & 0.853 & 1.504 (0.220) & 1.035 & 1.333 (0.109) & 1.020 & 1.068 (0.101) & 0.804 \\
DR-learner & 1.331 (0.068) & 1.237 & 1.149 (0.076) & 0.914 & 1.485 (0.157) & 1.010 & 1.350 (0.096) & 1.159 & 1.101 (0.103) & 0.796 \\
R-learner & 1.396 (0.069) & 1.253 & 1.141 (0.072) & 0.936 & 1.412 (0.110) & 1.116 & 1.339 (0.098) & 1.139 & 1.099 (0.100) & 0.801 \\
IPW-learner & 5.149 (0.606) & 3.183 & 3.276 (0.220) & 2.738 & 3.842 (0.357) & 2.513 & 4.822 (0.838) & 2.761 & 3.142 (0.245) & 2.561 \\
S-learner & 1.420 (0.072) & 1.221 & 1.235 (0.065) & 1.102 & 1.408 (0.098) & 1.156 & 1.527 (0.117) & 1.294 & 1.210 (0.097) & 1.035 \\
T-learner & 1.028 (0.055) & 0.823 & 0.945 (0.064) & 0.780 & 1.074 (0.094) & 0.778 & 1.117 (0.097) & 0.867 & 0.929 (0.095) & 0.697 \\
X-learner & \textbf{0.933 (0.058)} & 0.761 & \textbf{0.866 (0.062)} & 0.675 & \textbf{0.979 (0.097)} & 0.680 & \textbf{1.055 (0.105)} & 0.823 & \textbf{0.887 (0.096)} & 0.674 \\
Causal forest & 2.236 (0.089) & 2.218 & 2.086 (0.083) & 2.017 & 2.316 (0.115) & 2.107 & 2.165 (0.122) & 2.005 & 1.884 (0.110) & 1.699 \\
\bottomrule
\end{tabular}
}
\end{table}

\begin{table}[t]
\centering
\caption{Policy regret at the top 20\% (mean true CATE of the top 20\% of test units by the true CATE minus that of the top 20\% by the estimate; lower is better) and calibration slope (decile means of the true on the estimated CATE; 1 is calibrated, below 1 the estimates overstate the heterogeneity), means over replications, for selected learners of both phases. Sweep at $\sigma=0.5$.}
\label{tab:app-policy}
\footnotesize
\resizebox{\textwidth}{!}{\begin{tabular}{lrrrrrrrrrr}
\toprule
 & \multicolumn{2}{c}{Targeted, $\kappa$ = 3} & \multicolumn{2}{c}{Linear, $\kappa$ = 3} & \multicolumn{2}{c}{IHDP} & \multicolumn{2}{c}{ACIC 7: penalized overlap} & \multicolumn{2}{c}{ACIC 4: full overlap} \\
Method & Regret & Slope & Regret & Slope & Regret & Slope & Regret & Slope & Regret & Slope \\
\midrule
SL\_SL(UNIF) & .065 & .70 & .039 & .84 & .326 & .96 & .259 & 1.03 & .126 & 1.05 \\
SL\_SL(OW) & .054 & .84 & .037 & .99 & .296 & .96 & .287 & 1.02 & .118 & 1.04 \\
SL\_SL(EG) & .047 & .89 & .037 & 1.00 & .358 & .95 & .253 & 1.04 & .118 & 1.04 \\
SL\_SL(MMD3) & .048 & .86 & .036 & .95 & .368 & .94 & .255 & 1.06 & .120 & 1.04 \\
X-learner & .046 & .87 & .039 & .92 & .239 & .94 & .166 & 1.02 & .074 & 1.04 \\
R-learner & .054 & .92 & .044 & 1.00 & .281 & .93 & .317 & 1.03 & .151 & 1.05 \\
T-learner & .106 & .64 & .067 & .71 & .178 & .87 & .195 & .96 & .113 & .98 \\
Causal forest & .055 & 1.06 & .096 & 1.46 & .651 & 1.38 & .662 & 1.26 & .470 & 1.24 \\
SNet & .113 & .71 & .087 & .80 & .268 & .78 & .375 & .92 & .229 & .97 \\
TARNet & .142 & .63 & .122 & .73 & .372 & .72 & .658 & .87 & .520 & .92 \\
TAR\_NN(UNIF) & .126 & .62 & .081 & .74 & .660 & .59 & 1.056 & .78 & .828 & .85 \\
TAR\_NN(MMD3) & .103 & .78 & .100 & .77 & .605 & .58 & 1.045 & .80 & .805 & .87 \\
TabPFN T-learner & .092 & .68 & .046 & .82 & .125 & .87 & .226 & .97 & .128 & 1.00 \\
TabPFN X-learner & .028 & .94 & .019 & .96 & .164 & .98 & .161 & 1.02 & .065 & 1.04 \\
Tab\_SL(MMD3) & .036 & 1.04 & .033 & 1.06 & .198 & .94 & .230 & 1.03 & .151 & 1.04 \\
Tab\_Tab(UNIT) & .020 & 1.04 & .015 & 1.05 & .135 & 1.02 & .161 & 1.03 & .092 & 1.02 \\
\bottomrule
\end{tabular}
}
\end{table}

\clearpage
\subsection{Measured overlap and design diagnostics}\label{app:res-overlap}

Table~\ref{tab:app-overlap} reports the overlap of each design as realized in the training samples and, computed after the results were seen, the two design diagnostics of Appendix~\ref{app:designs}. Figure~\ref{fig:app-leverage} relates the first to how much of the oracle gap of uniform weights the distributional weights remove.

\begin{table}[!ht]
\centering
\caption{Measured overlap, averaged over replications (training samples; the true propensity except on IHDP$^\dagger$, which uses the cross-fitted estimate). IPW ESS: Kish effective sample size of the inverse-propensity weights over the group size, worse group. Covariates: mean number kept by screening. Clip binds: replications (of 100) with an estimated propensity outside $[0.01,0.99]$. Post hoc$^\ddagger$, from the true propensity: imbalance, the mean of $(2\piw-1)^2$ over units with $r\ge0.05$ under uniform weights; SMD of $\mu$, the treated minus untreated mean of $\mu$ over its standard deviation (Appendix~\ref{app:designs}). IHDP: true propensity unknown.}
\label{tab:app-overlap}
\footnotesize
\resizebox{\textwidth}{!}{
\begin{tabular}{lrrrrrrrrr}
\toprule
 & & & & & & & & \multicolumn{2}{c}{post hoc$^{\ddagger}$} \\ \cmidrule(l){9-10}
Design & mean $\pi$ & $E[\pi(1-\pi)]$ & IPW ESS & $r < .05$ & $.05 \le r < .1$ & covariates & clip binds & imbalance & SMD of $\mu$ \\
\midrule
Design A & 0.52 & 0.156 & 0.52 & 0.000 & 0.346 & 7.9 & 17 & .375 & .84 \\
Design B & 0.50 & 0.250 & 1.00 & 0.000 & 0.000 & 8.1 & 1 & .000 & .00 \\
Design C & 0.50 & 0.181 & 0.52 & 0.037 & 0.084 & 6.6 & 57 & .251 & $-$.78 \\
Design D & 0.31 & 0.192 & 0.75 & 0.005 & 0.040 & 8.0 & 5 & .111 & .37 \\
Sweep, $\kappa = 0$ (randomized) & 0.50 & 0.250 & 1.00 & 0.000 & 0.000 & 8.0 & 2 & .000 & .00 \\
Sweep, linear, $\kappa = 0.5$ & 0.50 & 0.236 & 0.93 & 0.000 & 0.000 & 7.9 & 0 & .056 & .17 \\
Sweep, linear, $\kappa = 1$ & 0.50 & 0.206 & 0.74 & 0.003 & 0.025 & 8.3 & 0 & .171 & .31 \\
Sweep, linear, $\kappa = 1.5$ & 0.50 & 0.176 & 0.48 & 0.050 & 0.094 & 8.9 & 30 & .263 & .40 \\
Sweep, linear, $\kappa = 2$ & 0.50 & 0.151 & 0.29 & 0.142 & 0.131 & 9.1 & 82 & .311 & .45 \\
Sweep, linear, $\kappa = 3$ & 0.50 & 0.114 & 0.14 & 0.328 & 0.138 & 9.6 & 98 & .352 & .51 \\
Sweep, nonlinear, $\kappa = 0.5$ & 0.50 & 0.237 & 0.92 & 0.000 & 0.002 & 7.9 & 5 & .052 & .05 \\
Sweep, nonlinear, $\kappa = 1$ & 0.49 & 0.210 & 0.70 & 0.013 & 0.021 & 8.1 & 21 & .149 & .08 \\
Sweep, nonlinear, $\kappa = 1.5$ & 0.49 & 0.182 & 0.50 & 0.047 & 0.054 & 8.3 & 35 & .240 & .10 \\
Sweep, nonlinear, $\kappa = 2$ & 0.49 & 0.156 & 0.32 & 0.100 & 0.097 & 8.5 & 61 & .315 & .11 \\
Sweep, nonlinear, $\kappa = 3$ & 0.48 & 0.116 & 0.18 & 0.253 & 0.204 & 8.7 & 70 & .407 & .12 \\
Sweep, targeted, $\kappa = 0.5$ & 0.50 & 0.236 & 0.92 & 0.000 & 0.001 & 7.9 & 0 & .054 & .46 \\
Sweep, targeted, $\kappa = 1$ & 0.49 & 0.209 & 0.69 & 0.010 & 0.021 & 8.2 & 3 & .157 & .80 \\
Sweep, targeted, $\kappa = 1.5$ & 0.48 & 0.180 & 0.43 & 0.043 & 0.077 & 8.0 & 51 & .248 & 1.02 \\
Sweep, targeted, $\kappa = 2$ & 0.47 & 0.155 & 0.30 & 0.119 & 0.137 & 8.1 & 98 & .304 & 1.17 \\
Sweep, targeted, $\kappa = 3$ & 0.46 & 0.119 & 0.15 & 0.311 & 0.138 & 8.0 & 100 & .339 & 1.34 \\
IHDP$^\dagger$ & 0.18 & 0.140 & 0.68 & 0.038 & 0.115 & 14.1 & 11 & -- & -- \\
ACIC 2016, 7: penalized overlap & 0.28 & 0.173 & 0.91 & 0.219 & 0.003 & 49.2 & 49 & .068 & .16 \\
ACIC 2016, 4: full overlap & 0.35 & 0.221 & 0.92 & 0.002 & 0.003 & 48.2 & 0 & .035 & .15 \\
ACIC 2016, 8: alignment 0 & 0.28 & 0.173 & 0.92 & 0.218 & 0.002 & 49.1 & 40 & .063 & .00 \\
ACIC 2016, 54: step, penalized & 0.28 & 0.171 & 0.90 & 0.223 & 0.003 & 48.0 & 49 & .074 & .17 \\
ACIC 2016, 62: step, full & 0.36 & 0.219 & 0.91 & 0.001 & 0.003 & 48.0 & 0 & .044 & .12 \\
\bottomrule
\end{tabular}
}
\end{table}

\begin{figure}[t]
\centering
\resfig{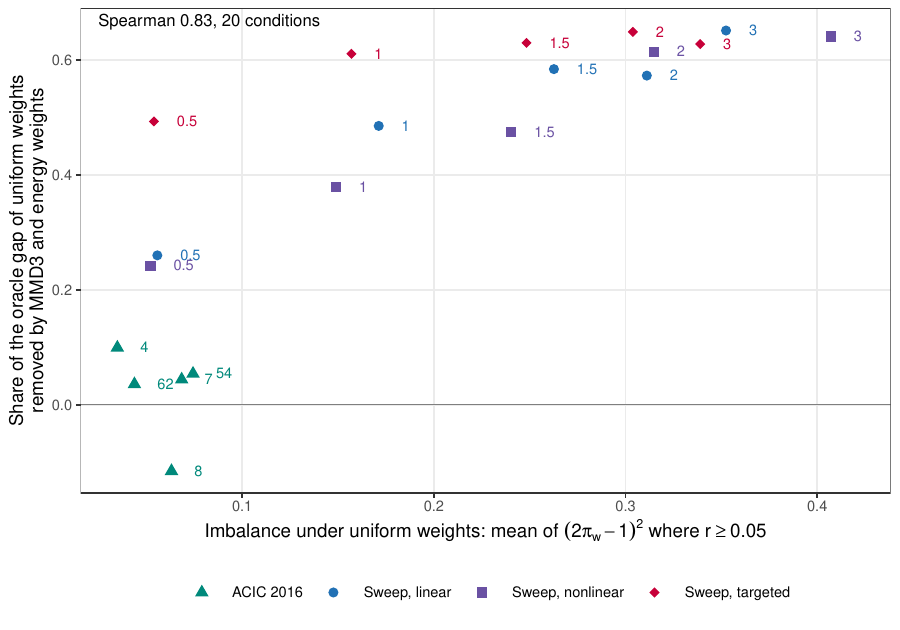}{0.7\textwidth}
\caption{Post hoc: imbalance under uniform weights where both groups are present (mean of $(2\piw-1)^2$ over units with $r\ge0.05$) against the share of the oracle gap of uniform weights that MMD3 and energy weights remove (average of the two), in the 20 conditions with oracle fits and a gap to remove: the overlap sweep at $\sigma=0.5$, $\kappa>0$ (labels: $\kappa$) and ACIC 2016 (labels: setting). Spearman correlation $0.83$.}
\label{fig:app-leverage}
\end{figure}

\subsection{Implementation and failures}\label{app:res-failures}

\begin{table}[!ht]
\centering
\caption{Failed fits of every pipeline by method, and implementation checks of the R pipeline, per condition (ACIC 2016 by setting). R pipeline: failures counted on the main fits (a true-$\mu$ refit uses the same weights and fails with them); NNLS fallback, CATE fits whose SuperLearner fell back to non-negative least squares; $\lambda$ at edge, MMD and energy weights whose $\lambda$ was chosen at an end of its grid; fixed-basis share, mean second-stage ensemble weight of the mean, glmnet and gam learners in the RD-learner. ET: entropy balancing. 0: no failure.}
\label{tab:app-implementation}
\footnotesize
\resizebox{\textwidth}{!}{
\begin{tabular}{lrlrrrlll}
\toprule
 & & \multicolumn{4}{c}{R pipeline (RD-learner and references)} & & & \\ \cmidrule(lr){3-6}
Condition & reps & failed & NNLS fallback & $\lambda$ at edge & fixed-basis share & CATENets failed & TabPFN failed & TARNet / NN failed \\
\midrule
Designs A--D & 400 & 0 & 178 & 0 & 0.62 & 0 & 0 & 0 \\
Sweep, $\sigma=0.5$ & 1600 & 0 & 7 & 0 & 0.57 & RNet 2 & 0 & 0 \\
Sweep, $\sigma=2$ & 1600 & 0 & 33 & 0 & 0.81 & RNet 4 & 0 & 0 \\
IHDP & 100 & ET 3 & 12 & 0 & 0.46 & DRNet 3 & 0 & 0 \\
ACIC 7 & 100 & ET 12 & 2 & 0 & 0.11 & DRNet 2 & 0 & 0 \\
ACIC 4 & 100 & ET 4 & 2 & 0 & 0.07 & RNet 1 & 0 & 0 \\
ACIC 8 & 100 & ET 13 & 4 & 0 & 0.09 & 0 & 0 & 0 \\
ACIC 54 & 100 & ET 8 & 3 & 0 & 0.04 & RNet 1 & 0 & 0 \\
ACIC 62 & 100 & ET 12 & 0 & 0 & 0.05 & 0 & 0 & 0 \\
\bottomrule
\end{tabular}
}
\end{table}

\clearpage

\section{Use of large language models}\label{app:llm}
We used AI (ChatGPT) as a general-purpose assistant for reviewing and debugging the code of the simulation pipelines, for checking analysis scripts, and for editing and grammar checking of the manuscript. The research ideas, study design, analyses and conclusions are the authors' own, and the authors checked all code and text.

\end{document}